\pdfoutput=1
\PassOptionsToPackage{dvipsnames,table}{xcolor}
\documentclass[10pt,twocolumn,letterpaper]{article}

\usepackage[T1]{fontenc}
\usepackage[utf8]{inputenc}
\usepackage{times}
\usepackage[letterpaper,textwidth=6.875in,textheight=8.875in,columnsep=0.3125in,
            hcentering,top=1in,headheight=0pt,headsep=0pt,footskip=0.42in]{geometry}
\usepackage{xcolor}
\usepackage{graphicx}
\usepackage{amsmath,amssymb}
\usepackage{booktabs}
\usepackage[numbers,sort&compress]{natbib}
\usepackage[hyphens]{url}
\usepackage[shortlabels,inline]{enumitem}
\setlist[itemize]{noitemsep,leftmargin=*,topsep=0em}
\setlist[enumerate]{noitemsep,leftmargin=*,topsep=0em}

\usepackage{titlesec}
\titleformat{\section}{\large\bfseries\raggedright}{\thesection.}{0.5em}{}
\titleformat{\subsection}{\normalsize\bfseries\raggedright}{\thesubsection.}{0.5em}{}
\titlespacing*{\section}{0pt}{10pt plus 2pt minus 2pt}{7pt}
\titlespacing*{\subsection}{0pt}{8pt plus 2pt minus 2pt}{5pt}

\usepackage[format=plain,labelsep=period,font=footnotesize,labelfont=bf]{caption}
\usepackage[labelformat=simple,font=footnotesize,skip=3pt]{subcaption}
\renewcommand\thesubfigure{(\alph{subfigure})}

\newcommand{\teaserdir}{resources/teaser_imgs}
\newcommand{\pcaSuppDir}{resources/pca_supp_imgs}

\usepackage{amsthm}

\makeatletter
\DeclareRobustCommand{\eqref}[1]{\textup{\tagform@{\ref{#1}}}}
\makeatother

\let\given\givenbase

\newtheorem{definition}{Definition}[section]

\usepackage{tabularray}
\UseTblrLibrary{booktabs}
\usepackage{array}

\makeatletter
\g@addto@macro\@floatboxreset{%
  \def\@tempa{table}%
  \ifx\@captype\@tempa\footnotesize\setdiffwidths\fi}
\makeatother
\SetTblrInner{stretch=0, colsep=4pt}

\newcommand{\diffsize}{\tiny}
\newcommand{\difftie}{\textcolor{figline}{\diffsize--}}

\makeatletter
\newcommand{\diffabs}[1]{\diff@abs#1\@nil}
\def\diff@abs#1#2\@nil{\ifx-#1#2\else#1#2\fi}
\makeatother

\newcommand{\diffcore}[3]{\textcolor{#2}{\diffsize$#1$#3}}

\newcommand{\diffraw}[1]{%
  \ifdim\fpeval{#1}pt>0pt
    \diffcore{\uparrow}{better}{\diffabs{#1}}%
  \else\ifdim\fpeval{#1}pt<0pt
    \diffcore{\downarrow}{worse}{\diffabs{#1}}%
  \else\difftie
  \fi\fi
}

\newcommand{\diffrev}[1]{%
  \ifdim\fpeval{#1}pt>0pt
    \diffcore{\uparrow}{worse}{\diffabs{#1}}%
  \else\ifdim\fpeval{#1}pt<0pt
    \diffcore{\downarrow}{better}{\diffabs{#1}}%
  \else\difftie
  \fi\fi
}

\newlength{\numwd}
\newlength{\diffwd}

\newcommand{\setdiffwidths}[1][-8.8]{%
  \settowidth{\numwd}{\textbf{88.8}}%
  \settowidth{\diffwd}{\,\diffraw{#1}}%
}

\AtBeginDocument{\setdiffwidths}

\newcommand{\val}[2]{\makebox[\numwd][r]{#1}\makebox[\diffwd][l]{\,\diffraw{#2}}}
\newcommand{\valr}[2]{\makebox[\numwd][r]{#1}\makebox[\diffwd][l]{\,\diffrev{#2}}}
\newcommand{\valn}[1]{\makebox[\numwd][r]{#1}\makebox[\diffwd][l]{}}

\usepackage{tikz}
\usetikzlibrary{arrows.meta, calc, positioning, shapes.geometric, fit, decorations.pathreplacing, calligraphy, matrix, patterns.meta}
\usepackage{pgfplots}
\usepackage{pgfplotstable}
\pgfplotsset{compat=1.18}
\usepgfplotslibrary{groupplots, colormaps, fillbetween, colorbrewer}

\colorlet{figline}{Dark2-H}

\colorlet{modelClarus}{Dark2-B}
\colorlet{modelDINO}{Dark2-C}

\colorlet{ctxtok}{Dark2-A}
\colorlet{rectok}{Dark2-C}

\colorlet{better}{Dark2-A}
\colorlet{worse}{Dark2-D}

\colorlet{protoA}{Dark2-D}
\colorlet{protoB}{Dark2-B}
\colorlet{protoC}{Dark2-E}
\colorlet{protoD}{Dark2-G}
\colorlet{protoE}{Dark2-F}

\colorlet{highlight}{BurntOrange!15}

\tikzset{
  legend box/.style={fill=black!5, draw=none, rounded corners=2pt, inner sep=2pt},
}

\pgfplotsset{
  clarusfig/.style={
    tick label style={font=\scriptsize}, label style={font=\footnotesize},
    every axis plot/.append style={line width=0.9pt},
    grid=major, grid style={figline!20}, axis line style={figline},
    tick style={figline}, clip mode=individual,
  },
  decimal yticks/.style={yticklabel style={/pgf/number format/.cd, fixed, precision=1, fixed zerofill}},
  every axis x label/.append style={inner ysep=0pt},
  panel base/.style={
    every axis title shift=0pt,
    title style={at={(0,1)}, anchor=south west, inner xsep=0pt, inner ysep=2pt, font=\footnotesize},
  },
  panel/.style={panel base, title={\phantomsubcaption\label{#1}\thesubfigure}},
  panel title/.style 2 args={panel base, title={\phantomsubcaption\label{#1}\thesubfigure~#2}},
  top legend/.style={
    legend to name=#1, legend columns=-1, legend cell align=left,
    legend style={legend box, font=\scriptsize,
                  nodes={inner ysep=1pt},
                  /tikz/every even column/.append style={column sep=8pt}},
    legend image code/.code={\draw[mark repeat=2, mark phase=2, ##1]
      plot coordinates {(0cm,0cm) (0.22cm,0cm) (0.44cm,0cm)};},
  },
}
\newlength{\plotgap}
\newcommand{\toplegend}[1]{%
  \node[anchor=south, inner sep=0pt, yshift=1pt] at (current bounding box.north)
    {\pgfplotslegendfromname{#1}};}

\usepackage{hyperref}

\definecolor{linkblue}{rgb}{0.21,0.49,0.74}
\hypersetup{
  colorlinks,
  linkcolor = BrickRed,
  citecolor = linkblue,
  urlcolor  = WildStrawberry,
  pdftitle  = {Clarus: Semantically Grounded Targets for Masked Image Modeling},
  pdfauthor = {Gabriel Y. Arteaga, Marius Aasan, Thalles Silva, Michael Kampffmeyer, Ad\'in Ram\'irez Rivera},
}

\title{\Large\bfseries Clarus: Semantically Grounded Targets for Masked Image Modeling}

\author{%
  \normalsize Gabriel Y.~Arteaga$^{1}$ \quad Marius Aasan$^{1}$ \quad Thalles Silva$^{2}$ \quad
  Michael Kampffmeyer$^{3}$ \quad Ad\'in Ram\'irez Rivera$^{1}$\\[6pt]
  \normalsize $^{1}$University of Oslo \quad
  $^{2}$University of Campinas \quad
  $^{3}$UiT The Arctic University of Norway }
\date{}

\begin{document}

\maketitle

\begin{abstract}
We show that DINOv2's masked image modeling (MIM) objective exhibits progressive loss of semantic structure in its learned prototype space.
To address this, we introduce \textbf{Clarus}, which grounds prototype learning in directly observed visual content through visible-token alignment while stopping its gradients at the encoder to discourage local shortcuts that exploit low-level visual cues, such as color and texture.
Through an information-theoretic analysis and empirical evaluation, we show that Clarus produces more semantically informative targets with reduced positional dependence and stronger contextual supervision.
These improvements translate into stronger representations across a wide selection of downstream tasks.
\end{abstract}

\section{Introduction}
Masked image modeling (MIM) has become a central approach to self-supervised learning (SSL), encouraging models to infer missing image content from visible context~\citep{he2022masked,bao2022beit,assran2023self}. We study iBOT-style prototype-based MIM~\citep{zhou2022ibot}, which has been adopted by several state-of-the-art frameworks~\citep{simeoni2025dinov3,venkataramanan2026franca,fu2026vision}, including DINOv2~\citep{oquab2024dinov2}.
Despite this success, a key question remains comparatively underexplored: \textit{how does the construction of the prototype space influence the supervision provided to masked tokens?}

\begin{figure}[tb]
    \centering
    \input{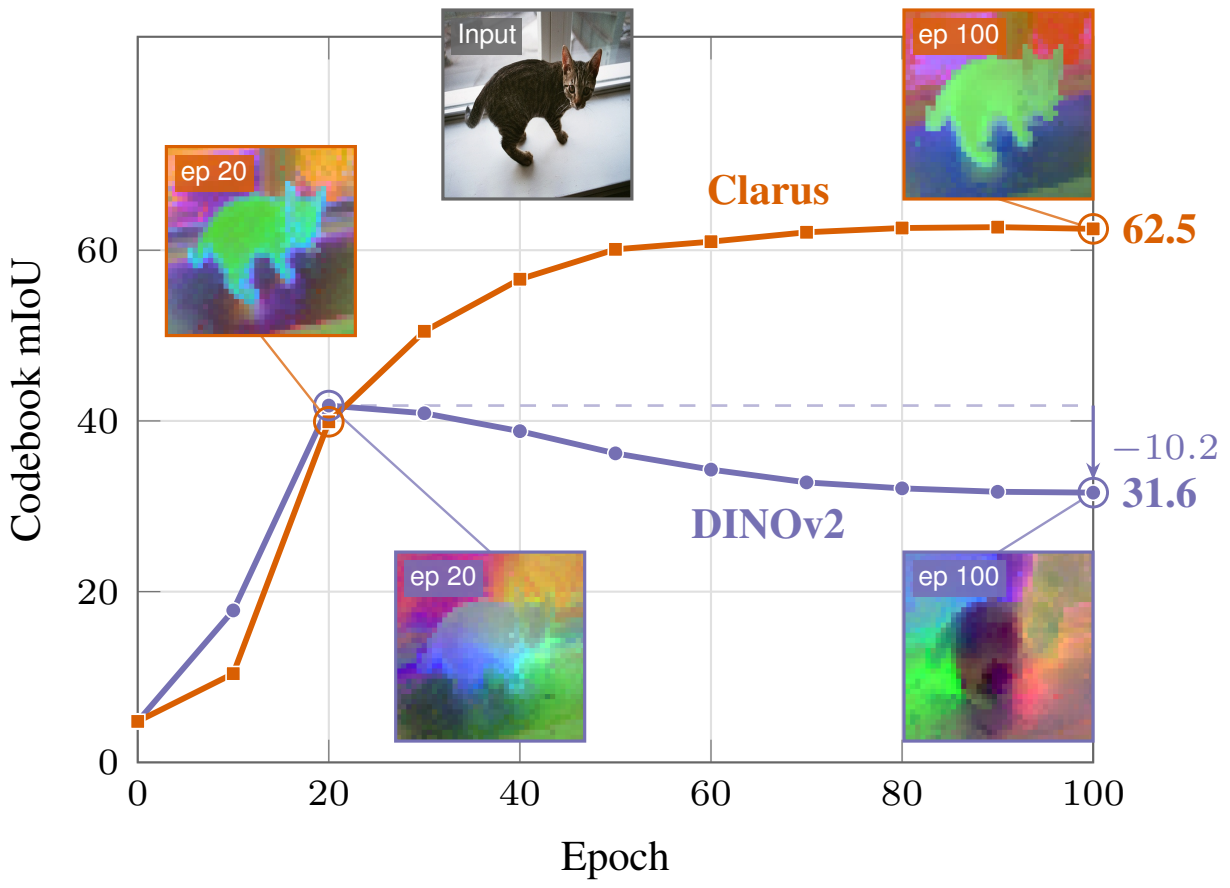}
    \caption{DINOv2's patch codebook readout progressively loses semantic structure, whereas Clarus's continues to improve. Semantic quality is measured by in-context segmentation on VOC using teacher prototype-mixture features. PCA visualizations of these features show that Clarus preserves object-aligned structure, while DINOv2 develops position-dependent patterns.}
    \label{fig:codebook_teaser}
\end{figure}

We revisit this question and identify a fundamental mismatch in iBOT-style MIM: the teacher directly observes the missing visual content, yet must supervise the student using a prototype space learned solely from the student's ambiguous reconstructions.
Since positional information is directly available while visual content remains hidden and must be inferred from context, the prototype head can favor positional shortcuts over semantic structure. We hypothesize that this bias propagates to the teacher through EMA updates, creating a self-reinforcing loop that increasingly favors position-dependent assignments.
Consistent with this hypothesis, we observe that DINOv2's patch-level codebook initially acquires semantic structure but progressively degrades (Figure~\ref{fig:codebook_teaser}), while teacher assignments become increasingly dependent on positional information.

A natural remedy is to ground prototype learning in directly observed visual content.
Recent approaches~\citep{cao2026tipsv2,murlabadia2026v,seitzer2026scalable} demonstrate the benefits of visible-token supervision.
However, since both student and teacher observe the same content, visible-token alignment requires no contextualization from surrounding tokens. When this loss updates the encoder, it can encourage the encoder to rely on low-level visual cues, which provide a shortcut for minimizing the visible-token alignment loss.
In the extreme, this leads to \textit{local collapse}, where prototype assignments become dominated by low-level visual cues rather than contextualized semantic information.
While stronger masking~\citep{cao2026tipsv2} and independent photometric augmentations~\citep{seitzer2026scalable} can mitigate these shortcuts, they do not eliminate them.

We introduce \textbf{Clarus}\footnote{Latin for \emph{clear}, reflecting our goal of clearer semantic targets.}, which addresses both positional and local shortcuts by grounding the prototype space in directly observed visual content while preventing visible-token supervision from updating the encoder.
By restricting visible-token alignment to the prototype head, Clarus constructs visually grounded prototypes without encouraging the encoder to exploit low-level visual cues.
We characterize the resulting supervision through \textit{contextualization gain}, a measure of how much surrounding context improves the prediction of teacher targets.
We show that Clarus strengthens the masked prediction objective by increasing contextual supervision while reducing reliance on shortcuts.

\noindent\textbf{Contributions}:
\begin{enumerate*}[label={\textbf{(\roman*)}}]
    \item We identify a masked-to-visible readout mismatch in iBOT-style MIM and show that DINOv2's learned prototype space progressively loses semantic structure while teacher assignments become increasingly position-dependent.
    \item We introduce Clarus, which grounds the prototype space in directly observed visual content while preventing visible-token supervision from updating the encoder, strengthening contextualization and reducing reliance on shortcuts.
    \item We formalize contextualization gain and derive information-theoretic bounds that reveal how positional dependence, teacher uncertainty, and recoverable visual information shape contextual supervision.
\end{enumerate*}

\section{DINOv2's Patch-Level Objective}
\label{sec:clarus_diagnosis}
Masked patch prediction encourages \textit{contextualization} by requiring the student to infer missing visual content from surrounding visible patches.
However, masking does not guarantee that the prediction objective rewards contextual inference.
Since the masked token retains its positional information, teacher assignments that are predictable from position can be matched without recovering the hidden visual content.
Whether DINOv2's patch-level objective effectively encourages contextualization, therefore, depends on what its teacher targets encode.
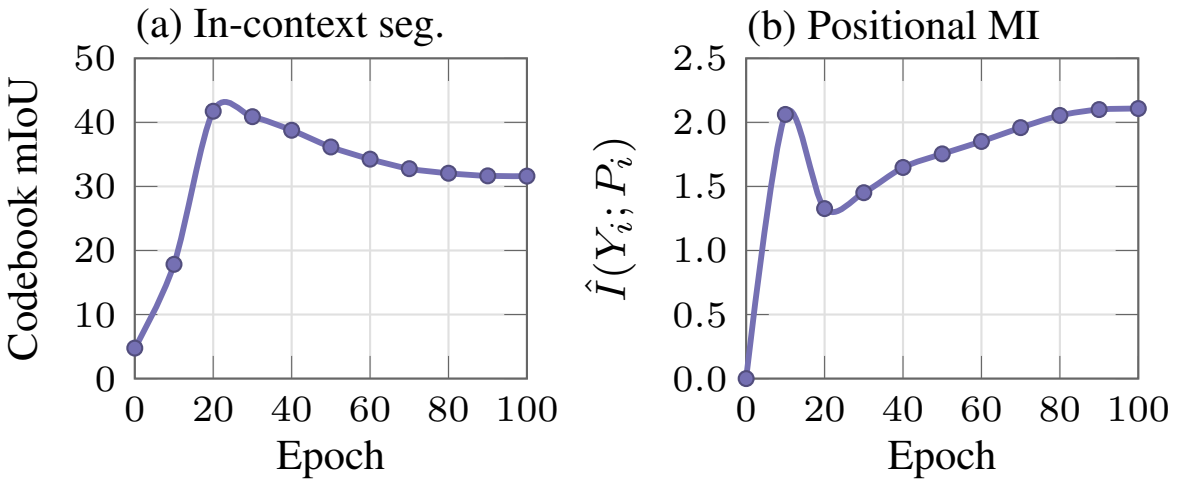
\begin{figure}[tb]
    \centering
    \pgfplotstableread{
epoch  dinov2
0      4.76
10     17.84
20     41.74
30     40.89
40     38.77
50     36.16
60     34.26
70     32.77
80     32.06
90     31.65
100    31.61
}\dinoDynSegTable

\pgfplotstableread{
epoch  dinov2
0       0.0
10     2.062
20     1.327
30     1.451
40     1.648
50     1.754
60     1.851
70     1.959
80     2.054
90     2.100
100    2.108
}\dinoDynPosTable

\centering
\begin{tikzpicture}[
  arm/.style={smooth, tension=0.55, line width=1.1pt, mark=*,
              mark size=1.4pt,
              mark options={fill=#1, draw=#1!70!black, line width=0.4pt},
              color=#1},
]
\begin{groupplot}[
  group style={group size=2 by 1, horizontal sep=\plotgap},
  clarusfig, width=0.525\columnwidth-0.2cm, height=3.7cm,
  xmin=0, xmax=100,
  xtick={0,20,...,100},
  ymin=0,
  xlabel={Epoch},
  clip=false,
]

\nextgroupplot[
  ymax=50,
  ytick distance=10,
  ylabel={Codebook mIoU},
  panel title={fig:dinov2-dyn-seg}{In-context seg.},
]
\addplot[arm=modelDINO] table[x=epoch, y=dinov2] {\dinoDynSegTable};

\nextgroupplot[
  ymax=2.5,
  ytick distance=0.5,
  decimal yticks,
  ylabel={$\hat{I}(Y_i; P_i)$},
  panel title={fig:dinov2-dyn-pos}{Positional MI},
]
\addplot[arm=modelDINO] table[x=epoch, y=dinov2] {\dinoDynPosTable};
\end{groupplot}
\end{tikzpicture}%
    \caption{DINOv2 training dynamics. (a) In-context segmentation~\citep{balazevic2023towards} on VOC using teacher prototype-mixture features. (b) Positional mutual information $\hat{I}(Y_i; P_i)$.}
    \label{fig:dinov2_degrad}
\end{figure}
As illustrated in Figure~\ref{fig:dinov2-dyn-seg}, the semantic quality of its patch codebook assignments improves early in training but subsequently deteriorates. Over the same later epochs, positional mutual information increases (Figure~\ref{fig:dinov2-dyn-pos}), indicating that teacher assignments become increasingly predictable from patch position.
Together, these trends suggest that DINOv2's patch-level objective favors positional shortcuts, potentially weakening its incentive to learn from surrounding visual context.

\noindent\textbf{Preliminaries.}
Let $f$ be the student encoder and $\tilde f$ its exponential moving-average (EMA) teacher. For an aligned student--teacher token pair $i$, let $z_i$ and $\tilde z_i$ denote their representations. A head $W$, comprising a projection head and $K$ prototypes, maps a representation to prototype scores; $\tilde W$ is its EMA counterpart. The student and unbalanced teacher probabilities are
\begin{align}
p_i &= \operatorname{softmax}\!\big(W(z_i)/\tau_s\big),
\label{eq:ce}\\
\bar p_i &= \operatorname{softmax}\!\big(\tilde W(\tilde z_i)/\tau_t\big).
\label{eq:teacher_probs}
\end{align}
Here $\tau_s$ and $\tau_t$ are the student and teacher temperatures. Sinkhorn--Knopp balances the teacher probabilities $\{\bar p_j\}_{j\in\mathcal B}$ over the assignment batch $\mathcal B$ formed by the teacher tokens of all aligned patch pairs, producing targets $\tilde p_i=\operatorname{SK}(\{\bar p_j\}_{j\in\mathcal B})_i$. For aligned pairs $\mathcal I$, the objective is
\begin{equation}
\label{eq:clarus_alignment}
\mathcal L(\mathcal I)=-\frac{1}{|\mathcal I|}\sum_{i\in\mathcal I}\tilde p_i^\top\log p_i.
\end{equation}
DINOv2 applies this loss to cross-view class-token pairs $\mathcal I_c$~\citep{caron2021emerging} and same-view masked patch pairs $\mathcal I_m$~\citep{zhou2022ibot}, with separate class and prototype heads $W_c$ and $W_p$:
\begin{equation}
\label{eq:dinov2_objective}
\mathcal L_{\mathrm{DINOv2}}=\mathcal L(\mathcal I_c)+\mathcal L(\mathcal I_m)+\lambda_{\mathrm{k}}\mathcal R_{\mathrm{KoLeo}},
\end{equation}
where $\lambda_k=0.1$ and $\mathcal{R}_{\mathrm{KoLeo}}$ denotes the KoLeo regularizer~\citep{delattre2017kozachenko,sablayrolles2019spreading,beirlant1997nonparametric}.

\noindent\textbf{The masked-to-visible readout mismatch.}
For a masked patch pair, let $X_i$ denote the visual content of the shared patch in the augmented crop and $P_i$ its position. The masked student sees $P_i$ and surrounding visible patches, but not $X_i$ itself; the teacher sees both $X_i$ and $P_i$. Nevertheless, DINOv2 optimizes the student prototype head $W_p$ through masked representations, whereas its EMA counterpart $\tilde{W_p}$ forms targets from visible teacher representations. Thus, $W_p$ is trained on student representations whose information about $X_i$ must be inferred from surrounding patches, whereas its EMA counterpart $\tilde{W_p}$ generates prototype targets from teacher representations computed with direct access to $X_i$.

As discussed in Section~\ref{sec:clarus_contextualization}, positional information and visual content compete for a limited information budget in the teacher assignments. Since position $P_i$ is directly available to the masked student, whereas visual content $X_i$ must be inferred from surrounding patches, optimizing the prototype head on masked representations can favor positional cues as a more reliable way to minimize the alignment loss.
This preference can reinforce itself through EMA updates.
A position-sensitive student head is transferred to the teacher, producing targets that are easier to predict from position alone and, thereby, further favoring positional readouts in subsequent updates.
Sinkhorn–Knopp does not prevent this shortcut, as balanced prototype usage does not imply position-independent assignments.
Moreover, fitting the head on masked representations can yield less confident assignments when its EMA counterpart is applied to content-observing teacher representations.
Such uncertainty reduces the information carried by the teacher targets, leaving less information available to reward contextual inference.
We, therefore, hypothesize that \textit{the patch readout itself can limit contextual supervision}, even when the teacher encoder retains meaningful visual information.

\section{Clarus: Grounding the Prototype Space}
\label{sec:clarus_design}
\begin{figure}
    \centering
    \input{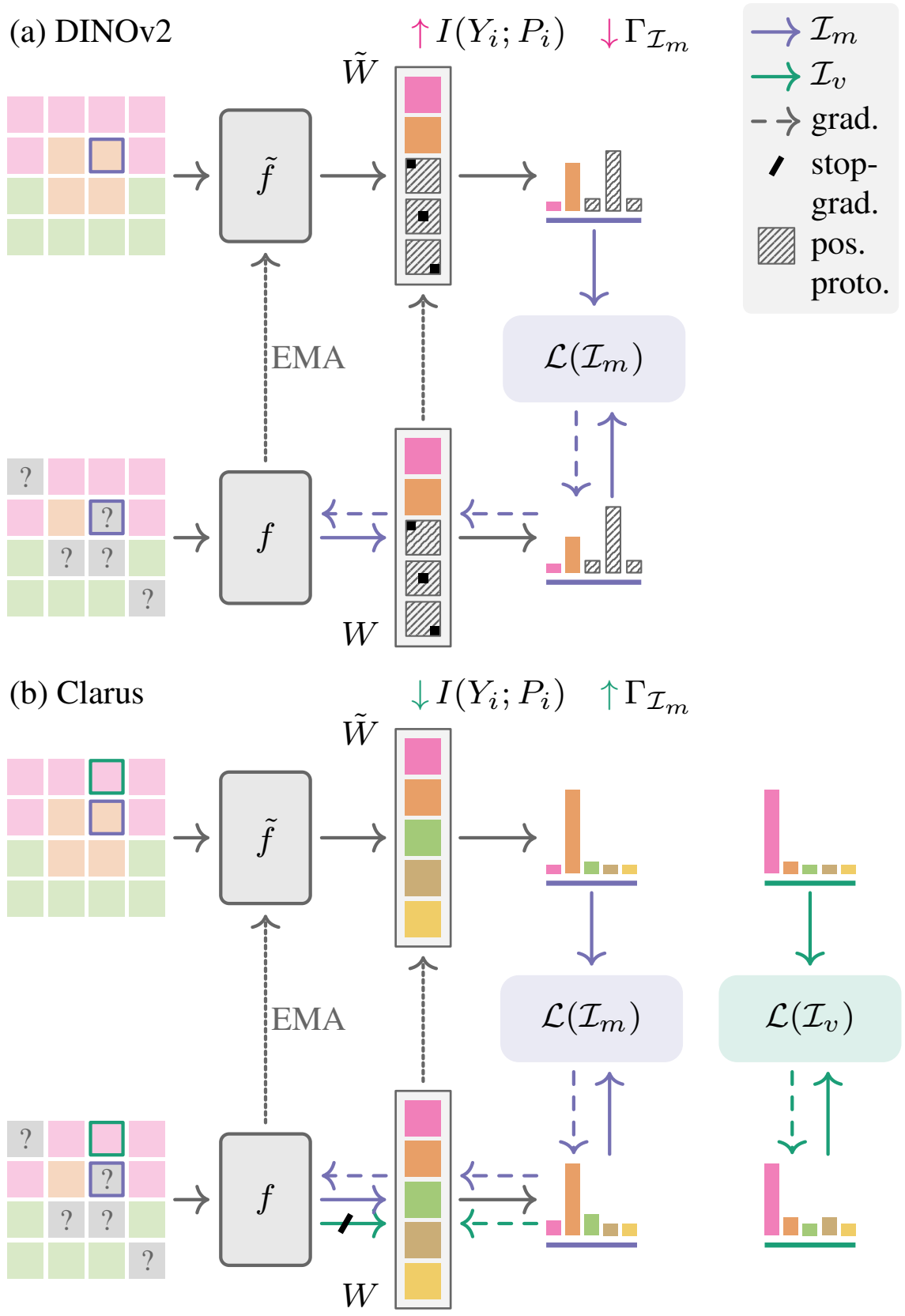}
    \caption{\textbf{Overview of DINOv2 and Clarus.} (a) DINOv2 learns prototypes from masked representations, favoring positional shortcuts. (b) Clarus grounds prototypes in visible content while stopping visible-token gradients at the encoder, mitigating positional and local shortcuts.}
    \label{fig:clarus_framework}
\end{figure}
As shown in Figure~\ref{fig:dinov2_degrad}, DINOv2's teacher patch assignments become increasingly dependent on position, while the semantic quality of the learned prototype space deteriorates. We hypothesize that this behavior stems from how the prototype head is optimized. To address this limitation, we propose Clarus, which introduces same-view visible patch pairs $\mathcal{I}_v$ to ground prototype learning in directly observed visual content $X_i$. The resulting objective is
\begin{equation}
\label{eq:clarus_objective}
\mathcal L_{\mathrm{Clarus}}
=\mathcal L(\mathcal I_c)+\mathcal L(\mathcal I_m)
+\mathcal L(\mathcal I_v)
+\lambda_{k}\mathcal R_{\mathrm{KoLeo}}.
\end{equation}

While introducing $\mathcal{L}(\mathcal{I}_v)$ helps ground the prototype space in visual content, allowing its gradients to update the encoder can encourage reliance on local shortcuts.
Since both student and teacher directly observe $X_i$ and $P_i$, visible alignment can be satisfied without inferring information from surrounding image regions, favoring low-level appearance cues, such as mean color, over contextual information.
In the extreme, this shortcut can lead to \emph{local collapse}, where prototype assignments become dominated by local appearance and retain little semantic structure.
To prevent visible alignment from directly encouraging these shortcuts, we stop its gradients at the encoder through
\begin{equation}
\label{eq:clarus_visible_stop}
p_i^{(v)}=\operatorname{softmax}\!\left(
W_p\bigl(\operatorname{sg}(z_i)\bigr)/\tau_s\right),
\end{equation}
where $\operatorname{sg}(\cdot)$ denotes the stop-gradient operation. This allows visible alignment to ground the prototype space in visual content without directly encouraging the encoder to exploit low-level appearance cues. Consequently, Clarus retains the same encoder-side loss terms as DINOv2 in Equation~\eqref{eq:dinov2_objective}, while additionally grounding the prototype head $W_p$ in visual content $X_i$ through $\mathcal{L}(\mathcal{I}_v)$ (Figure~\ref{fig:clarus_framework}). We hypothesize that this augmentation encourages the prototype space to capture visual content beyond position, thereby increasing the incentive for \textit{contextualization} when predicting masked targets. We formalize this intuition through an information-theoretic analysis in Section~\ref{sec:clarus_contextualization}.

\section{Encouraging Contextualization}
\label{sec:clarus_contextualization}
Masked patch prediction rewards contextualization only when the teacher targets contain information that cannot be predicted from position alone, but can be recovered from surrounding image regions.
To formalize this incentive, we analyze a fixed training snapshot, keeping the teacher and its assignment head frozen while sampling images, views, masks, batches, and aligned pairs as during training.
Let $Y_i\sim\operatorname{Categorical}(\tilde p_i)$ denote a sampled teacher assignment, whose expected log-loss recovers the soft-target cross-entropy in the main objective~\eqref{eq:clarus_alignment}.
We distinguish the student's local observation $O_i$ from its surrounding context $C_i=\{(X_n,P_n)\}_{n\in\mathcal V_i}$. The minimum achievable expected prediction loss given both $O_i$ and $C_i$ is $H(Y_i\given O_i,C_i)$ (Appendix~\ref{app:clarus_snapshot}), motivating the following definition.

\begin{definition}[Contextualization gain]
\label{def:context-gain}
For aligned student--teacher pairs $\mathcal I$, the contextualization gain is
\begin{equation}
\label{eq:context-gain}
\Gamma_{\mathcal I}
=I(Y_i;C_i\given O_i)
=H(Y_i\given O_i)-H(Y_i\given O_i,C_i).
\end{equation}
\end{definition}

The contextualization gain measures the reduction in optimal prediction loss made possible by surrounding context beyond the student's local observation. For masked patch pairs, $O_i=P_i$, so $\Gamma_{\mathcal I_m}=I(Y_i;C_i\given P_i)$.
Let $\tilde T_i$ collect all teacher-side information determining $\tilde p_i$, including the tokens used in batch balancing. The chain rule gives the exact allocation (Appendix~\ref{app:clarus_allocation})
\begin{equation}
\label{eq:target-allocation}
\begin{aligned}
H(Y_i)={}&I(Y_i;P_i)+\Gamma_{\mathcal I_m}\\
&+I(Y_i;\tilde T_i\given P_i,C_i)+\mathbb E[H(\tilde p_i)].
\end{aligned}
\end{equation}
The terms account for information available from position, additional information available from context, teacher information unavailable from the student's observations, and teacher uncertainty, respectively. The residual $I(Y_i;\tilde T_i\given P_i,C_i)$ shows why reducing positional dependence need not increase contextualization: information may remain unavailable even to an optimal contextual predictor.
Dropping this nonnegative residual yields
\begin{equation}
  I(Y_i;P_i) + \Gamma_{\mathcal I_m}  \le H(Y_i) - \mathbb E[H(\tilde p_i)],
  \label{eq:budget}
\end{equation}
so positional dependence and contextualization compete within a budget determined by marginal assignment entropy and teacher uncertainty. This budget can vary across models and training snapshots. Sinkhorn--Knopp encourages balanced prototype usage, but balancing does not imply position-independent assignments. In the limit where targets depend only on position, the contextualization gain vanishes despite the masking asymmetry, a failure mode we call \emph{positional collapse} (Appendix~\ref{app:clarus_allocation}).

Dependence on hidden visual content $X_i$ provides a route to contextualization through the lower bound (Appendix~\ref{app:clarus_recoverability})
\begin{equation}
\Gamma_{\mathcal I_m}
\geq I(Y_i;X_i\given P_i)-I(Y_i;X_i\given C_i,P_i).
\label{eq:gain-lower}
\end{equation}
A positive difference guarantees positive gain: the targets contain information about hidden content that context helps recover. This is sufficient but not necessary, since teacher targets can also encode surrounding context beyond the hidden patch. Moreover, at fixed marginal entropy and teacher uncertainty, greater visual dependence $I(Y_i;X_i\given P_i)$ leaves less capacity for positional dependence (Appendix~\ref{app:clarus_recoverability}). These constraints motivate grounding assignments in visual content, but do not establish their semantic usefulness.

\noindent\textbf{Principles for Contextual Supervision.}
Our analysis motivates principles \eqref{req:recoverable}--\eqref{req:confidence} below.
\eqref{req:semantic} concerns the semantic quality of the information exposed by the targets.

\begin{enumerate}[label=(P\arabic*), ref=P\arabic*, wide=0pt]
\item\label{req:recoverable}
\emph{Recoverable visual content.}
Targets should depend on hidden visual content beyond position, $I(Y_i;X_i\given P_i)$, that surrounding patches can recover, so that $I(Y_i;X_i\given C_i,P_i)$ remains small.
A positive difference in Equation~\eqref{eq:gain-lower} guarantees positive contextualization gain.

\item\label{req:position}
\emph{Low positional dependence.}
Targets should limit position-only predictability. At a given information budget, positional dependence $I(Y_i;P_i)$ lowers the ceiling on $\Gamma_{\mathcal I_m}$ in Equation~\eqref{eq:budget}; zero positional dependence is not required.

\item\label{req:confidence}
\emph{Confident assignments.}
Teacher assignments should have low entropy. At fixed $H(Y_i)$, reducing teacher uncertainty increases the budget in Equation~\eqref{eq:budget}, but confidence alone does not ensure useful information.

\item\label{req:semantic}
\emph{Semantic visual content.}
Targets should encode semantic rather than predominantly low-level visual information.
Low-level and semantic information count equally toward $I(Y_i;X_i\given P_i)$ in \ref{req:recoverable}, and we show in Section~\ref{sec:local_collapse} that low-level information can come to dominate the targets.
\end{enumerate}

\noindent\textbf{Measuring Contextual Supervision.}
We examine complementary properties of Clarus's supervision, guided by the principles above, and how these properties evolve during training.
We train DINOv2 and Clarus with a ViT-B encoder for 100 epochs on ImageNet-21k under identical configurations, including a patch-level codebook of $K=8{,}192$ prototypes.
We evaluate the prototype readout's \textit{semantic content}~(\ref{req:semantic}) and estimate the balanced teacher targets' \textit{positional dependence}~(\ref{req:position}), \textit{uncertainty}~(\ref{req:confidence}), and \textit{contextualization gain} at each checkpoint (Appendix~\ref{app:position-measure}).

We first evaluate the semantic content of the prototype readout~(\ref{req:semantic}), measured by its ability to support segmentation into human-annotated object categories.
Since the prototype readout defines the student's patch-level supervision, the semantic information it preserves shapes the visual information the student is encouraged to learn.
We represent each patch by its assignment-weighted mixture of prototypes, using unit-temperature assignments without Sinkhorn--Knopp balancing, and evaluate in-context semantic segmentation on Pascal VOC using the Hummingbird protocol~\cite{balazevic2023towards, pariza2024hummingbird} (Appendix~\ref{app:hummingbird}).
Figure~\ref{fig:codebook_teaser} shows that DINOv2's codebook improves initially but begins to lose semantic structure after epoch 20, whereas Clarus continues to improve throughout training.
The PCA visualizations illustrate this contrast.
Clarus produces object-aligned representations that distinguish the cat from the background, while DINOv2 develops vertical stripes that disregard object boundaries.
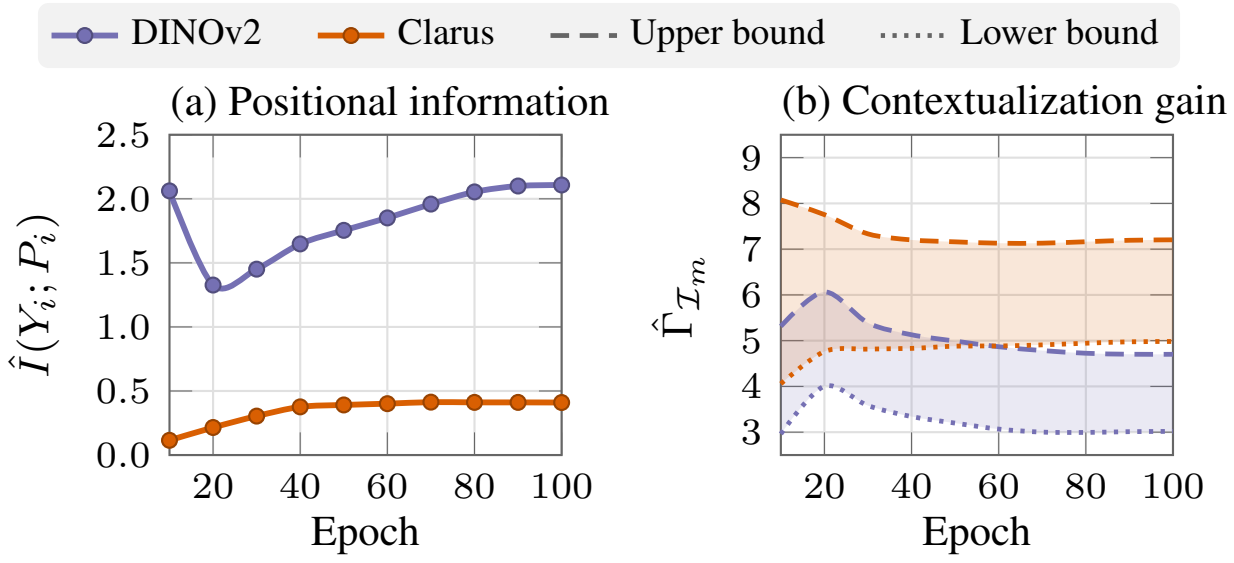
\begin{figure}[tb]
    \centering
    \pgfplotstableread{
epoch  dinov2  clarus
10     2.062   0.115
20     1.327   0.215
30     1.451   0.304
40     1.648   0.376
50     1.754   0.391
60     1.851   0.401
70     1.959   0.413
80     2.054   0.411
90     2.100   0.411
100    2.108   0.410
}\clarusPosTable

\pgfplotstableread{
epoch  dinoLo  dinoUp  clarusLo  clarusUp
10     2.961   5.313   4.057     8.076
20     4.005   6.066   4.763     7.755
30     3.581   5.388   4.815     7.334
40     3.341   5.129   4.831     7.202
50     3.198   4.991   4.880     7.160
60     3.067   4.867   4.884     7.130
70     3.001   4.784   4.908     7.131
80     2.994   4.725   4.944     7.162
90     3.011   4.703   4.975     7.194
100    3.017   4.702   4.982     7.204
}\clarusGapTable

\ifdim\linewidth>0.6\textwidth
  \def\clarusXticks{10,20,...,100}
\else
  \def\clarusXticks{20,40,...,100}
\fi

\centering
\begin{tikzpicture}[
  arm/.style={smooth, tension=0.55, line width=1.1pt, mark=*,
              mark size=1.4pt,
              mark options={solid, fill=#1, draw=#1!70!black, line width=0.4pt},
              color=#1},
  upper/.style={smooth, tension=0.55, line width=0.9pt, color=#1,
                dash pattern=on 3.5pt off 2pt},
  lower/.style={smooth, tension=0.55, line width=0.9pt, color=#1,
                dash pattern=on 0.8pt off 1.4pt},
  band/.style={fill=#1, fill opacity=0.15, draw=none},
]
\begin{groupplot}[
  group style={group size=2 by 1, horizontal sep=\plotgap},
  set layers,
  clarusfig, width=0.525\columnwidth-0.2cm, height=3.7cm,
  xmin=10, xmax=100,
  xtick/.expanded={\clarusXticks},
  xlabel={Epoch},
  clip=false,
]

\nextgroupplot[
  ymin=0, ymax=2.5,
  ytick distance=0.5,
  decimal yticks,
  ylabel={$\hat{I}(Y_i;P_i)$},
  panel title={fig:dyn-pos}{Positional information},
  top legend=dynLegend,
]
\addplot[arm=modelDINO] table[x=epoch, y=dinov2] {\clarusPosTable};
\addlegendentry{DINOv2}
\addplot[arm=modelClarus] table[x=epoch, y=clarus] {\clarusPosTable};
\addlegendentry{Clarus}
\addlegendimage{upper=figline}
\addlegendentry{Upper bound}
\addlegendimage{lower=figline}
\addlegendentry{Lower bound}

\nextgroupplot[
  ymin=2.5, ymax=9.5,
  ytick distance=1,
  ylabel={$\hat{\Gamma}_{\mathcal{I}_m}$},
  panel title={fig:dyn-gain}{Contextualization gain},
]

\addplot[upper=modelDINO, name path=du, forget plot]
  table[x=epoch, y=dinoUp] {\clarusGapTable};
\addplot[lower=modelDINO, name path=dl, forget plot]
  table[x=epoch, y=dinoLo] {\clarusGapTable};
\addplot[band=modelDINO, forget plot] fill between[of=du and dl];

\addplot[upper=modelClarus, name path=cu, forget plot]
  table[x=epoch, y=clarusUp] {\clarusGapTable};
\addplot[lower=modelClarus, name path=cl, forget plot]
  table[x=epoch, y=clarusLo] {\clarusGapTable};
\addplot[band=modelClarus, forget plot] fill between[of=cu and cl];

\end{groupplot}

\toplegend{dynLegend}
\end{tikzpicture}%
    \caption{Training dynamics. (a)~Positional mutual information $\hat{I}(Y_i;P_i)$. (b)~Empirical estimates of the contextualization gain $\Gamma_{\mathcal{I}_m}$. From epoch 60 onward, Clarus's lower estimate exceeds DINOv2's upper estimate.}
    \label{fig:pos_degradation}
\end{figure}

These artifacts suggest that DINOv2's targets increasingly encode positional information~(\ref{req:position}) rather than visual content.
To investigate this, we estimate positional mutual information $I(Y_i;P_i)$ by averaging the teacher's balanced assignments at each position and computing the resulting plug-in estimate $\hat I(Y_i;P_i)$ (Appendix~\ref{app:pos_mi}).
Figure~\ref{fig:dyn-pos} shows that DINOv2's positional dependence increases after epoch 20, coinciding with its declining semantic quality in Figure~\ref{fig:codebook_teaser}.
In contrast, Clarus maintains substantially lower positional dependence while its semantic structure continues to improve.

Teacher uncertainty (\ref{req:confidence}) provides another limitation on contextual supervision.
At fixed marginal entropy $H(Y_i)$, higher assignment entropy $\mathbb E[H(\tilde p_i)]$ lowers the right-hand side of Equation~\eqref{eq:budget}, leaving less information available for contextual inference.
After 100 epochs, Clarus produces substantially sharper teacher assignments than DINOv2 at the same teacher temperature, with mean entropies of 1.31 and 2.19, respectively.
This difference is consistent with the masked-to-visible mismatch.
DINOv2's prototype space is shaped by the student's reconstructed masked tokens, whereas the teacher is constrained to use this same space to produce assignments from unmasked tokens that directly observe visual content.
Clarus reduces this mismatch by additionally training the prototype head on visible student tokens, allowing the prototypes to better distinguish directly observed visual content, which may explain the more confident teacher assignments.

These diagnostics do not determine how much information context provides beyond position, so we next estimate the contextualization gain: the reduction in optimal prediction loss when context is available.
We estimate the position-only loss with the lookup table $\hat q_{\text{pos}}(\cdot\mid P_i)$ obtained by averaging the teacher's balanced assignments at each position, giving the cross-entropy $\mathcal L_{\text{pos}}=\mathbb E[-\tilde p_i^\top\log\hat q_{\text{pos}}(\cdot\mid P_i)]$.
The corresponding optimal loss with context is unknown, but it lies between two quantities.
The masked token-pair loss $\mathcal L(\mathcal I_m)$ provides an upper bound, since the optimal contextual predictor can perform at least as well as the trained masked student.
Teacher entropy $\mathbb E[H(\tilde p_i)]$ provides a lower bound, since uncertainty inherent in the categorical targets cannot be eliminated by observing context.
Subtracting these quantities from the position-only loss yields the following estimates of the contextualization gain (Appendix~\ref{app:clarus_loss_bound}):
\begin{align}
\hat\Gamma_{\mathrm{lower}}
&=\mathcal L_{\mathrm{pos}}-\mathcal L(\mathcal I_m),
\label{eq:gain-estimate-lower}\\
\hat\Gamma_{\mathrm{upper}}
&=\mathcal L_{\mathrm{pos}}-\mathbb E[H(\tilde p_i)].
\label{eq:gain-estimate-upper}
\end{align}
The lower estimate measures the trained student's improvement over position-only prediction, while the upper estimate captures the maximum improvement permitted by teacher uncertainty relative to this baseline.

Figure~\ref{fig:dyn-gain} reveals a growing advantage for Clarus in contextualization gain.
From epoch 60 onward, Clarus's lower estimate exceeds DINOv2's upper estimate, providing empirical evidence that Clarus's targets benefit more from surrounding context. The position-only predictor is estimated from finite samples, so this separation does not certify an ordering of the population gains (Appendix~\ref{app:clarus_loss_bound}).
This is consistent with Equation~\eqref{eq:budget}, in which positional dependence and teacher uncertainty constrain the gain at a given marginal assignment entropy.
Combined with Clarus's stronger semantic structure (Figure~\ref{fig:codebook_teaser}), these results support our hypothesis that grounding the prototype space in visible content produces targets that reward meaningful contextualization.

\section{Diagnosing Local Collapse and Shortcuts}
\label{sec:local_collapse}
\begin{figure}[tb]
    \centering
    \input{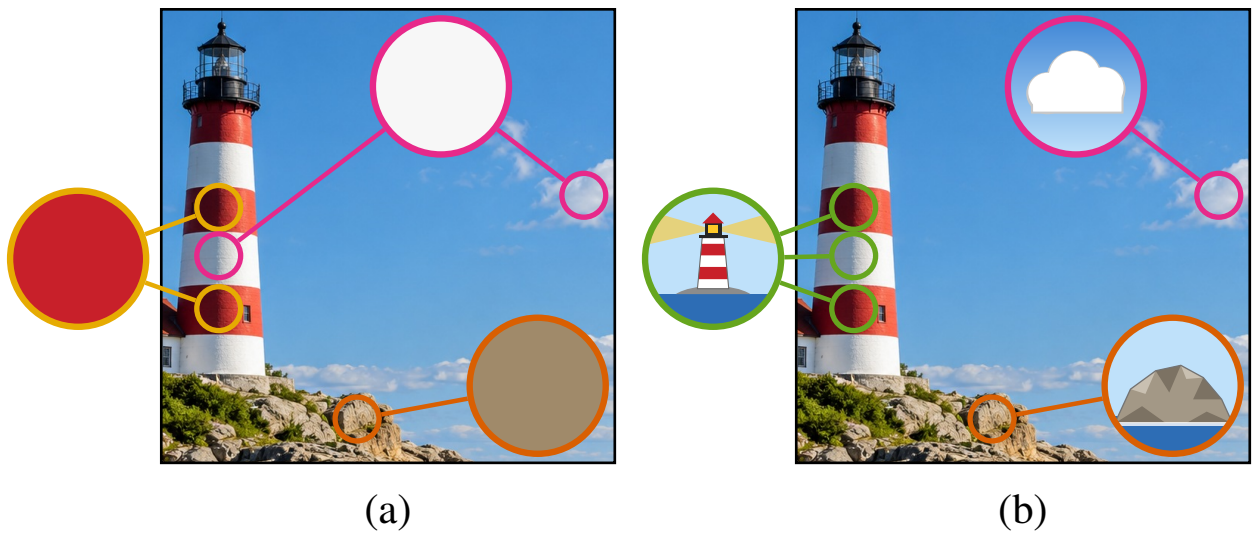}
    \caption{\textbf{Illustration of local collapse.} (a) Allowing $\mathcal{L}(\mathcal{I}_v)$ to update the encoder causes prototype assignments to collapse onto local appearance cues, which can satisfy visible-token alignment without contextual inference. (b) Stopping the gradients of $\mathcal{L}(\mathcal{I}_v)$ at the encoder prevents this shortcut, allowing contextualized, object-aligned assignments to emerge.}
    \label{fig:chrom_collapse}
\end{figure}
In Section~\ref{sec:clarus_design}, we motivated restricting visible-token alignment to the prototype head to prevent its gradients from directly encouraging reliance on local appearance cues.
Since both student and teacher observe the target patch, visible-token alignment can be satisfied without inferring information from surrounding context.
Figure~\ref{fig:chrom_collapse}  illustrates the resulting failure mode, which we term local collapse: prototype assignments become strongly dependent on low-level appearance cues such as color, while retaining little semantic structure.

To investigate this behavior, we compare models that differ only in whether the visible-token loss $\mathcal{L}(\mathcal{I}_v)$ updates the encoder, keeping all other training settings and initialization identical (Appendix~\ref{app:local_collapse}).
We track the semantic quality of the teacher's prototype assignments using codebook mIoU and their dependence on local appearance using color $R^2$, which measures how much patch-color variance is explained by the prototype assignments (Appendix~\ref{app:colour_texture}).
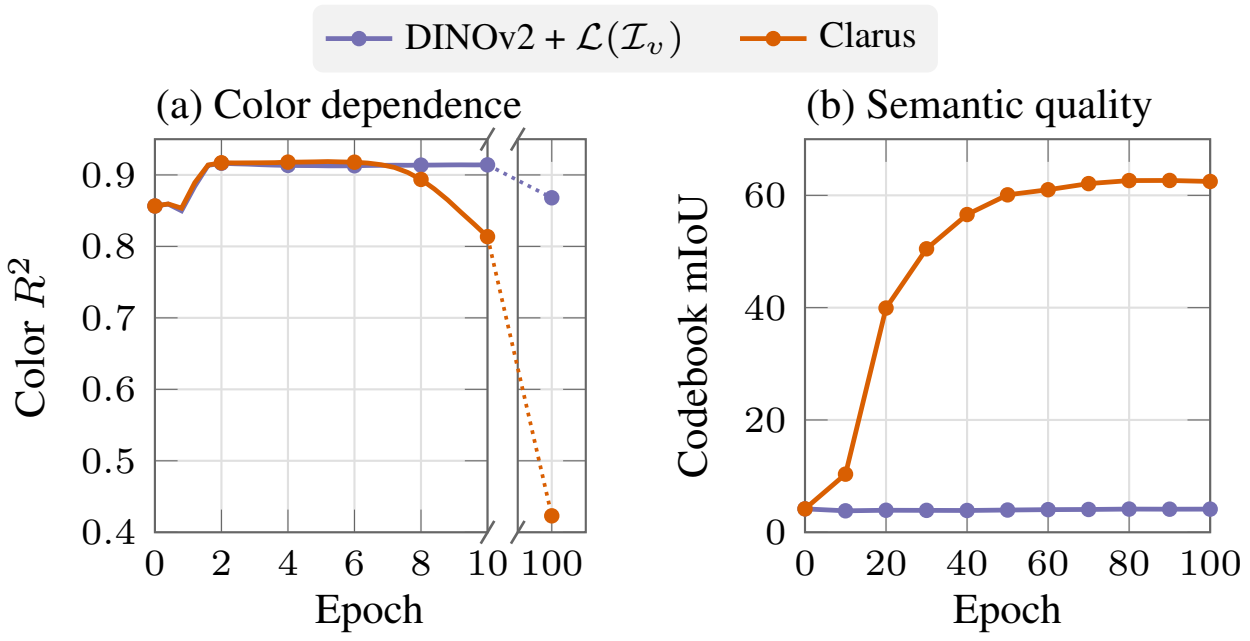
\begin{figure}[tb]
    \centering
    \pgfplotstableread{
  epoch colClarus colNosg colIndep mskClarus mskNosg mskIndep nmiClarus nmiNosg nmiIndep src
  0.0000 0.8565 0.8565 0.8565 1.0000 1.0000 1.0000 0.0863 0.0863 0.0863 src1
  0.4000 0.8594 0.8592 0.7815 0.9994 0.9994 0.9997 0.1393 0.1385 0.1317 src1
  0.8000 0.8535 0.8498 0.6715 0.9984 0.9984 0.9993 0.1493 0.1494 0.1297 src1
  1.2000 0.8893 0.8842 0.6588 0.9992 0.9992 0.9996 0.1641 0.1645 0.1482 src1
  1.6000 0.9139 0.9134 0.6660 0.9992 0.9996 0.9994 0.2268 0.2245 0.2020 src1
  2.0000 0.9170 0.9163 0.6173 0.9985 0.9995 0.9987 0.2315 0.2280 0.2054 src1
  2.4000 0.9168 0.9156 0.5944 0.9980 0.9996 0.9985 0.2328 0.2294 0.2057 src1
  2.8000 0.9169 0.9151 0.5948 0.9978 0.9996 0.9980 0.2332 0.2298 0.2078 src1
  3.2000 0.9170 0.9143 0.6073 0.9966 0.9995 0.9975 0.2330 0.2310 0.2106 src1
  3.6000 0.9172 0.9137 0.6215 0.9948 0.9993 0.9970 0.2336 0.2323 0.2141 src1
  4.0000 0.9179 0.9133 0.6353 0.9926 0.9991 0.9966 0.2344 0.2334 0.2172 src1
  4.4000 0.9180 0.9131 0.6453 0.9906 0.9988 0.9962 0.2361 0.2342 0.2198 src1
  4.8000 0.9183 0.9130 0.6539 0.9877 0.9984 0.9957 0.2377 0.2354 0.2227 src1
  5.2000 0.9187 0.9127 0.6589 0.9837 0.9979 0.9953 0.2394 0.2369 0.2252 src1
  5.6000 0.9182 0.9127 0.6630 0.9787 0.9972 0.9949 0.2418 0.2380 0.2266 src1
  6.0000 0.9178 0.9128 0.6665 0.9731 0.9966 0.9944 0.2451 0.2393 0.2283 src1
  6.4000 0.9166 0.9132 0.6688 0.9682 0.9958 0.9939 0.2484 0.2406 0.2298 src1
  6.8000 0.9143 0.9134 0.6693 0.9634 0.9950 0.9936 0.2529 0.2414 0.2312 src1
  7.2000 0.9105 0.9136 0.6702 0.9587 0.9940 0.9931 0.2578 0.2424 0.2323 src1
  7.6000 0.9035 0.9135 0.6709 0.9544 0.9929 0.9924 0.2636 0.2431 0.2335 src1
  8.0000 0.8937 0.9137 0.6704 0.9498 0.9915 0.9921 0.2714 0.2435 0.2352 src1
  8.4000 0.8804 0.9138 0.6698 0.9446 0.9901 0.9917 0.2804 0.2438 0.2364 src1
  8.8000 0.8651 0.9140 0.6690 0.9396 0.9884 0.9914 0.2908 0.2441 0.2374 src1
  9.2000 0.8478 0.9141 0.6680 0.9349 0.9868 0.9910 0.3028 0.2442 0.2389 src1
  9.6000 0.8310 0.9140 0.6655 0.9301 0.9852 0.9907 0.3164 0.2443 0.2399 src1
  10.0000 0.8136 0.9141 0.6637 0.9264 0.9832 0.9902 0.3310 0.2445 0.2408 src1
}{\lcDense}

\pgfplotstableread{
  epoch vocClarus vocNosg src
  0 4.1700 4.1700 src1
  10 10.3500 3.8200 src1
  20 39.9300 3.9200 src1
  30 50.4800 3.9000 src1
  40 56.5800 3.8800 src1
  50 60.0900 3.9600 src1
  60 61.0000 4.0300 src1
  70 62.0900 4.0600 src1
  80 62.6300 4.1300 src1
  90 62.6500 4.1100 src1
  100 62.4700 4.1200 src1
}{\lcVoc}

\begin{tikzpicture}
\begin{groupplot}[
  group style={group size=3 by 1, horizontal sep=0.2cm},
  clarusfig, scale only axis, height=2.6cm,
]
\nextgroupplot[panel title={fig:local_collapse-r2}{Color dependence}, width=2.2cm,
  xmin=0, xmax=10, xtick={0,2,...,10}, xlabel={Epoch}, xlabel style={xshift=0.32cm},
  ylabel={Color $R^2$}, ymin=0.40, ymax=0.95,
  ytick={0.40,0.50,0.60,0.70,0.80,0.90}, decimal yticks,
  top legend=lcLegend]
\addplot[modelDINO, mark=*, mark size=1pt, mark repeat=5] table[x=epoch, y=colNosg]{\lcDense};
\addlegendentry{DINOv2 + $\mathcal{L}(\mathcal{I}_v)$}
\addplot[modelClarus, mark=*, mark size=1pt, mark repeat=5] table[x=epoch, y=colClarus]{\lcDense};
\addlegendentry{Clarus}
\coordinate (lcN10) at (axis cs:10,0.9141);
\coordinate (lcC10) at (axis cs:10,0.8136);

\nextgroupplot[width=0.45cm,
  xmin=96, xmax=104, xtick={100}, ymin=0.40, ymax=0.95,
  ytick={0.40,0.50,0.60,0.70,0.80,0.90}, yticklabels={}]
\addplot[modelDINO, only marks, mark=*, mark size=1pt] coordinates {(100,0.868)};
\addplot[modelClarus, only marks, mark=*, mark size=1pt] coordinates {(100,0.423)};
\coordinate (lcN100) at (axis cs:100,0.868);
\coordinate (lcC100) at (axis cs:100,0.423);

\nextgroupplot[panel title={fig:local_collapse-voc}{Semantic quality}, width=2.68cm, xshift=\plotgap-0.2cm,
  xmin=0, xmax=100, xtick={0,20,...,100}, xlabel={Epoch},
  ylabel={Codebook mIoU}, ymin=0, ymax=70, ytick={0,20,40,60}]
\addplot[modelDINO, mark=*, mark size=1pt] table[x=epoch, y=vocNosg]{\lcVoc};
\addplot[modelClarus, mark=*, mark size=1pt] table[x=epoch, y=vocClarus]{\lcVoc};
\end{groupplot}

\draw[modelDINO, densely dotted, line width=0.7pt] (lcN10) -- (lcN100);
\draw[modelClarus, densely dotted, line width=0.7pt] (lcC10) -- (lcC100);
\foreach \corner in {group c1r1.south east, group c1r1.north east, group c2r1.south west, group c2r1.north west}
  \draw[figline, line width=0.5pt] ([xshift=-0.045cm, yshift=-0.075cm]\corner) -- ([xshift=0.045cm, yshift=0.075cm]\corner);

\toplegend{lcLegend}
\end{tikzpicture}%
\caption{\textbf{Local collapse.} (a) Color $R^2$ and (b) codebook mIoU throughout training. Without encoder stop-gradient, assignments remain color-dependent and semantic quality stays near random initialization. Clarus escapes this state and progressively acquires semantic structure.}
\label{fig:local_collapse}
\vspace{-10pt}
\end{figure}

As shown in Figure~\ref{fig:local_collapse}, both models exhibit strong color dependence early in training.
However, when visible-token alignment updates the encoder, this dependence persists throughout training, while codebook mIoU remains near that of a randomly initialized teacher.
In contrast, stopping visible-token gradients at the encoder allows the assignments to move away from local color cues and progressively acquire semantic structure.
These results demonstrate that, under the standard DINOv2 training recipe, visible-token alignment induces local collapse when its gradients update the encoder, despite the continued presence of the masked prediction objective. Restricting these gradients to the prototype head prevents this failure mode.

\noindent\textbf{Effect of increased observation asymmetry.}
Prior methods incorporating visible-token supervision employ additional mechanisms that increase observation asymmetry, including higher masking ratios in iBOT++~\citep{cao2026tipsv2} and independent photometric augmentations in JEM~\citep{seitzer2026scalable}.
We investigate whether these mechanisms mitigate local shortcuts within our framework, comparing models with and without stop-gradient under otherwise identical configurations.

\begin{figure}[tb]
    \centering
\pgfplotstableread{
  epoch colNosg colCtxsg vocNosg vocCtxsg src
  0 0.8287 0.8287 4.1700 4.1800 src1
  10 0.7793 0.6534 8.3000 13.2700 src1
  20 0.7648 0.6135 26.8500 31.4000 src1
  30 0.7311 0.5396 34.2900 37.1900 src1
  40 0.6892 0.4916 39.2500 44.0900 src1
  50 0.6702 0.4423 41.8100 47.8700 src1
  60 0.6640 0.4085 45.3300 51.8600 src1
  70 0.6595 0.3970 46.6200 52.8800 src1
  80 0.6563 0.3921 47.4700 53.8200 src1
  90 0.6592 0.3969 47.1200 54.0300 src1
  100 0.6596 0.3973 46.8800 55.0000 src1
}{\ipData}

\begin{tikzpicture}
\begin{groupplot}[
  group style={group size=2 by 1, horizontal sep=\plotgap},
  clarusfig, width=0.525\columnwidth-0.2cm, height=3.7cm, xmin=0, xmax=100, xtick={0,20,...,100},
  xlabel={Epoch},
]
\nextgroupplot[panel title={fig:color_shortcut-r2}{Color dependence}, ylabel={Color $R^2$}, ymin=0.35, ymax=0.88,
  ytick={0.40,0.50,0.60,0.70,0.80}, decimal yticks,
  top legend=ipLegend]
\addplot[modelDINO, mark=*, mark size=1pt] table[x=epoch, y=colNosg]{\ipData};
\addlegendentry{iBOT++}
\addplot[modelClarus, mark=*, mark size=1pt] table[x=epoch, y=colCtxsg]{\ipData};
\addlegendentry{iBOT++ w/ SG}
\nextgroupplot[panel title={fig:color_shortcut-voc}{Semantic quality}, ylabel={Codebook mIoU}, ymin=0, ymax=62, ytick={0,20,40,60}]
\addplot[modelDINO, mark=*, mark size=1pt] table[x=epoch, y=vocNosg]{\ipData};
\addplot[modelClarus, mark=*, mark size=1pt] table[x=epoch, y=vocCtxsg]{\ipData};
\end{groupplot}
\toplegend{ipLegend}
\end{tikzpicture}%
\caption{\textbf{Local shortcuts under the iBOT++ recipe.} (a) Color $R^2$ and (b) codebook mIoU with 75\% masking and masked/visible loss weights of 1.5/0.5. Although complete collapse is avoided, stopping visible-loss gradients reduces color dependence and improves codebook mIoU by 8.1 points.}
\label{fig:color_shortcut}
\end{figure}
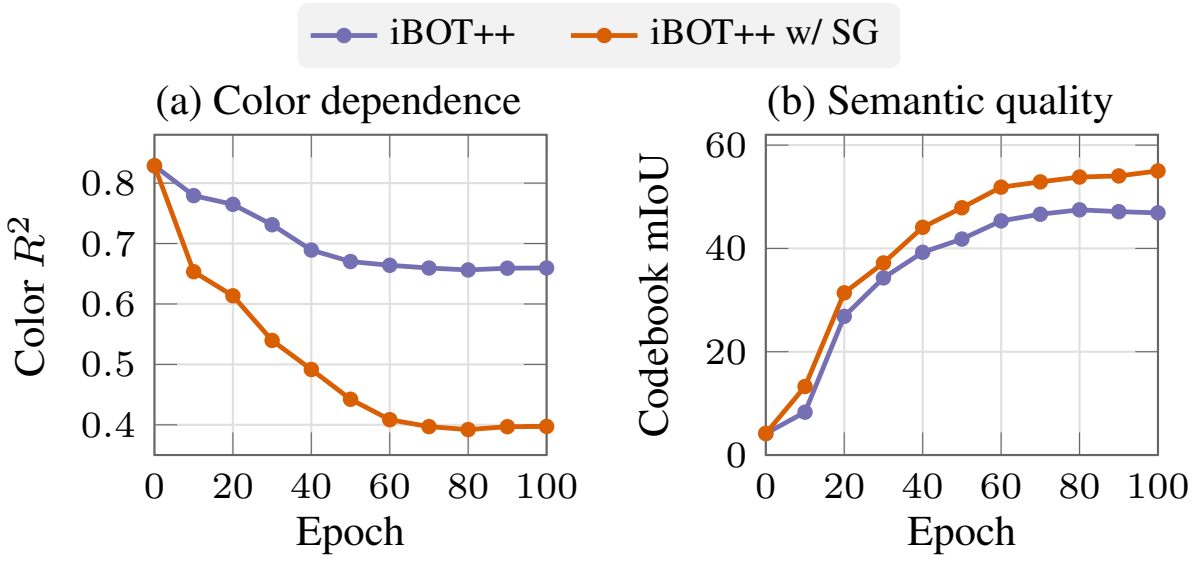

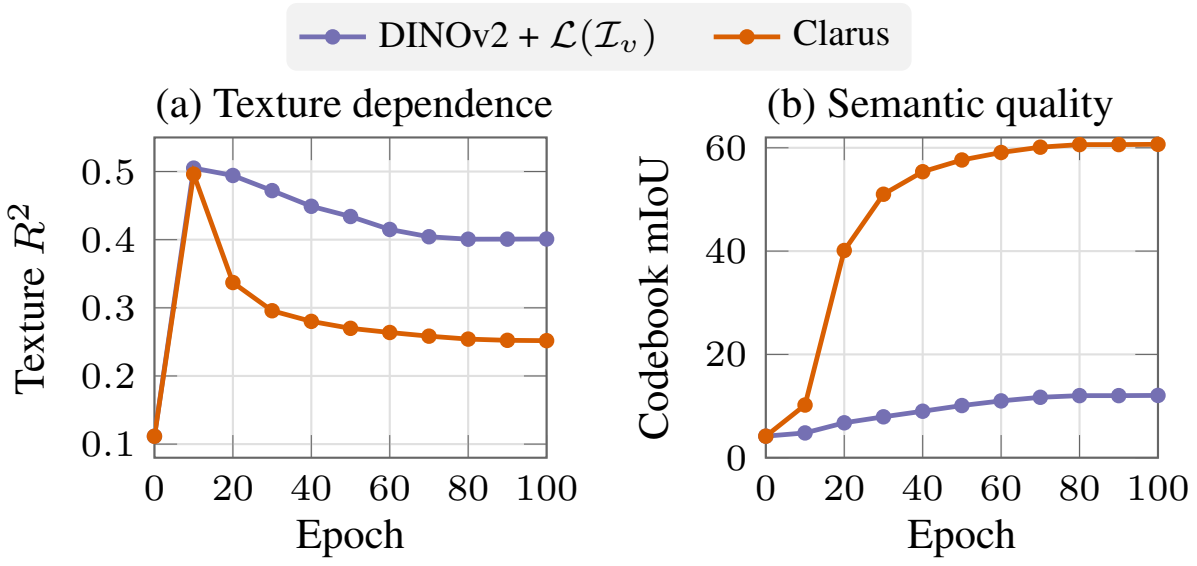
\begin{figure}
    \centering
    \pgfplotstableread{
  epoch texNosg texSg vocNosg vocSg src
  0 0.1115 0.1115 4.1700 4.1700 src1
  10 0.5050 0.4961 4.8000 10.2000 src1
  20 0.4942 0.3371 6.7600 40.1200 src1
  30 0.4720 0.2957 7.9200 51.0100 src1
  40 0.449 0.2801 9.0 55.3700 src1
  50 0.434 0.2699 10.1 57.6400 src1
  60 0.415 0.2638 11.0 59.0900 src1
  70 0.4043 0.2584 11.70 60.1200 src1
  80 0.4007 0.2541 12.02 60.6200 src1
  90 0.4008 0.2523 12.02 60.6200 src1
  100 0.401 0.2518 12.06 60.6700 src1
}{\indData}

\begin{tikzpicture}
\begin{groupplot}[
  group style={group size=2 by 1, horizontal sep=\plotgap},
  clarusfig, width=0.525\columnwidth-0.2cm, height=3.7cm, xmin=0, xmax=100, xtick={0,20,...,100},
  xlabel={Epoch}, unbounded coords=jump,
]
\nextgroupplot[panel title={fig:texture_shortcut-r2}{Texture dependence}, ylabel={Texture $R^2$}, ymin=0.08, ymax=0.55,
  ytick={0.10,0.20,0.30,0.40,0.50}, decimal yticks,
  top legend=indLegend]
\addplot[modelDINO, mark=*, mark size=1pt] table[x=epoch, y=texNosg]{\indData};
\addlegendentry{DINOv2 + $\mathcal{L}(\mathcal{I}_v)$}
\addplot[modelClarus, mark=*, mark size=1pt] table[x=epoch, y=texSg]{\indData};
\addlegendentry{Clarus}
\nextgroupplot[panel title={fig:texture_shortcut-voc}{Semantic quality}, ylabel={Codebook mIoU}, ymin=0, ymax=62, ytick={0,20,40,60}]
\addplot[modelDINO, mark=*, mark size=1pt] table[x=epoch, y=vocNosg]{\indData};
\addplot[modelClarus, mark=*, mark size=1pt] table[x=epoch, y=vocSg]{\indData};
\end{groupplot}
\toplegend{indLegend}
\end{tikzpicture}%
    \caption{\textbf{Local shortcuts under independent photometric augmentations. }(a) Texture $R^2$ and (b) codebook mIoU. Independent photometric transformations alleviate color collapse, but visible-token alignment remains susceptible to texture-based shortcuts. Encoder stop-gradient reduces this dependence and improves semantic codebook quality.}
\label{fig:texture_shortcut}
\end{figure}

Under TIPSv2's~\citep{cao2026tipsv2} iBOT++ recipe, with 75\% masking and its loss weights, complete local collapse is avoided (Figure~\ref{fig:color_shortcut}).
Nevertheless, teacher assignments remain substantially more dependent on patch color when visible-token gradients are allowed to update the encoder.
Stopping visible-token gradients at the encoder further reduces color dependence and improves codebook mIoU by 8.1 points, despite the higher masking ratio and reduced visible-loss weighting.
Similarly, independent photometric augmentations alleviate the color shortcut observed under the standard recipe, but assignments remain strongly dependent on low-level texture instead (Figure~\ref{fig:texture_shortcut}). Without encoder stop-gradient, codebook mIoU reaches only 12.1, compared with 60.7 when these gradients are stopped.
These results demonstrate that, within our framework, added observation asymmetry mitigates but does not eliminate local shortcuts.

Both JEM~\citep{seitzer2026scalable} and TIPSv2~\citep{cao2026tipsv2} also place greater weight on masked than visible supervision.
JEM explicitly weights masked and visible alignment by 0.8 and 0.2, respectively. In TIPSv2, the patch-level loss has weight 2 and is applied to all patches with 75\% masking, corresponding to effective masked and visible weights of 1.5 and 0.5 respectively under patch-averaged supervision.
This imbalance reduces the relative contribution of visible-token alignment to the encoder objective.
As independent photometric augmentations fail to prevent strong local shortcuts in our setting, these choices suggest that balancing masked and visible supervision may provide an additional mechanism for reducing the encoder's incentive to exploit local shortcuts.

Clarus instead separates the benefits of visible-token alignment from its direct influence on encoder optimization.
By restricting visible-token gradients to the prototype head, Clarus grounds the prototype space in observed visual content while leaving the encoder to be optimized by the original masked prediction and global objectives.
This allows masked and visible losses to be equally weighted without introducing the local collapse observed when both update the encoder (Figure~\ref{fig:local_collapse}).
Our results, therefore, suggest that, within iBOT-style MIM, a principal benefit of visible-token supervision lies in improving the target space rather than directly updating the encoder.

Although our experiments incorporate elements of the JEM~\citep{seitzer2026scalable} and TIPSv2~\citep{cao2026tipsv2} training recipes, their complete objectives differ from ours, and we cannot establish whether the same local shortcuts persist in those methods.
Investigating whether encoder stop-gradient can provide similar benefits within their original frameworks remains an interesting direction for future work.

\section{Results and Benchmarks}
\noindent\textbf{Experimental Setup.} We build on DINOv2~\citep{oquab2024dinov2} rather than DINOv3~\citep{simeoni2025dinov3}, which scales the same objective in model size, dataset size, and training duration and adds Gram anchoring to counter dense-feature degradation that arises at scale.
Since their released ViT-B checkpoints are distilled from 1.1B- and 7B-parameter teachers trained on non-public data, we leave scaling Clarus to this regime for future work.
Instead, we train Clarus with a ViT-B/14 encoder for 625k iterations on ImageNet-21k, following Franca's training protocol~\citep{venkataramanan2026franca}.
We compare against its released DINOv2 reproduction and Franca checkpoints, which provide controlled baselines under matched pretraining data and schedules.
We fine-tune Clarus with the same high-resolution fine-tuning (HRFT) protocol used for these baselines.
Clarus uses a patch-level codebook of 8,192 prototypes instead of DINOv2's 131,072, which in our ablation yields comparable downstream performance at substantially lower computational cost.
We report both checkpoints for classification, HRFT for dense prediction, and pretrained for instance recognition, where it performs better for all models.
Evaluation protocols and hyperparameter selection are identical across models.
Extended ablations and implementation details are provided in the appendix.

\noindent\textbf{Classification.}
We report classification and robustness results using both pretrained and high-resolution fine-tuned (HRFT) checkpoints in Table~\ref{tab:cls_comparison}.
Clarus consistently outperforms DINOv2 and remains competitive with Franca across fine-grained species classification on iNaturalist~\citep{vanhorn2018inaturalist,vanhorn2021benchmarking}, scene recognition on Places365~\citep{zhou2018places}, and ImageNet classification~\citep{deng2009imagenet} and robustness benchmarks~\citep{hendrycks2021natural,hendrycks2021many,wang2019learning}. Particularly strong k-NN performance suggests improved discriminability of the learned representations without training a task-specific classifier.
Clarus also achieves substantial gains on ImageNet-A and ImageNet-R, indicating improved robustness to challenging natural images and changes in visual appearance.
Interestingly, HRFT substantially reduces fine-grained  performance for DINOv2 and Franca, whereas Clarus retains most of its pretrained performance.
\begin{table}[tb]
\centering
\caption{Linear classification and robustness performance comparison across methods. Deltas are relative to DINOv2 under the same setting.}
\label{tab:cls_comparison}
\resizebox{\linewidth}{!}{%
\begin{tblr}{
  colspec={lccccccccccc},
  row{6,10}={bg=highlight},
}
\toprule
 & \SetCell[c=7]{c} \textsc{Classification} & & & & & & &
 \SetCell[c=3]{c} \textsc{Robustness} & & \\
\cmidrule[lr]{2-8}
\cmidrule[lr]{9-11}
\textsc{Method}
& \textsc{iNat18}
& \textsc{iNat21}
& \textsc{Places365}
& \textsc{$k$-NN}
& \textsc{IN-val}
& \textsc{IN-Real}
& \textsc{IN-v2}
& \textsc{IN-A}
& \textsc{IN-R}
& \textsc{Sketch} \\
\midrule
\textbf{Pretrained} & & & & & & & & & & \\
DINOv2
& \valn{70.4} & \valn{78.7} & \valn{55.9} & \valn{77.4} & \valn{80.9} & \valn{86.7} & \valn{\underline{71.3}}
& \valn{33.0} & \valn{\underline{44.6}} & \valn{30.6} \\
Franca
& \val{\textbf{72.2}}{1.8} & \val{\textbf{79.9}}{1.2} & \val{\textbf{56.5}}{0.6} & \val{\underline{78.0}}{0.6} & \val{\textbf{81.6}}{0.7} & \val{\underline{86.9}}{0.2} & \val{\underline{71.3}}{0.0}
& \val{\underline{39.0}}{6.0} & \val{44.3}{-0.3} & \val{\textbf{32.5}}{1.9} \\
Clarus
& \val{\underline{71.7}}{1.3} & \val{\underline{79.8}}{1.1} & \val{\underline{56.4}}{0.5} & \val{\textbf{78.6}}{1.2} & \val{\underline{81.4}}{0.5} & \val{\textbf{87.1}}{0.4} & \val{\textbf{71.4}}{0.1}
& \val{\textbf{40.0}}{7.0} & \val{\textbf{45.7}}{1.1} & \val{\underline{31.6}}{1.0} \\
\midrule
\textbf{HRFT} & & & & & & & & & & \\
DINOv2
& \valn{63.5} & \valn{74.2} & \valn{56.0} & \valn{74.4} & \valn{80.3} & \valn{86.1} & \valn{69.4}
& \valn{28.3} & \valn{40.1} & \valn{30.6} \\
Franca
& \val{\underline{68.2}}{4.7} & \val{\underline{77.1}}{2.9} & \val{\underline{56.2}}{0.2} & \val{\underline{78.4}}{4.0} & \val{\textbf{82.3}}{2.0} & \val{\textbf{87.6}}{1.5} & \val{\underline{72.2}}{2.8}
& \val{\underline{39.0}}{10.7} & \val{\underline{42.0}}{1.9} & \val{\textbf{32.2}}{1.6} \\
Clarus
& \val{\textbf{70.0}}{6.5} & \val{\textbf{78.2}}{4.0} & \val{\textbf{56.4}}{0.4} & \val{\textbf{79.4}}{5.0} & \val{\underline{82.1}}{1.8} & \val{\underline{87.5}}{1.4} & \val{\textbf{72.3}}{2.9}
& \val{\textbf{41.0}}{12.7} & \val{\textbf{45.0}}{4.9} & \val{\underline{31.5}}{0.9} \\
\bottomrule
\end{tblr}%
}
\vspace{-10pt}
\end{table}
\begin{table}[tb]
\centering
\caption{Instance-level retrieval and recognition performance. Deltas are relative to DINOv2.}
\label{tab:retrieval_clarus}
\resizebox{\linewidth}{!}{%
\begin{tblr}{
  colspec={lcccccccccc},
  row{5}={bg=highlight},
}
\toprule
& \SetCell[c=2]{c} \textsc{Oxford} &
& \SetCell[c=2]{c} \textsc{Paris} &
& \textsc{AT$^{\dagger}$}
& \SetCell[c=3]{c} \textsc{Met} & &
& \textsc{DF2$^{\ddagger}$}
& \textsc{INSTRE} \\
\cmidrule[lr]{2-3}
\cmidrule[lr]{4-5}
\cmidrule[lr]{6-6}
\cmidrule[lr]{7-9}
\cmidrule[lr]{10-10}
\cmidrule[lr]{11-11}
\textsc{Method}
& M & H & M & H & mAP & GAP & GAP$^{-}$ & Acc & Acc@20 & mAP \\
\midrule
DINOv2
& \valn{\underline{40.5}} & \valn{\underline{14.9}} & \valn{\underline{72.7}} & \valn{\underline{51.6}} & \valn{\underline{27.9}}
& \valn{\underline{20.6}} & \valn{\underline{46.4}} & \valn{\underline{51.0}} & \valn{\underline{34.6}} & \valn{\underline{46.8}} \\
Franca
& \val{39.2}{-1.3} & \val{11.8}{-3.1} & \val{70.5}{-2.2} & \val{47.6}{-4.0} & \val{22.6}{-5.3}
& \val{17.1}{-3.5} & \val{45.2}{-1.2} & \val{50.2}{-0.8} & \val{29.8}{-4.8} & \val{44.8}{-2.0} \\
Clarus
& \val{\textbf{46.3}}{5.8} & \val{\textbf{16.8}}{1.9} & \val{\textbf{74.6}}{1.9} & \val{\textbf{53.5}}{1.9} & \val{\textbf{33.9}}{6.0}
& \val{\textbf{31.8}}{11.2} & \val{\textbf{52.8}}{6.4} & \val{\textbf{56.3}}{5.3} & \val{\textbf{43.2}}{8.6} & \val{\textbf{54.2}}{7.4} \\
\bottomrule
\SetCell[c=8]{l}$\dagger$: AmsterTime, $\ddagger$: DeepFashion2
\end{tblr}%
}
\end{table}

\noindent\textbf{Instance Recognition.}
We report instance recognition results in Table~\ref{tab:retrieval_clarus}.
On Oxford and Paris~\citep{radenovic2018revisiting}, which evaluate landmark retrieval under varying difficulty levels, Clarus consistently outperforms both baselines.
We observe similar improvements on AmsterTime~\citep{yildiz2022amstertime}, where matching historical photographs to contemporary street views requires robustness to substantial changes in appearance and imaging conditions.
On the artwork recognition benchmark MET~\citep{ypsilantis2021met}, Clarus achieves particularly strong performance under the Global Average Precision (GAP) metric, which includes out-of-distribution distractor queries, suggesting improved discrimination between valid artwork matches and irrelevant predictions.
Clarus also substantially outperforms both baselines on DeepFashion2~\citep{ge2019deepfashion2}, which evaluates matching clothing items between consumer and shop images, and INSTRE~\citep{wang2015instre}, which tests retrieval of specific objects across variations in scale, occlusion, and background clutter.
Notably, Franca underperforms DINOv2 across all instance recognition benchmarks, despite its improvements in classification.

\noindent\textbf{Segmentation and Depth.}
We evaluate dense representation quality through semantic segmentation, video object segmentation, and monocular depth estimation (Table~\ref{tab:seg_depth_comparison}).
Linear segmentation (Lin. Seg.) on VOC~\citep{everingham2012pascal} and ADE20K~\citep{zhou2017scene} measures the semantic separability of frozen patch features, while in-context segmentation evaluates label transfer without task-specific training. Following the Hummingbird protocol~\citep{balazevic2023towards,pariza2024hummingbird}, we predict segmentations through $k$-NN retrieval on patch features paired with segmentation labels.
Clarus yields the strongest linear segmentation performance, improving upon DINOv2 on in-context segmentation, while remaining competitive with Franca.

On video object segmentation (VOS) on DAVIS~\citep{ponttuset20172017}, which requires propagating object masks across frames, Clarus outperforms both baselines, indicating stronger spatial and temporal correspondence.
We further evaluate geometric information through monocular depth estimation on NYUv2~\citep{silberman2012indoor} and KITTI~\citep{geiger2013vision}.
Clarus matches Franca on indoor depth estimation while achieving the strongest performance on outdoor scenes.
Together, these results demonstrate that Clarus's improvements in target quality are accompanied by stronger performance across semantic and geometric dense prediction tasks.
\begin{table}[tb]
\centering
\caption{Segmentation and monocular depth estimation performance comparison across methods. Lower RMSE and higher $\delta_1$ indicate better depth performance. Deltas are relative to DINOv2.}
\label{tab:seg_depth_comparison}
\resizebox{\linewidth}{!}{%
\begin{tblr}{
  colspec={lccccccccc},
  row{6}={bg=highlight},
}
\toprule
& \SetCell[c=2]{c} Lin. Seg. & & \SetCell[c=2]{c} In-Context & & VOS & \SetCell[c=4]{c} Depth & & & \\
\cmidrule[lr]{2-3}
\cmidrule[lr]{4-5}
\cmidrule[lr]{6-6}
\cmidrule[lr]{7-10}
& & & & & & \SetCell[c=2]{c} NYUv2 & & \SetCell[c=2]{c} KITTI & \\
\cmidrule[lr]{7-8}
\cmidrule[lr]{9-10}
Method & VOC & ADE20K & VOC & ADE20K & $\mathcal{J}\&\mathcal{F}$ & RMSE $\downarrow$ & $\delta_1$ $\uparrow$ & RMSE $\downarrow$ & $\delta_1$ $\uparrow$ \\
\midrule
DINOv2
& \valn{81.6} & \valn{42.6}
& \valn{74.9} & \valn{34.6}
& \valn{76.0}
& \valn{\underline{0.53}} & \valn{\underline{0.78}} & \valn{\underline{3.62}} & \valn{0.88} \\
Franca
& \val{\underline{82.3}}{0.7} & \val{\underline{43.8}}{1.2}
& \val{\textbf{77.7}}{2.8} & \val{\textbf{36.4}}{1.8}
& \val{\underline{76.3}}{0.3}
& \valr{\textbf{0.50}}{-0.03} & \val{\textbf{0.81}}{0.03} & \valr{3.69}{0.07} & \val{\underline{0.89}}{0.01} \\
Clarus
& \val{\textbf{82.8}}{1.2} & \val{\textbf{44.7}}{2.1}
& \val{\underline{77.0}}{2.1} & \val{\textbf{36.4}}{1.8}
& \val{\textbf{77.8}}{1.8}
& \valr{\textbf{0.50}}{-0.03} & \val{\textbf{0.81}}{0.03} & \valr{\textbf{3.47}}{-0.15} & \val{\textbf{0.90}}{0.02} \\
\bottomrule
\end{tblr}%
}
\end{table}
\begin{table}[tb]
\centering
\caption{Visual correspondences. Deltas are relative to DINOv2.}
\label{tab:correspondences}
\resizebox{\linewidth}{!}{%
\begin{tblr}{
  colspec={lccccccccccc},
  row{5}={bg=highlight},
}
\toprule
 & \SetCell[c=3]{c} \textsc{SPair-71k} & &
 & \SetCell[c=4]{c} \textsc{NAVI} & & &
 & \SetCell[c=3]{c} \textsc{SOCO} & & \\
\cmidrule[lr]{2-4}
\cmidrule[lr]{5-8}
\cmidrule[lr]{9-11}
\textsc{Method}
& \textsc{vp0}
& \textsc{vp1}
& \textsc{vp2}
& \textsc{0--30$^\circ$}
& \textsc{30--60$^\circ$}
& \textsc{60--90$^\circ$}
& \textsc{90--120$^\circ$}
& \textsc{CC}
& \textsc{SOC}
& \textsc{X-SOC} \\
\midrule
DINOv2
& \valn{41.6} & \valn{40.2} & \valn{40.3}
& \valn{87.5} & \valn{59.1} & \valn{37.4} & \valn{25.3}
& \valn{60.4} & \valn{38.8} & \valn{35.1} \\
Franca
& \val{\underline{44.2}}{2.6} & \val{\textbf{42.7}}{2.5} & \val{\textbf{43.2}}{2.9}
& \val{\underline{90.4}}{2.9} & \val{\underline{62.2}}{3.1} & \val{\underline{39.5}}{2.1} & \val{\underline{27.3}}{2.0}
& \val{\underline{65.0}}{4.6} & \val{\underline{42.5}}{3.7} & \val{\underline{38.3}}{3.2} \\
Clarus
& \val{\textbf{46.4}}{4.8} & \val{\textbf{42.7}}{2.5} & \val{\underline{41.7}}{1.4}
& \val{\textbf{91.4}}{3.9} & \val{\textbf{65.9}}{6.8} & \val{\textbf{42.7}}{5.3} & \val{\textbf{29.3}}{4.0}
& \val{\textbf{67.5}}{7.1} & \val{\textbf{45.0}}{6.2} & \val{\textbf{39.8}}{4.7} \\
\bottomrule
\end{tblr}%
}
\vspace{-10pt}
\end{table}

\noindent\textbf{Semantic and Geometric Correspondences.}
We evaluate visual correspondences on SPair-71k~\citep{min2019spair}, NAVI~\citep{jampani2023navi}, and SOCO~\citep{dunkel2026soco} (Table~\ref{tab:correspondences}). SPair-71k evaluates semantic correspondences across object instances under varying viewpoints, where Clarus consistently improves upon DINOv2 and remains competitive with Franca.
NAVI evaluates geometric correspondence across views of the same object using 3D-grounded annotations.
Clarus outperforms both baselines across all viewpoint ranges, with substantial improvements under large viewpoint changes.

SOCO evaluates three complementary correspondence tasks: concept correspondence (CC), which matches local semantic concepts; semantic object correspondence (SOC), which additionally requires identifying their correct object-relative positions; and cross-category SOC (Cross-SOC), which extends matching across related object categories.
Clarus achieves the strongest performance across all three tasks, but exhibits a similar relative decline from CC to SOC as the baselines, suggesting that its gains primarily reflect improved semantic discrimination rather than stronger object-relative spatial reasoning.

\section{Related Work}
\noindent\textbf{Targets for Masked Image Modeling.}
Masked image modeling (MIM) learns visual representations by predicting missing image content from visible context. Existing approaches differ in prediction targets, from raw pixels~\cite{he2022masked,yang2026pursuit} and hand-crafted features such as HOG~\cite{wei2022masked}, to continuous latent representations~\cite{assran2023self,wu2025simplifying}, discrete visual tokens~\cite{bao2022beit}, and assignments to either non-parametric, memory-based codebooks~\cite{silva2025self,gidaris2024moca} or learned prototypes~\cite{darcet2025cluster,zhou2022ibot,govindarajan2023dino}.
iBOT~\cite{zhou2022ibot} adds learning signals via patch-level prototype assignments from an unmasked teacher, which a masked student is trained to predict.

This formulation was subsequently adopted by several state-of-the-art visual representation learning frameworks~\cite{oquab2024dinov2,simeoni2025dinov3,venkataramanan2026franca,fu2026vision}.
DINOv3~\cite{simeoni2025dinov3} scales DINOv2 in model size, dataset size, and training duration, identifies a loss of locality in \emph{dense features} at scale, and introduces Gram anchoring to preserve spatial structure.
Clarus instead investigates the semantic degradation of the patch-level \emph{prototype space}, addressing it through visually grounded prototype learning.
CAPI~\citep{darcet2025cluster} learns its prototypes through a separate teacher-side clustering objective, whereas Clarus retains the iBOT-style prototype head and grounds it in visible tokens while stopping their gradients at the encoder.
Prior work also investigated prototype redundancy arising from partial prototype collapse in prototype-based MIM~\cite{govindarajan2024partial,arteaga2026why}. We instead examine how the representations used to train the prototype head affect the semantic quality of its prediction targets.

\noindent\textbf{Positional Shortcuts in Masked Image Modeling.}
Recent studies have identified non-semantic positional artifacts in Vision Transformer~\citep{dosovitskiy2021image} representations~\cite{yang2024denoising}, and these artifacts persist across a range of MIM prediction targets and positional encoding schemes, including rotary positional embeddings~\cite{hjelkremtan2026suppressing}.
Several methods address these artifacts through post-hoc feature correction~\cite{yang2024denoising,venkataramanan2026franca,hjelkremtan2026suppressing,cuttano2026insid3}, while others discourage positional shortcuts during pretraining through position-wise assignment balancing~\cite{darcet2025cluster}, position-conditioned entropy regularization~\cite{seitzer2026scalable}, or stochastic positional embeddings~\cite{bar2024stochastic}.
Position-wise balancing, however, may impose a strong assumption, since natural images exhibit genuine spatial regularities, such as sky near the top of an image.
Clarus does not impose such an assumption; instead, reduced positional dependence emerges from grounding the prototype space in visual content.

\noindent\textbf{Visible-Token Supervision in Dense SSL.}
Recent work has demonstrated that extending dense prediction objectives to visible tokens can substantially improve representation quality \cite{murlabadia2026v,cao2026tipsv2,seitzer2026scalable}.
V-JEPA 2.1 \cite{murlabadia2026v} incorporates visible-token prediction into latent-space image and video pretraining, while TIPSv2 \cite{cao2026tipsv2} extends iBOT to visible patches through iBOT++ within a vision-language training framework.
Similarly, JEM \cite{seitzer2026scalable} aligns both visible and masked patches across partially overlapping views.
However, JEM and iBOT++ exhibit sensitivity to observation asymmetry: JEM suffers substantial performance degradation without independent photometric augmentations, while iBOT++ degrades considerably at lower masking ratios.
JEM additionally downweights visible-token supervision, while iBOT++ places greater aggregate weight on masked tokens through its high masking ratio.
We show that increasing observation asymmetry can mitigate local appearance shortcuts without necessarily eliminating them.
Clarus instead restricts visible-token gradients to the prototype head, grounding the target space in observed visual content without directly encouraging the encoder to exploit local appearance cues.

\section{Conclusion}
In this work, we investigated how the learned prototype space shapes the supervision provided by masked image modeling.
We observed that DINOv2's prototype space progressively loses semantic structure while teacher assignments become increasingly position-dependent, and identified a masked-to-visible readout mismatch as a potential explanation.
We introduced Clarus as a remedy, which grounds prototype learning in directly observed visual content through visible-token alignment while preventing its gradients from updating the encoder.
Our experiments demonstrate that this separation prevents local collapse under the standard DINOv2 recipe and reduces appearance-based shortcuts under increased observation asymmetry.
Our information-theoretic analysis characterized how positional dependence, teacher uncertainty, and recoverable visual information constrain contextual supervision.

Clarus produces more semantically informative targets with reduced positional dependence and stronger estimated contextualization gain, accompanied by improvements across diverse downstream tasks.
Together, our findings suggest that a central benefit of visible-token supervision in iBOT-style MIM lies in improving the targets the encoder learns to predict, rather than directly updating the encoder itself.

\section*{Acknowledgments}
This work was funded, in part, by RCN (the Research Council of Norway)
through Visual Intelligence, Centre for Research-based Innovation
(grant no.~309439), and FRIPRO (grant nos.~315029, 360068, 364649, and 359216).
The computations were performed, in part, on resources provided by
Sigma2---the National Infrastructure for High-Performance Computing
and Data Storage in Norway (Project~NN8104K).

\section*{LLM Usage Statement}
ChatGPT (OpenAI) and Claude (Anthropic) were extensively used to assist with research, experimental implementation, and manuscript preparation.
Their use included literature discovery, brainstorming experimental designs, code generation and editing, and carrying out multistep experimental tasks.
These tools were also used for generating initial text drafts, editing and polishing the manuscript, providing reviewer-style feedback, generating figures, and formatting tables and experimental results.
All AI-generated content, suggestions, and experimental outputs were manually reviewed and validated by the authors, who take full responsibility for the submitted work.

\bibliography{abrv,cv-ml-master}
\bibliographystyle{plainnat}

\appendix
\renewcommand\thetable{\Alph{section}.\arabic{table}}
\renewcommand\thefigure{\Alph{section}.\arabic{figure}}
\counterwithin{figure}{section}
\counterwithin{table}{section}
\counterwithin{equation}{section}

\newpage
\section{Limitations}
All experiments in this work use a ViT-B encoder, and we do not study how Clarus behaves with larger models or larger pretraining datasets.
Because the original DINOv2 models are trained on proprietary data, we compare against the DINOv2 and Franca checkpoints released by Franca~\cite{venkataramanan2026franca}, which are trained on public data under the same protocol that we follow.
This keeps the comparison controlled and reproducible, but it also means that absolute results are not directly comparable to those reported for the official DINOv2 models.
Since our primary aim is to understand how the construction of the prototype space shapes the supervision provided to masked tokens, we leave scaling model and data size to future work.
The analysis of contextual supervision also relies on empirical estimates.
The contextualization gain is estimated using a finite-sample position-only predictor and the trained masked student, so the interval reported in Figure~\ref{fig:dyn-gain} is an estimate rather than a certified bound on the population quantity defined in Equation~\eqref{eq:context-gain} (Appendix~\ref{app:clarus_loss_bound}).

\section{Implementation Details}
\label{app:impl}

\subsection{Pretraining}
\label{app:impl_pretraining}
We implement Clarus in the DINOv2 codebase~\citep{oquab2024dinov2} as extended by Franca~\citep{venkataramanan2026franca}, and pretrain on ImageNet-21k.
Table~\ref{tab:clarus_vitb_recipes} lists all pretraining hyperparameters.
Settings that Clarus does not introduce follow Franca's ViT-B/14 recipe for ImageNet-21k.
The main departures are that the patch-level head uses 8,192 rather than 131,072 prototypes (Appendix~\ref{app:abl_vocab}), that masks are drawn with DINOv2's block-wise generator rather than Franca's inverse block masking with circular shifts, and that we do not use Franca's nested Matryoshka projections.

\noindent\textbf{Schedules.}
We use two schedules that differ only in length.
The model evaluated in Tables~\ref{tab:cls_comparison}--\ref{tab:correspondences} is trained for 625k iterations, matching the schedule of the released DINOv2 and Franca baselines~\citep{venkataramanan2026franca}.
The analyses in Sections~\ref{sec:clarus_diagnosis}, \ref{sec:clarus_contextualization} and~\ref{sec:local_collapse} and the ablations in Appendix~\ref{app:ablations} use 125k iterations.
Following the codebase, we refer to 1,250 iterations as one epoch, so the two schedules correspond to 500 and 100 epochs. At a global batch size of 2,048, one such epoch covers 2.56M images, or about 19.5\% of the 13.15M images in ImageNet-21k.
In both schedules, the learning rate is warmed up linearly over the first 16\% of iterations and then decays with a cosine schedule, and the weight decay and teacher momentum follow cosine schedules over the full run. The teacher temperature is warmed up linearly over the first 37.5k iterations and then held constant.

\noindent\textbf{Patch-level objective.}
In every batch, half of the global crops, chosen at random, are masked block-wise with a masking ratio in $[0.1, 0.5]$, while the teacher observes all global crops unmasked.
The masked tokens of the masked crops form $\mathcal I_m$.
The visible tokens of both global crops form $\mathcal I_v$, that is, every token of an unmasked crop and the unmasked tokens of a masked crop (Appendix~\ref{app:abl_views} compares alternatives).
The visible student tokens are detached before the patch head (Equation~\eqref{eq:clarus_visible_stop}), so $\mathcal L(\mathcal I_v)$ updates only the student patch head $W_p$, comprising its projection MLP and prototypes.
The encoder receives gradients only from $\mathcal L(\mathcal I_c)$, $\mathcal L(\mathcal I_m)$ and the KoLeo regularizer, the same terms as in DINOv2.

\noindent\textbf{DINOv2 at 125k iterations.}
The DINOv2 model analyzed in Sections~\ref{sec:clarus_diagnosis} and~\ref{sec:clarus_contextualization} and used as a baseline in Appendix~\ref{app:ablations} is trained with the settings of Table~\ref{tab:clarus_vitb_recipes} except the Clarus block.
It therefore uses the same heads, including 8,192 patch-level prototypes, and differs from Clarus only in the absence of $\mathcal L(\mathcal I_v)$.

\begin{table*}[tb]
\centering
\caption{\textbf{Pretraining hyperparameters} of Clarus for (a) the 125k-iteration analyses and ablations and (b) the 625k-iteration model. Both use an identical configuration apart from the schedule length; the learning-rate warmup is kept at 16\% of training in both cases. The 125k-iteration DINOv2 baseline uses the settings in (a) without the Clarus block.}
\label{tab:clarus_vitb_recipes}
\begin{subtable}[t]{0.48\textwidth}
    \centering
    \caption{ViT-B, 125k iterations}
    \label{tab:clarus_recipe_vitb_125k}
    \scriptsize
    \begin{tabular}{ll}
        \toprule
        \textbf{Hyperparameter} & \textbf{Value} \\
        \midrule
        \multicolumn{2}{l}{\textbf{Architecture}} \\
        Encoder                             & ViT-B/14 \\
        FFN layer                           & SwiGLU \\
        LayerScale init.                    & $10^{-5}$ \\
        Stochastic depth                    & 0.1 \\
        Heads $W_c$, $W_p$                  & 3-layer MLP \\
        Bottleneck dim.\ ($W_c$ / $W_p$)    & 384 / 256 \\
        \# Prototypes ($W_c$ / $W_p$)          & 131,072 / 8,192 \\
        \addlinespace
        \multicolumn{2}{l}{\textbf{Optimization}} \\
        Iterations                          & 125k \\
        Batch size                          & 2,048 \\
        Optimizer                           & AdamW \\
        AdamW $(\beta_1, \beta_2)$          & $(0.9, 0.999)$ \\
        Peak LR                 & $7.06\times10^{-4}$ \\
        LR warmup                & 20k iterations \\
        Final LR                 & $10^{-6}$ \\
        Patch-embedding LR       & $0.2\,\times$ LR \\
        Weight decay                        & $0.04 \rightarrow 0.2$ \\
        Gradient clipping                   & 3.0 \\
        Prototypes frozen        & 1,250 iterations \\
        Teacher momentum                    & $0.994 \rightarrow 1$ \\
        Training dtype                           & fp16 \\
        Parallelism                           & FSDP \\
        \addlinespace
        \multicolumn{2}{l}{\textbf{Objective}} \\
        KoLeo weight $\lambda_k$            & 0.1 \\
        Student temperature $\tau_s$        & 0.1 \\
        Teacher temperature $\tau_t$        & $0.04 \rightarrow 0.07$ \\
        Target balancing                    & Sinkhorn--Knopp \\
        \addlinespace
        \multicolumn{2}{l}{\textbf{Clarus}} \\
        $\mathcal{L}(\mathcal{I}_v)$ views  & both global views \\
        Visible-token sampling ratio        & 100\% \\
        Encoder stop-gradient on $\mathcal{L}(\mathcal{I}_v)$ & \checkmark \\
        \addlinespace
        \multicolumn{2}{l}{\textbf{Data}} \\
        Dataset                             & ImageNet-21k  \\
        Global crops                        & $2 \times 224^2$ \\
        Global crop scale                   & $[0.32, 1.0]$ \\
        Local crops                         & $8 \times 98^2$ \\
        Local crop scale                    & $[0.05, 0.32]$ \\
        \bottomrule
    \end{tabular}
\end{subtable}
\hfill
\begin{subtable}[t]{0.48\textwidth}
    \centering
    \caption{ViT-B, 625k iterations}
    \label{tab:clarus_recipe_vitb_625k}
    \scriptsize
    \begin{tabular}{ll}
        \toprule
        \textbf{Hyperparameter} & \textbf{Value} \\
        \midrule
        \multicolumn{2}{l}{\textbf{Architecture}} \\
        Encoder                             & ViT-B/14 \\
        FFN layer                           & SwiGLU \\
        LayerScale init.                    & $10^{-5}$ \\
        Stochastic depth                    & 0.1 \\
        Heads $W_c$, $W_p$                  & 3-layer MLP \\
        Bottleneck dim.\ ($W_c$ / $W_p$)    & 384 / 256 \\
        \# Prototypes ($W_c$ / $W_p$)          & 131,072 / 8,192 \\
        \addlinespace
        \multicolumn{2}{l}{\textbf{Optimization}} \\
        Iterations                          & 625k \\
        Batch size                          & 2,048 \\
        Optimizer                           & AdamW \\
        AdamW $(\beta_1, \beta_2)$          & $(0.9, 0.999)$ \\
        Peak LR                  & $7.06\times10^{-4}$ \\
        LR warmup                & 100k iterations \\
        Final LR                 & $10^{-6}$ \\
        Patch-embedding LR       & $0.2\,\times$ LR \\
        Weight decay                        & $0.04 \rightarrow 0.2$ \\
        Gradient clipping                   & 3.0 \\
        Prototypes frozen        & 1,250 iterations \\
        Teacher momentum                    & $0.994 \rightarrow 1$ \\
        Training dtype                      & fp16 \\
        Parallelism                         & FSDP \\
        \addlinespace
        \multicolumn{2}{l}{\textbf{Objective}} \\
        KoLeo weight $\lambda_k$            & 0.1 \\
        Student temperature $\tau_s$        & 0.1 \\
        Teacher temperature $\tau_t$        & $0.04 \rightarrow 0.07$ \\
        Target balancing                    & Sinkhorn--Knopp \\
        \addlinespace
        \multicolumn{2}{l}{\textbf{Clarus}} \\
        $\mathcal{L}(\mathcal{I}_v)$ views  & both global views \\
        Visible-token sampling ratio        & 100\% \\
        Encoder stop-gradient on $\mathcal{L}(\mathcal{I}_v)$ & \checkmark \\
        \addlinespace
        \multicolumn{2}{l}{\textbf{Data}} \\
        Dataset                             & ImageNet-21k  \\
        Global crops                        & $2 \times 224^2$ \\
        Global crop scale                   & $[0.32, 1.0]$ \\
        Local crops                         & $8 \times 98^2$ \\
        Local crop scale                    & $[0.05, 0.32]$ \\
        \bottomrule
    \end{tabular}
\end{subtable}
\end{table*}

\subsection{High-resolution fine-tuning}
\label{app:impl_hrft}
We fine-tune the 625k-iteration model at higher resolution following the protocol and official implementation of Franca~\citep{venkataramanan2026franca}, which also produced the released high-resolution DINOv2 and Franca checkpoints.
Fine-tuning proceeds in two phases: 30k iterations with global and local crops of $364^2$ and $112^2$ pixels, followed by 10k iterations at $518^2$ and $168^2$ pixels.
Both phases use Franca's fine-tuning mixture of 1,444,270 images from ImageNet-1K, COCO, ADE20K, Pascal VOC 2012 and KITTI.

\subsection{Computational resources}
\label{app:impl_compute}
All models are trained on NVIDIA GH200 Grace Hopper Superchips with four GPUs per node.
Table~\ref{tab:compute} lists the number of GPUs and the training cost of each stage of the main model.
All Clarus 125k-iteration models in the main paper and Appendix~\ref{app:ablations} use the same 8-GPU configuration as the 625k-iteration pretraining, except the 131,072-prototype variant in Appendix~\ref{app:abl_vocab}, which requires 32 GPUs (Table~\ref{tab:vocab-size}).

\begin{table}[tb]
\centering
\caption{\textbf{Training cost.} GPU-hours are wall-clock time multiplied by the number of GPUs.}
\label{tab:compute}
\begin{tblr}{
  colspec={lccr},
}
\toprule
\textsc{Stage} & \textsc{GPUs} & \textsc{Wall-clock} & \textsc{GPU-hours} \\
\midrule
Pretraining, 625k iterations & 8  & 205.1\,h & 1,641 \\
HRFT phase 1, 30k iterations & 16 & 8.3\,h   & 132 \\
HRFT phase 2, 10k iterations & 32 & 2.6\,h   & 84 \\
\midrule
Pretraining, 125k iterations & 8  & 40.2\,h  & 321 \\
\bottomrule
\end{tblr}
\end{table}

\section{Information-theoretic analysis of patch targets}
\label{app:clarus_theory}

We derive the contextualization bounds, characterize positional collapse, and explain loss-based estimates of contextual information.

\subsection{Training-snapshot model and optimal log-loss}
\label{app:clarus_snapshot}

We restate the model and random variables to make the analysis self-contained. Let $f$ denote a student image encoder and $\tilde f$ its exponential moving-average (EMA) teacher. For an aligned token pair $i$, let $z_i=f(\cdot)_i$ and $\tilde z_i=\tilde f(\cdot)_i$ denote their token representations. An assignment head $W$, consisting of a projection and $K$ prototypes, maps token representations to prototype scores; $\tilde W$ is its EMA counterpart. The student and unbalanced teacher probabilities are
\begin{align}
p_i&=\operatorname{softmax}\!\big(W(z_i)/\tau_s\big),
\label{eq:app_clarus_probabilities}\\
\bar p_i&=\operatorname{softmax}\!\big(\tilde W(\tilde z_i)/\tau_t\big),
\label{eq:app_clarus_teacher_probabilities}
\end{align}
where $\tau_s$ and $\tau_t$ are temperatures. Sinkhorn--Knopp balances the teacher predictions over the assignment batch $\mathcal B$ formed by the teacher tokens of all aligned patch pairs, yielding $\tilde p_i=\operatorname{SK}(\{\bar p_j\}_{j\in\mathcal B})_i$. For a set $\mathcal I$ of aligned pairs, the soft-target cross-entropy is
\begin{equation}
\label{eq:app_clarus_alignment}
\mathcal L(\mathcal I)=-\frac{1}{|\mathcal I|}\sum_{i\in\mathcal I}\tilde p_i^\top\log p_i.
\end{equation}
DINOv2 aligns cross-view class-token pairs $\mathcal I_c$ and masked patch pairs $\mathcal I_m$; Clarus also aligns visible patch pairs $\mathcal I_v$. The analysis below holds for a fixed target distribution regardless of the gradient-routing rule.

For a same-view patch pair $i$ in an augmented image crop, let $X_i$ be the visual content of the target patch \emph{before masking} and $P_i$ its patch position (including the corresponding positional embedding). Let $\mathcal V_i$ index the patches visible to the student around the target location; for each $n\in\mathcal V_i$, $X_n$ and $P_n$ denote the visible patch's content and position. Define the student context as $C_i=\{(X_n,P_n)\}_{n\in\mathcal V_i}$. We distinguish the student and teacher's \emph{local} observations at the target position, denoted $O_i$ and $\tilde O_i$, from the student's context $C_i$. In a masked pair, $O_i=P_i$ and $\tilde O_i=(X_i,P_i)$: the student does not observe $X_i$, but the teacher does. In a visible pair, both local observations are $(X_i,P_i)$, although the student and teacher representations can differ. We use these local observations as information variables; they are not assumed to equal the final contextualized transformer representations.

All random variables refer to a randomly sampled aligned pair in a fixed training snapshot. Teacher parameters and the assignment head are held fixed, while images, augmentations, masks, batches, and aligned pairs are resampled according to the training procedure. Let $\tilde T_i$ collect \emph{all} teacher-side information determining the balanced target $\tilde p_i$, including other teacher tokens in the balancing batch. Introduce the auxiliary assignment $Y_i\sim\operatorname{Categorical}(\tilde p_i)$, with sampling noise independent of all other snapshot variables conditional on $\tilde T_i$. Therefore
\begin{align}
Y_i&\perp (O_i,C_i,X_i,P_i)\given\tilde T_i,
\label{eq:app_clarus_independence}\\
H(Y_i\given\tilde T_i)&=\mathbb E[H(\tilde p_i)].
\label{eq:app_clarus_target_entropy}
\end{align}
The auxiliary sampling is an analytical device: the conditional expectation of $-\log p_{i,Y_i}$ is $-\tilde p_i^\top\log p_i$, preserving the original soft-target loss.

For any unrestricted predictor $q(Y_i\given O_i,C_i)$, the minimum expected log-loss equals the conditional entropy:
\begin{subequations}
\label{eq:app_clarus_bayes}
\begin{align}
\mathcal L^\star
&=\min_q\mathbb E[-\log q(Y_i\given O_i,C_i)]\\
&=H(Y_i\given O_i,C_i)\\
&=H(Y_i)-I(Y_i;O_i)-I(Y_i;C_i\given O_i).
\end{align}
\end{subequations}
We call $\Gamma_{\mathcal I}=I(Y_i;C_i\given O_i)$ the \emph{contextualization gain}: it is the reduction in optimal log-loss made possible by the surrounding context beyond the local observation. For masked patch pairs, $O_i=P_i$ and, therefore, $\Gamma_{\mathcal I_m}=I(Y_i;C_i\given P_i)$.

\subsection{Information allocation and positional collapse}
\label{app:clarus_allocation}

Using the chain rule over $(O_i,C_i,\tilde T_i)$,
\begin{equation}
\label{eq:app_clarus_allocation}
\begin{aligned}
H(Y_i)
={}&I(Y_i;O_i)
+\underbrace{I(Y_i;C_i\given O_i)}_{\Gamma_{\mathcal I}}\\
&+I(Y_i;\tilde T_i\given O_i,C_i)
+\mathbb E[H(\tilde p_i)].
\end{aligned}
\end{equation}
Start from $H(Y_i)=I(Y_i;O_i,C_i,\tilde T_i)+H(Y_i\given O_i,C_i,\tilde T_i)$, expand the mutual information, and use Equation~\eqref{eq:app_clarus_target_entropy} to replace the final conditional entropy by $\mathbb E[H(\tilde p_i)]$. The four terms are, respectively: information available from the student's local observation, information additionally available from context, teacher information not recoverable from the student's observations, and teacher uncertainty. Each term is nonnegative. Combining Equation~\eqref{eq:app_clarus_allocation} with Equation~\eqref{eq:app_clarus_bayes} gives
\begin{equation}H(Y_i\given O_i,C_i)=I(Y_i;\tilde T_i\given O_i,C_i)+\mathbb E[H(\tilde p_i)]\ge\mathbb E[H(\tilde p_i)],
\end{equation}
so teacher uncertainty cannot be removed by any student observation.

For cross-view class-token alignment, the local class-token input is image-independent, so $I(Y_i;O_i)=0$ when $O_i$ is defined as that input. Predictive information in the student view must then be supplied through its image tokens. For masked patch alignment, $O_i=P_i$, and Equation~\eqref{eq:app_clarus_allocation} implies
\begin{equation}
\label{eq:app_clarus_budget}
I(Y_i;P_i)+\Gamma_{\mathcal I_m}
\le H(Y_i)-\mathbb E[H(\tilde p_i)].
\end{equation}
Thus, positional information and contextually useful information compete within the same target-information budget. Marginal balancing alone does not determine this allocation: a codebook may use every prototype while assigning them according to position.

The extreme case is \emph{positional collapse}. Suppose the balanced target distribution depends on the masked patch only through its position, $\tilde p_i=g(P_i)$. Conditional on $P_i$, the auxiliary target $Y_i$ is then independent of $C_i$, implying
\begin{equation}
\label{eq:app_clarus_poscollapse}
\Gamma_{\mathcal I_m}=I(Y_i;C_i\given P_i)=0.
\end{equation}
In this case $H(Y_i\given P_i)=\mathbb E[H(\tilde p_i)]$ and Equation~\eqref{eq:app_clarus_budget} holds with equality. Masking, therefore, does not, by itself, ensure that the teacher target rewards contextual inference.

\subsection{Recoverable visual content and positional dependence}
\label{app:clarus_recoverability}

Let $X_i$ denote the visual content of the masked patch in the common augmented crop. Expanding $I(Y_i;X_i,C_i\given P_i)$ in two orders gives
\begin{equation}
\label{eq:app_clarus_chain}
\begin{aligned}
&I(Y_i;X_i\given P_i)+I(Y_i;C_i\given X_i,P_i)\\
&\quad=I(Y_i;C_i\given P_i)+I(Y_i;X_i\given C_i,P_i).
\end{aligned}
\end{equation}
Rearranging and dropping the nonnegative term $I(Y_i;C_i\given X_i,P_i)$ yields
\begin{equation}
\label{eq:app_clarus_recoverable}
\Gamma_{\mathcal I_m}
\ge I(Y_i;X_i\given P_i)
-I(Y_i;X_i\given C_i,P_i).
\end{equation}
The first term measures target information about hidden visual content beyond position; the second subtracts the part that remains unknown even after observing the surrounding patches. Hence visual dependence contributes to the contextualization gain to the extent that it is recoverable from context. This bound does not distinguish semantic content from low-level appearance.

A related constraint quantifies the trade-off between positional and visual information exposed by the targets. Because $Y_i$ is conditionally independent of $(P_i,X_i)$ given $\tilde T_i$, data processing gives
\begin{subequations}
\label{eq:app_clarus_position_content}
\begin{align}
I(Y_i;P_i,X_i)
&\le I(Y_i;\tilde T_i)\\
&=H(Y_i)-\mathbb E[H(\tilde p_i)].
\end{align}
\end{subequations}
Applying the chain rule to the left side yields
\begin{equation}
\label{eq:app_clarus_position_cap}
\begin{aligned}
I(Y_i;P_i)\le {}& H(Y_i)-\mathbb E[H(\tilde p_i)]\\
&-I(Y_i;X_i\given P_i).
\end{aligned}
\end{equation}
At fixed marginal target entropy and teacher uncertainty, targets that encode more visual information conditional on position leave less capacity for positional dependence. This supports the goal of learning a content-sensitive readout from representations that directly observe the target patch. It is a constraint on the resulting assignments, not a proof that the optimization procedure must produce them.

\subsection{Loss-based interval for the contextualization gain}
\label{app:clarus_loss_bound}

For masked pairs, the definition of the gain gives
\begin{equation}
\label{eq:app_clarus_gain_identity}
\Gamma_{\mathcal I_m}
=H(Y_i\given P_i)-H(Y_i\given P_i,C_i).
\end{equation}
The masked student prediction $p_i^{(m)}$ (defined by the prototype head applied to the non-detached masked representation) is a function of the information available at the masked location, $(P_i,C_i)$. Since the true conditional distribution minimizes expected log-loss,
\begin{subequations}
\label{eq:app_clarus_logloss}
\begin{align}
H(Y_i\given P_i,C_i)
&\le\mathbb E[-\log p_{i,Y_i}^{(m)}]\\
&=\mathbb E[-\tilde p_i^\top\log p_i^{(m)}]\\
&=\mathbb E[\mathcal L(\mathcal I_m)].
\end{align}
\end{subequations}
The last equality uses Equation~\eqref{eq:app_clarus_alignment}: averaging over a uniformly sampled masked pair recovers the mean masked alignment loss. Substitution into Equation~\eqref{eq:app_clarus_gain_identity} gives the lower bound. From Equation~\eqref{eq:app_clarus_budget} and $H(Y_i\given P_i)=H(Y_i)-I(Y_i;P_i)$, we obtain the upper bound. Together,
\begin{equation}
\label{eq:app_clarus_interval}
\begin{aligned}
&H(Y_i\given P_i)-\mathbb E[\mathcal L(\mathcal I_m)]\\
&\qquad\le \Gamma_{\mathcal I_m}\\
&\qquad\le H(Y_i\given P_i)-\mathbb E[H(\tilde p_i)],
\end{aligned}
\end{equation}
which follows from the preceding prediction-loss inequality and the information budget in Equation~\eqref{eq:app_clarus_budget}. The interval width is
\begin{equation}
\label{eq:app_clarus_kl_width}
\begin{aligned}
&\mathbb E[\mathcal L(\mathcal I_m)]-\mathbb E[H(\tilde p_i)]\\
&\quad=\mathbb E\!\left[D_{\mathrm{KL}}(\tilde p_i\Vert p_i^{(m)})\right]\ge0.
\end{aligned}
\end{equation}
It shrinks as the student matches the balanced teacher targets. The lower bound may be negative for a poorly matched student; in that case the trivial lower bound $\Gamma_{\mathcal I_m}\ge0$ is stronger.

\paragraph{Interpreting empirical estimates.}
The identities above involve population entropies and mutual information under the training-snapshot distribution. A finite-capacity position-only predictor $q(Y_i\given P_i)$ supplies a cross-entropy diagnostic, but in general
\begin{equation}
\label{eq:app_clarus_probe_ce}
H(Y_i\given P_i)
\le \mathbb E[-\log q(Y_i\given P_i)].
\end{equation}
Consequently, replacing $H(Y_i\given P_i)$ by position-prediction cross-entropy in Equation~\eqref{eq:app_clarus_interval} produces an empirical proxy, not automatically a certified lower bound on $\Gamma_{\mathcal I_m}$. Similarly, $H(Y_i)-\mathbb E[-\log q(Y_i\given P_i)]$ is a lower bound on positional mutual information, rather than an exact value unless the position predictor is Bayes-optimal. We, therefore, distinguish theoretical bounds from estimates constructed using learned predictors.

\section{Experimental details}
\label{app:experimental-details}
All evaluations keep the ViT-B/14 encoder frozen, and for Clarus we evaluate the EMA teacher.
Classification uses both pretrained and HRFT checkpoints, instance recognition uses pretrained checkpoints, and dense prediction uses HRFT checkpoints.
Image-level tasks use the class token at an input resolution of $224\times224$.
All dense evaluations use the final patch representations, except in-context segmentation and visual correspondence, which use the last-block patch tokens before the final LayerNorm, which we find perform better for these tasks for all models.
Protocols, hyperparameter grids and selection rules are identical for all models.

\subsection{Classification.}
\paragraph{Linear classification.}
We follow the linear evaluation protocol of DINOv2~\citep{oquab2024dinov2}.
Each linear classifier takes the class tokens of the last $n\in\{1,4\}$ blocks, concatenated, optionally together with the average-pooled patch tokens of the last block.
For each of these four feature sets, we train one classifier for each of the 13 learning rates in $\{10^{-5}, 2\times10^{-5}, 5\times10^{-5}, \ldots, 5\times10^{-2}, 10^{-1}\}$, scaled by the batch size divided by 256, so that 52 classifiers share one forward pass of the frozen backbone.
The classifiers are trained with SGD (momentum 0.9, no weight decay) and a cosine learning-rate schedule for 10 epochs at batch size 1{,}024, on random resized $224\times224$ crops with horizontal flipping.
Test images are bicubically resized to a short side of 256 and center-cropped to $224\times224$.
All classifiers are evaluated after every epoch, and we report the highest validation top-1 accuracy over classifiers and evaluation points.

We evaluate on ImageNet-1K~\citep{deng2009imagenet}, iNaturalist 2018~\citep{vanhorn2018inaturalist}, iNaturalist 2021~\citep{vanhorn2021benchmarking} and Places365~\citep{zhou2018places}.

\paragraph{$k$-NN classification.}
Following DINO~\citep{caron2021emerging}, we classify the ImageNet-1K validation images by weighted $k$-nearest-neighbour voting over the full training set.
Training and validation images are resized to a short side of 256 and center-cropped to $224\times224$ without augmentation, and each image is represented by its L2-normalized class token.
Each of the $k$ training images with the highest cosine similarity $s$ to a query votes for its class with weight $\exp(s/0.07)$.
We evaluate $k\in\{10, 20, 100, 200\}$ and report the best $k$ for each model.

\paragraph{Classification robustness.}
We apply the selected ImageNet-1K linear classifier without retraining to ImageNet-ReaL~\citep{beyer2020are}, ImageNet-V2~\citep{recht2019do}, ImageNet-Sketch~\citep{wang2019learning}, ImageNet-A~\citep{hendrycks2021natural} and ImageNet-R~\citep{hendrycks2021many}.
We report top-1 accuracy throughout.

\subsection{Instance Recognition and Retrieval}
Each image is represented by its L2-normalized class token, extracted at a single scale, and images are ranked by cosine similarity.
Images keep their aspect ratio and are downscaled, never upscaled, so that their longer side is at most 224 pixels for Oxford, Paris and AmsterTime and at most 518 pixels for Met, DeepFashion2 and INSTRE, with both sides rounded to multiples of the patch size.

On the revisited Oxford and Paris benchmarks~\citep{radenovic2018revisiting}, 70 queries, cropped to their annotated regions, are matched against 4{,}993 and 6{,}322 database images, respectively, without the 1M distractor set, and we report mAP under the Medium (M) and Hard (H) protocols.

AmsterTime~\citep{yildiz2022amstertime} matches 1{,}231 archival photographs with 1{,}231 street-view images of the same scenes, with one correct match per query, and we report mAP.

The Met artwork benchmark~\citep{ypsilantis2021met} contains 397{,}121 database exemplars of 224{,}408 artworks, and its 19{,}319 test queries comprise 1{,}003 photographs of Met exhibits and 18{,}316 distractor photographs.
Following the benchmark, descriptors are PCA-whitened to 512 dimensions using the database, and queries are classified with a non-parametric $k$-NN classifier: each artwork is scored by its highest cosine similarity among the $K$ nearest exemplars, and the prediction confidence is a softmax over these scores with temperature $t$.
We select $K\in\{1,2,3,5,7,10,15,20,50\}$ and $t\in\{0.01,0.1,1,5,10,15,20,25,30,50,100,500\}$ for each model by GAP on the validation queries, and report the global average precision over all test queries (GAP), over the Met queries only (GAP$^-$), and the top-1 accuracy on the Met queries.

For DeepFashion2~\citep{ge2019deepfashion2}, we evaluate consumer-to-shop retrieval on the validation split: 12{,}377 consumer clothing items, cropped to their annotated boxes, are queries against 36{,}961 shop items, and we report the fraction of queries for which the same item appears among the 20 nearest shop items (Acc@20).

On INSTRE~\citep{wang2015instre}, we use the standard split of 1{,}250 queries, cropped to their annotated boxes, and 27{,}293 database images, and report mAP.

\subsection{Segmentation}
\label{app:exp_segmentation}
\paragraph{Linear segmentation.}
Linear segmentation measures how linearly separable the spatial features are.
We train a single linear layer with batch normalization (a $1\times1$ convolution) on the frozen patch tokens of the last transformer block, without multi-scale feature concatenation.
The per-patch logits are bilinearly upsampled to the resolution of the ground-truth mask and trained with pixel-wise cross-entropy averaged over all pixels, with unlabeled pixels contributing zero.
Because linear-probe mIoU is sensitive to the optimizer step size, we tune the optimizer of the probe for every backbone, so that no backbone is favoured by a fixed setting that happens to suit it.

Each linear head is trained for 40{,}000 iterations at batch size 16 ($\approx$60 epochs on Pascal VOC and $\approx$32 on ADE20K).
Training images are randomly resized, with the short side set to $518\cdot r$ for a ratio $r$ drawn uniformly from $[0.5, 2.0]$, the long side capped at $2072\cdot r$ and the aspect ratio kept, and cropped to $518\times518$ pixels ($37\times37$ patches), with the crop re-sampled when a single class covers more than 75\% of it.
They are then flipped horizontally with probability 0.5, photometrically distorted, ImageNet-normalized and padded to $518\times518$.
The learning rate is warmed up linearly over 1{,}000 iterations from $10^{-6}$ of the base rate and then decays linearly to zero, updated every 800 iterations.

For the optimizer sweep, we train one linear head for each of the 20 combinations of AdamW learning rate in $\{10^{-4}, 3\times10^{-4}, 10^{-3}, 3\times10^{-3}, 10^{-2}\}$ and weight decay in $\{0, 10^{-4}, 10^{-3}, 10^{-2}\}$, with $(\beta_1, \beta_2) = (0.9, 0.999)$.
All heads start from the same initialization and see the same batches, sharing one forward pass of the frozen backbone.

Test images are resized to a short side of 518 (long side at most 2072) and segmented with a $518\times518$ sliding window at stride 259, with overlapping logits averaged and bilinearly upsampled to the original mask resolution.
We use single-scale testing without flipping.
Each head of the optimizer sweep is evaluated every 8{,}000 iterations, and we report the highest validation mIoU over its 20 configurations and five evaluation points, using the same grid and selection rule for every backbone.

On Pascal VOC 2012~\citep{everingham2012pascal} we train on the augmented training set and evaluate on the 1{,}449 validation images over 21 classes including background.
On ADE20K~\citep{zhou2017scene} we train on the training images and evaluate on the 2{,}000 validation images over 150 classes, ignoring the background label.

\paragraph{In-context semantic segmentation.}
We follow the Hummingbird protocol~\citep{balazevic2023towards} with the implementation of~\citep{pariza2024hummingbird}.
Images and masks are resized to $518\times518$ ($37\times37$ patches), using nearest-neighbour interpolation for the masks.
The memory bank is built from one augmented pass over the training set, with color jittering and random resized crops at scales $[0.5, 2.0]$, and stores every L2-normalized patch token together with its label distribution, given by the fraction of the patch's pixels belonging to each class.
For each validation patch, the 30 nearest memory entries are retrieved by exact inner-product search, and their label distributions are averaged with softmax weights over the cosine similarities at temperature 0.02.
The patch-level predictions are bilinearly upsampled to $518\times518$, and each pixel is assigned the most likely class.
The memory bank is built from the 10{,}582 augmented training images of Pascal VOC 2012 and the 20{,}210 training images of ADE20K, and we report mIoU on the respective validation sets.

\paragraph{Video object segmentation.}
We evaluate on the 30 validation videos of DAVIS-2017~\citep{ponttuset20172017} by propagating the ground-truth masks of the first frame with the label-propagation protocol of~\citep{jabri2020space,caron2021emerging}.
Frames are resized to a short side of 960 pixels, with both sides rounded to multiples of 14 ($69\times122$ patches for most videos).
Each patch of the current frame is compared to all patches of a context formed by the first frame and the seven preceding frames, and its soft label is the average of the soft labels of the five most similar context patches, weighted by $\exp(s/0.2)$ of their cosine similarity $s$, without restricting the spatial neighbourhood.
The soft labels are bilinearly upsampled to the frame resolution to obtain the mask, and the soft predictions of each frame join the context of later frames.
We report the mean of region similarity $\mathcal{J}$ and contour accuracy $\mathcal{F}$, computed following the official DAVIS evaluation.

\subsection{Monocular Depth Estimation}
A linear head, consisting of batch normalization followed by a $1\times1$ convolution, maps the patch tokens to 256 depth bins uniformly spaced in $[10^{-3}, d_{\max}]$, and the predicted depth is the average of the bin centers weighted by the normalized head outputs.
The head is trained with a scale-invariant logarithmic loss for 38{,}400 iterations at batch size 16, using AdamW with learning rate $3\times10^{-4}$ and weight decay $10^{-4}$, a one-cycle schedule with 12{,}800 warmup iterations, and gradient clipping at 35, following the public NYUv2 configuration of DINOv3~\citep{simeoni2025dinov3}; we use these settings for both datasets.
Training uses random crops of $416\times544$ pixels on NYUv2 and $352\times704$ pixels on KITTI, random rotations of up to $2.5^\circ$, horizontal flipping and brightness jittering.
Test images are processed at their native resolution, padded to multiples of 14, and predictions are averaged with those of the horizontally flipped image.
Pixels whose ground-truth depth exceeds $d_{\max}$, set to 10\,m on NYUv2 and 80\,m on KITTI, are ignored.
We report the root mean squared error (RMSE) and $\delta_1$, the fraction of pixels whose predicted and ground-truth depths differ by a factor below 1.25, both averaged over test images.
On NYUv2~\citep{silberman2012indoor}, we use the Eigen split with 24{,}230 training and 654 test images.
On KITTI~\citep{geiger2013vision}, we train on the 138 training drives of the official depth-prediction benchmark and evaluate on the 3{,}426 annotated frames of its 13 validation drives.

\subsection{Semantic and Geometric Correspondences}
All correspondence benchmarks use L2-normalized patch tokens and match each source keypoint to the target image by cosine similarity in one direction.
On SPair-71k~\citep{min2019spair}, we evaluate the 12{,}234 test pairs of 18 categories with both images resized to $798\times798$ ($57\times57$ patches).
A source keypoint is represented by the token of the patch that contains it, and its match is located by the windowed soft-argmax over the similarity map of~\citep{cuttano2026insid3}, with a Gaussian window of $\sigma=7$ patches around the maximum and temperature 0.04.
A match is correct if it lies within $0.1\cdot\max(h,w)$ of the annotated keypoint, where $h$ and $w$ are the height and width of the target bounding box (PCK@0.1), and we average the per-pair PCK over the pairs of each viewpoint-variation level (vp0--vp2) annotated in SPair-71k.

On NAVI~\citep{jampani2023navi}, we follow the geometric correspondence protocol of Probe3D~\citep{elbanani2024probing} on 555 image pairs of the same object from the in-the-wild collection, with relative rotations of up to $120^\circ$.
Images are cropped around the object and resized to $518\times518$, the features are bicubically upsampled to $129\times129$, and each source pixel with valid depth is matched to its nearest target pixel in feature space, keeping the 1{,}000 matches with the highest Lowe ratio weight.
A match is correct if the corresponding 3D points, aligned with the ground-truth relative pose, lie within 2\,cm of each other, and we report the recall averaged over the pairs in each bin of the relative rotation angle.

SOCO~\citep{dunkel2026soco} contains 4{,}000 images of 100 categories, arranged into 20{,}000 same-category and 20{,}000 cross-category pairs.
Images are padded to a square and resized to $798\times798$, the source descriptor is bilinearly sampled at the keypoint, and the match is the most similar target patch.
A match is correct if its error is below 0.1 times the longer side of the target bounding box.
Concept correspondence (CC) accepts any target keypoint of the same semantic concept, semantic object correspondence (SOC) requires the keypoint with the same name, and Cross-SOC applies the SOC criterion to the cross-category pairs.
Accuracies pool the keypoints of each category and are averaged over categories.
We bin the pairs by the absolute azimuth difference between their two images, using ImageNet3D~\citep{ma2024imagenet3d} annotations, into six $30^\circ$ bins from $0^\circ$ to $180^\circ$, and report the mean accuracy over bins; this uses the 8{,}745 same-category and 7{,}059 cross-category pairs whose images both carry azimuth annotations.

\section{Ablations and Diagnostic Analyses}
\label{app:ablations}
Unless otherwise specified, all ablations use the ViT-B/14 encoder trained for 125k iterations on ImageNet-21k, following the configuration in Table~\ref{tab:clarus_recipe_vitb_125k}.
We vary only the components under investigation, keeping the remaining training settings fixed.
We evaluate global representation quality through $k$-NN classification on ImageNet-1K and dense representation quality through in-context semantic segmentation on ADE20K and Pascal VOC.

\subsection{Choice of views for visible-token alignment}
\label{app:abl_views}
Following DINOv2~\citep{oquab2024dinov2}, we randomly mask half of the global views in each training batch.
While masked-token alignment operates exclusively on the masked tokens, Clarus can ground the prototype space using visible tokens from either the masked or unmasked global views, or both.
We investigate how the choice of views for $\mathcal{L}(\mathcal{I}_v)$ affects representation quality.

As shown in Table~\ref{tab:abl_views}, the choice of views has a limited effect on $k$-NN classification, with accuracy varying by at most 0.5 points across configurations.
However, applying visible-token alignment to both views yields the strongest dense representations, improving in-context segmentation by 1.1 and 1.6 mIoU on ADE20K
and Pascal VOC, respectively, over the best configuration using only one view.

These results suggest that visible tokens from masked and unmasked views provide complementary supervision for the prototype head.
We, therefore, apply visible-token alignment to both global views in Clarus.

\begin{table}[tb]
\centering
\caption{\textbf{Choice of views for visible-token alignment.}
We compare applying $\mathcal{L}(\mathcal{I}_v)$ to visible tokens from masked global views, unmasked global views,
or both.}
\label{tab:abl_views}
\begin{tblr}{
  colspec={lccc},
  row{4}={bg=highlight},
}
\toprule
View & IN1k & ADE20k & VOC \\
\midrule
Masked   & \textbf{74.4} & 27.8 & 67.0 \\
Unmasked & 73.9 & 27.7 & 67.7 \\
Both     & \underline{74.1} & \textbf{28.9} & \textbf{69.3} \\
\bottomrule
\end{tblr}
\end{table}

\subsection{Visible-token sampling ratio}
\label{app:abl_ratio}

We investigate how much visible-token supervision is needed to ground the prototype space in directly observed visual content.
We parameterize this choice by the \emph{visible-token sampling ratio}, defined as the percentage of visible tokens randomly sampled from each global view for $\mathcal{L}(\mathcal{I}_v)$.
Since its gradients are stopped at the encoder, varying the sampling ratio does not change which loss terms directly update
the encoder.

Table~\ref{tab:abl_ctx_ratio} shows that Clarus is robust to the amount of visible-token supervision.
Between sampling ratios of 20\% and 100\%, $k$-NN accuracy varies by only 0.1 points, while in-context segmentation varies by 0.3 and 0.8 mIoU on ADE20K and Pascal VOC, respectively.
Reducing the sampling ratio to 5\% primarily affects dense representation quality, decreasing Pascal VOC performance by 2.7 mIoU compared to using all visible tokens.

These results suggest that the benefits of grounding the prototype space can be obtained without aligning all visible tokens, providing flexibility in the computational requirements of Clarus.
We use all visible tokens in our main experiments, as this yields the strongest performance on Pascal VOC while maintaining comparable performance on the remaining benchmarks.
\begin{table}[tb]
\centering
\caption{\textbf{Effect of the visible-token sampling ratio.}
We vary the proportion of visible tokens participating in $\mathcal{L}(\mathcal{I}_v)$ across both global views.}
\label{tab:abl_ctx_ratio}
\begin{tblr}{
  colspec={lccc},
  row{5}={bg=highlight},
}
\toprule
Context sample ratio & IN1k & ADE20k & VOC \\
\midrule
5\%   & 73.8 & 28.6 & 66.6 \\
20\%  & \textbf{74.2} & 28.7 & 68.7 \\
40\%  & 74.1 & \textbf{29.0} & 68.5 \\
100\% & 74.1 & \underline{28.9} & \textbf{69.3} \\
\bottomrule
\end{tblr}
\end{table}

\subsection{Patch-level prototype vocabulary size}
\label{app:abl_vocab}
Introducing visible-token alignment increases the computational and memory requirements of the patch-level objective, as prototype scores must additionally be computed for visible tokens.
The large patch-level prototype vocabulary of 131,072 prototypes used in DINOv2~\citep{oquab2024dinov2} makes this particularly expensive.
We, therefore, investigate whether a smaller prototype vocabulary can accommodate visible-token alignment without compromising representation quality.

As shown in Table~\ref{tab:vocab-size}, reducing the patch-level vocabulary from $131{,}072$ to $8{,}192$ prototypes has a negligible effect on downstream performance.
At the same time, the smaller vocabulary substantially reduces computational requirements.
In our setup, the
131,072-prototype configuration uses 32 GH200 GPUs, compared to 8 GPUs for the 8,192-prototype configuration.
Despite using a quarter of the GPUs, the smaller configuration completes training in less wall-clock time, reducing total GPU hours from $1{,}521$ to $321$, a factor of approximately $4.7$.
Given the comparable downstream performance and substantially lower computational cost, we adopt the smaller patch-level vocabulary in Clarus.

\begin{table}[t]
\centering
\caption{\textbf{Effect of patch-level prototype vocabulary size.}
We compare downstream representation quality and computational cost when training Clarus with 131,072 and 8,192 patch-level prototypes.}
\label{tab:vocab-size}
\resizebox{\linewidth}{!}{%
\begin{tblr}{
  colspec={lcccrrr},
  row{3}={bg=highlight},
  cell{2}{7}={fg=red!80!black},
  cell{3}{7}={fg=green!50!black},
}
\toprule
\textsc{Vocab. Size} & \textsc{k-NN} & \textsc{ADE20k} & \textsc{VOC} & \textsc{Wall Time} & \textsc{\# GPUs} & \textsc{GPU Hours} \\
\midrule
131{,}072
& \valn{\underline{74.0}} & \valn{\textbf{29.1}} & \valn{\underline{68.8}}
& 47.5\,h & 32 & 1521\,h \\
8{,}192
& \val{\textbf{74.1}}{0.1} & \val{\underline{28.9}}{-0.2} & \val{\textbf{69.3}}{0.5}
& \textbf{40.2\,h} & \textbf{8} & \textbf{321\,h} \\
\bottomrule
\end{tblr}%
}
\end{table}

\subsection{Impact of Clarus components}
\label{app:abl_components}

We investigate the individual contributions of visible-token alignment and encoder stop-gradient by progressively introducing these components into DINOv2.
Importantly, all configurations use the same patch-level vocabulary of 8,192 prototypes, ensuring that the comparison is not confounded by differences in vocabulary size.

As shown in Table~\ref{tab:ablation}, introducing $\mathcal{L}(\mathcal{I}_v)$ without stopping its gradients at the encoder substantially degrades representation quality.
While ImageNet-1K $k$-NN accuracy decreases by 7.3 points, the degradation is considerably more pronounced for dense representations.
This is consistent with the local collapse diagnosed in Section~\ref{sec:local_collapse}, where visible-token alignment can be satisfied through local appearance cues without requiring contextualization.

Stopping the gradients of $\mathcal{L}(\mathcal{I}_v)$ at the encoder prevents this degradation and improves dense representation quality beyond that of DINOv2.

\noindent\textbf{Target diagnostics.}
Table~\ref{tab:ablation_diagnostics} relates these results to the properties of the teacher targets studied in Sections~\ref{sec:clarus_contextualization} and~\ref{sec:local_collapse}, evaluated on the same checkpoints.
Allowing $\mathcal L(\mathcal I_v)$ to update the encoder yields the least position-dependent and most confident targets of the three models, as well as the largest upper estimate of the contextualization gain.
Nevertheless, its codebook mIoU of 4.1 is close to that of a randomly initialized teacher (Appendix~\ref{app:colour_texture}), while its assignments explain 87\% of the variance in patch color.
These targets are therefore consistent with \ref{req:recoverable}--\ref{req:confidence}, but violate \ref{req:semantic}: they reward the contextual inference of local color rather than of semantic content.
Clarus combines low positional dependence and confident assignments with the highest codebook mIoU and the largest lower estimate of the contextualization gain, and its color $R^2$ of 0.41 remains far below that of the collapsed model.
DINOv2 produces the most position-dependent and least confident targets, and its low color $R^2$ is consistent with assignments that depend on position more than on appearance.

\begin{table}[t]
  \centering
\caption{\textbf{Impact of Clarus components.}
    We progressively introduce visible-token alignment and encoder stop-gradient into DINOv2.
    All configurations use 8,192 patch-level prototypes and are trained for
    125k iterations under otherwise identical settings.
    Deltas are relative to DINOv2.}
  \label{tab:ablation}
  \begin{tblr}{
    colspec={lccc},
    row{4}={bg=highlight},
  }
    \toprule
    \textsc{Method} & \textsc{$k$-NN} & \textsc{ADE20k} & \textsc{VOC} \\
    \midrule
    DINOv2
    & \valn{74.0} & \valn{28.0} & \valn{66.8} \\
    \,+ $\mathcal{L}(\mathcal{I}_v)$
    & \val{66.7}{-7.3} & \val{3.9}{-24.1} & \val{11.0}{-55.8} \\
    \midrule
    \,+ SG Encoder ($\mathcal{L}(\mathcal{I}_v)$) $=$ Clarus
    & \val{74.1}{0.1} & \val{28.9}{0.9} & \val{69.3}{2.5} \\
    \bottomrule
  \end{tblr}%
\end{table}

\begin{table}[t]
  \centering
  \caption{\textbf{Target diagnostics} of the models in Table~\ref{tab:ablation} after 125k iterations. Codebook mIoU is measured on Pascal VOC from prototype mixtures (Appendix~\ref{app:hummingbird}); positional mutual information $\hat I(Y_i;P_i)$, teacher entropy $\mathbb E[H(\tilde p_i)]$ and the contextualization-gain estimates (in nats) follow Appendix~\ref{app:position-measure}; color $R^2$ follows Appendix~\ref{app:colour_texture}.}
  \label{tab:ablation_diagnostics}
  \resizebox{\linewidth}{!}{%
  \begin{tblr}{
    colspec={lcccccc},
    row{4}={bg=highlight},
  }
    \toprule
    \textsc{Method} & \textsc{Codebook mIoU} & $\hat I(Y_i;P_i)$ & $\mathbb E[H(\tilde p_i)]$ & \textsc{Color} $R^2$ & $\hat\Gamma_{\mathrm{lower}}$ & $\hat\Gamma_{\mathrm{upper}}$ \\
    \midrule
    DINOv2                         & 31.6 & 2.11 & 2.19 & 0.28 & 3.04 & 4.70 \\
    \,+ $\mathcal{L}(\mathcal{I}_v)$ & 4.1  & 0.08 & 0.29 & 0.87 & 3.95 & 8.61 \\
    \midrule
    Clarus                         & 62.5 & 0.41 & 1.31 & 0.41 & 4.99 & 7.20 \\
    \bottomrule
  \end{tblr}%
  }
\end{table}

\subsection{In-context segmentation from soft prototype assignments}
\label{app:hummingbird}
To assess semantic content (\ref{req:semantic}), we evaluate how much semantic information the teacher's prototype readout exposes. The contextualization gain does not distinguish semantic content from low-level appearance (Section~\ref{sec:clarus_contextualization}), so we evaluate in-context segmentation on Pascal VOC 2012. Each teacher patch token is replaced by an assignment-weighted mixture of prototypes, so that retrieval relies only on the information exposed by the assignment head rather than on the full teacher representation.

\paragraph{Soft-assignment features.}
Let $\tilde z_j$ be the patch token of patch $j$ from the EMA teacher. We write the teacher's patch assignment head as $\tilde W_p(z)=\big(\tilde w_k^\top\tilde\phi(z)\big)_{k=1}^{K}$, where $\tilde\phi$ is the projection head, with $\ell_2$-normalized outputs in $\mathbb R^{256}$, and $\tilde w_k$ is the $k$-th prototype. The feature given to the protocol is the assignment-weighted mixture of prototypes,
\begin{align}
a_j&=\operatorname{softmax}\big(\tilde W_p(\tilde z_j)\big),
\label{eq:soft-assignment}\\
m_j&=\sum_{k=1}^{K}a_{j,k}\,\tilde w_k\in\mathbb R^{256}.
\label{eq:prototype-mixture}
\end{align}
Unlike the training target $\tilde p_j$, the distribution $a_j$ uses unit temperature and no Sinkhorn--Knopp balancing.
We run the in-context segmentation protocol of Appendix~\ref{app:exp_segmentation} unchanged, with the teacher encoder and its assignment head frozen, using $m_j$ in place of the patch tokens for both the memory bank and the queries.
The patch-token reference uses $\tilde z_j$.

\paragraph{Representation stages.}
To locate where semantic information is lost along the teacher's patch-level prediction pipeline, Table~\ref{tab:repr_stages} applies the same protocol to features taken at successive stages of the models trained for 125k iterations: the last-block patch tokens before the final LayerNorm, as in our other in-context segmentation results, the $\ell_2$-normalized projection-head outputs $\tilde\phi(\tilde z_j)$, and prototype mixtures with assignments $a_j^{(\tau)}=\operatorname{softmax}\big(\tilde W_p(\tilde z_j)/\tau\big)$ at unit temperature, as in Equation~\eqref{eq:soft-assignment}, and at the final teacher temperature $\tau_t=0.07$.
The latter are unbalanced assignments at the training teacher temperature rather than the training targets, since no Sinkhorn--Knopp balancing is applied.
The patch tokens of the two models differ by 2.5 mIoU.
For DINOv2, a large part of their semantic information is lost in the projection head, whose outputs reach 39.3 mIoU, and the prototype mixtures lose further structure, reaching 31.6 mIoU.
This is consistent with the masked-to-visible readout mismatch of Section~\ref{sec:clarus_diagnosis}: DINOv2 trains its patch head only on masked student tokens, whereas the teacher applies it to tokens that observe the visual content.
Clarus retains most of the semantic information of its patch tokens through the projection head and the prototype mixture, so that the gap between the two models grows from 2.5 mIoU for the patch tokens to 30.9 mIoU for the prototype mixtures.
Sharpening the assignments to the teacher temperature lowers both models but preserves a gap of 28.2 mIoU, so Clarus's advantage does not depend on unit-temperature mixing.

\begin{table}[tb]
\centering
\caption{\textbf{Semantic content along the teacher's patch-level prediction pipeline.} In-context segmentation mIoU on Pascal VOC using features from successive stages of the teacher's patch head after 125k iterations. Prototype mixtures use assignments at temperature $\tau$ without Sinkhorn--Knopp balancing. Deltas are relative to DINOv2.}
\label{tab:repr_stages}
\begin{tblr}{
  colspec={lcc},
}
\toprule
\textsc{Features} & \textsc{DINOv2} & \textsc{Clarus} \\
\midrule
Patch tokens                                       & \valn{66.8} & \val{\textbf{69.3}}{2.5} \\
Projection-head outputs $\tilde\phi(\tilde z_j)$   & \valn{39.3} & \val{\textbf{62.9}}{23.6} \\
Prototype mixtures, $\tau=1$                       & \valn{31.6} & \val{\textbf{62.5}}{30.9} \\
Prototype mixtures, $\tau=\tau_t=0.07$             & \valn{22.1} & \val{\textbf{50.3}}{28.2} \\
\bottomrule
\end{tblr}
\end{table}

\subsection{Measuring positional dependence, teacher uncertainty, and the contextualization gain}
\label{app:position-measure}
All three diagnostics use the teacher's balanced assignments $\tilde p_i$ on masked patch pairs $i\in\mathcal I_m$.

\paragraph{Evaluation protocol.}
For each model and checkpoint, we freeze the EMA teacher and its assignment head. We construct the position-only predictor on ImageNet-1K training images with the training augmentations and block-wise masking, masking both global views. We evaluate all diagnostics on ImageNet-1K validation images using two global views per image, with augmentations and masks fixed across models and checkpoints. All losses and entropies are averaged over the same masked pairs and computed at each checkpoint's teacher temperature, which follows a warmup schedule early in training.

\paragraph{Position-only predictor.}
For each spatial position $p$ and prototype $k$, we estimate the conditional target distribution by averaging the teacher's balanced assignments over the sampled masked pairs at that position,
\begin{equation}
\hat q_{\mathrm{pos}}(k\given p)=\frac{1}{N_p}\sum_{n\,:\,P^{(n)}=p}\tilde p^{(n)}_{k}\approx\Pr(Y_i=k\given P_i=p),
\label{eq:position-predictor}
\end{equation}
where $N_p$ is the number of sampled masked pairs at position $p$. This yields a lookup table of prototype distributions without training an additional model.

\paragraph{Positional mutual information.}
\label{app:pos_mi}
Let $\hat\pi(p)=N_p/\sum_{p'}N_{p'}$ be the empirical frequency of position $p$ and $\hat{\bar p}=\sum_p\hat\pi(p)\,\hat q_{\mathrm{pos}}(\cdot\given p)$ the marginal assignment distribution. We report the plug-in estimate
\begin{equation}
\hat I(Y_i;P_i)=\sum_p\hat\pi(p)\,D_{\mathrm{KL}}\big(\hat q_{\mathrm{pos}}(\cdot\given p)\,\big\|\,\hat{\bar p}\big),
\label{eq:positional-mi}
\end{equation}
computed from the training lookup table identically for all models and checkpoints. Larger values indicate stronger positional dependence.

\paragraph{Teacher uncertainty.}
We report teacher uncertainty as the mean entropy of the balanced targets, averaged over the masked pairs,
\begin{equation}
\mathbb E[H(\tilde p_i)]=\mathbb E\Big[-\sum_{k=1}^{K}\tilde p_{i,k}\log\tilde p_{i,k}\Big].
\label{eq:diagnostic-entropy}
\end{equation}

\paragraph{Contextualization gain interval.}
We evaluate the position-only predictor and the masked student against the same teacher targets,
\begin{align}
\mathcal L_{\mathrm{pos}}&=\mathbb E\big[-\tilde p_i^\top\log\hat q_{\mathrm{pos}}(\cdot\given P_i)\big],
\label{eq:diagnostic-loss-pos}\\
\mathcal L(\mathcal I_m)&=\mathbb E\big[-\tilde p_i^\top\log p_i\big].
\label{eq:diagnostic-loss-masked}
\end{align}
Replacing $H(Y_i\given P_i)$ by $\mathcal L_{\mathrm{pos}}$ in the loss-based interval of Equation~\eqref{eq:app_clarus_interval} gives the reported estimates
\begin{align}
\hat\Gamma_{\mathrm{lower}}&=\mathcal L_{\mathrm{pos}}-\mathcal L(\mathcal I_m),
\label{eq:diagnostic-gain-lower}\\
\hat\Gamma_{\mathrm{upper}}&=\mathcal L_{\mathrm{pos}}-\mathbb E[H(\tilde p_i)].
\label{eq:diagnostic-gain-upper}
\end{align}
The replacement leaves the interval width $\mathbb E[D_{\mathrm{KL}}(\tilde p_i\,\|\,p_i)]$ unchanged. Since $\mathcal L_{\mathrm{pos}}\geq H(Y_i\given P_i)$ by Equation~\eqref{eq:app_clarus_probe_ce}, both endpoints can exceed their population counterparts by the excess loss of the position-only predictor. The lookup table in Equation~\eqref{eq:position-predictor} is the optimal position-only predictor up to finite-sample error and is evaluated on held-out images, so this excess reflects only that error. We, therefore, report the interval as an estimate rather than a certified bound.

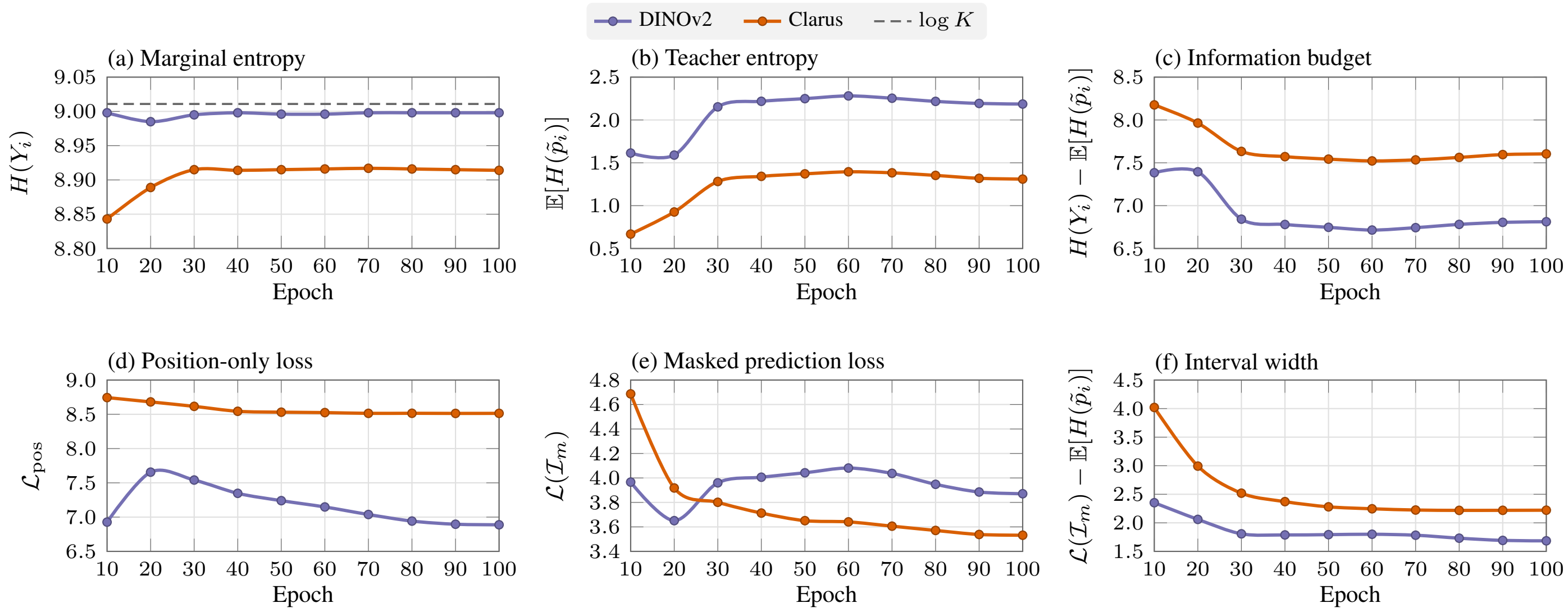
\begin{figure*}[tb]
  \pgfplotstableread{
epoch clarusHY clarusH clarusBudget clarusLpos clarusLm clarusWidth dinoHY dinoH dinoBudget dinoLpos dinoLm dinoWidth
10 8.843 0.668 8.176 8.744 4.687 4.020 8.998 1.614 7.384 6.927 3.966 2.352
20 8.889 0.926 7.964 8.681 3.918 2.993 8.985 1.590 7.395 7.656 3.651 2.060
30 8.915 1.282 7.633 8.616 3.801 2.519 8.995 2.153 6.842 7.541 3.960 1.807
40 8.914 1.342 7.572 8.544 3.713 2.371 8.998 2.218 6.780 7.347 4.006 1.788
50 8.915 1.371 7.543 8.531 3.651 2.280 8.996 2.249 6.747 7.240 4.042 1.793
60 8.916 1.395 7.522 8.525 3.641 2.246 8.996 2.281 6.715 7.148 4.081 1.800
70 8.917 1.383 7.534 8.514 3.606 2.224 8.998 2.254 6.743 7.038 4.037 1.783
80 8.916 1.353 7.563 8.515 3.571 2.218 8.998 2.217 6.781 6.942 3.948 1.731
90 8.915 1.319 7.596 8.513 3.538 2.219 8.998 2.193 6.805 6.896 3.885 1.692
100 8.914 1.310 7.604 8.514 3.532 2.221 8.998 2.186 6.812 6.888 3.871 1.685
}\infoBudgetTable

\centering
\begin{tikzpicture}[
  arm/.style={smooth, tension=0.55, line width=1.1pt, mark=*,
              mark size=1.4pt,
              mark options={solid, fill=#1, draw=#1!70!black, line width=0.4pt},
              color=#1},
  maxline/.style={figline, line width=0.7pt, dash pattern=on 3.5pt off 2pt},
]
\begin{groupplot}[
  group style={group size=3 by 2, horizontal sep=1.55cm, vertical sep=1.55cm},
  clarusfig, width=0.355\textwidth, height=3.6cm,
  xmin=10, xmax=100,
  xtick={10,20,...,100},
  xlabel={Epoch},
  clip=false,
]

\nextgroupplot[
  ymin=8.8, ymax=9.05, ytick distance=0.05,
  yticklabel style={/pgf/number format/fixed, /pgf/number format/precision=2, /pgf/number format/fixed zerofill},
  ylabel={$H(Y_i)$},
  panel title={fig:budget-hy}{Marginal entropy},
  top legend=budgetLegend,
]
\addplot[arm=modelDINO] table[x=epoch, y=dinoHY] {\infoBudgetTable};
\addlegendentry{DINOv2}
\addplot[arm=modelClarus] table[x=epoch, y=clarusHY] {\infoBudgetTable};
\addlegendentry{Clarus}
\addplot[maxline, domain=10:100, samples=2] {ln(8192)};
\addlegendentry{$\log K$}

\nextgroupplot[
  ymin=0.5, ymax=2.5, ytick distance=0.5,
  decimal yticks,
  ylabel={$\mathbb{E}[H(\tilde p_i)]$},
  panel title={fig:budget-h}{Teacher entropy},
]
\addplot[arm=modelDINO] table[x=epoch, y=dinoH] {\infoBudgetTable};
\addplot[arm=modelClarus] table[x=epoch, y=clarusH] {\infoBudgetTable};

\nextgroupplot[
  ymin=6.5, ymax=8.5, ytick distance=0.5,
  decimal yticks,
  ylabel={$H(Y_i)-\mathbb{E}[H(\tilde p_i)]$},
  panel title={fig:budget-budget}{Information budget},
]
\addplot[arm=modelDINO] table[x=epoch, y=dinoBudget] {\infoBudgetTable};
\addplot[arm=modelClarus] table[x=epoch, y=clarusBudget] {\infoBudgetTable};

\nextgroupplot[
  ymin=6.5, ymax=9, ytick distance=0.5,
  decimal yticks,
  ylabel={$\mathcal{L}_{\mathrm{pos}}$},
  panel title={fig:budget-lpos}{Position-only loss},
]
\addplot[arm=modelDINO] table[x=epoch, y=dinoLpos] {\infoBudgetTable};
\addplot[arm=modelClarus] table[x=epoch, y=clarusLpos] {\infoBudgetTable};

\nextgroupplot[
  ymin=3.4, ymax=4.8, ytick distance=0.2,
  decimal yticks,
  ylabel={$\mathcal{L}(\mathcal{I}_m)$},
  panel title={fig:budget-lm}{Masked prediction loss},
]
\addplot[arm=modelDINO] table[x=epoch, y=dinoLm] {\infoBudgetTable};
\addplot[arm=modelClarus] table[x=epoch, y=clarusLm] {\infoBudgetTable};

\nextgroupplot[
  ymin=1.5, ymax=4.5, ytick distance=0.5,
  decimal yticks,
  ylabel={$\mathcal{L}(\mathcal{I}_m)-\mathbb{E}[H(\tilde p_i)]$},
  panel title={fig:budget-width}{Interval width},
]
\addplot[arm=modelDINO] table[x=epoch, y=dinoWidth] {\infoBudgetTable};
\addplot[arm=modelClarus] table[x=epoch, y=clarusWidth] {\infoBudgetTable};

\end{groupplot}

\toplegend{budgetLegend}
\end{tikzpicture}
  \caption{\textbf{Information allocation during training} for DINOv2 and Clarus, trained for 125k iterations. (a)~Marginal assignment entropy, with its maximum $\log K$ for $K=8{,}192$ prototypes. (b)~Teacher entropy. (c)~Information budget of Equation~\eqref{eq:budget}. (d)~Position-only loss. (e)~Masked prediction loss. (f)~Width of the contextualization-gain interval, Equation~\eqref{eq:app_clarus_kl_width}. All quantities are in nats and computed as in Figure~\ref{fig:pos_degradation}.}
  \label{fig:info_budget}
\end{figure*}

\paragraph{Information allocation during training.}
Figure~\ref{fig:info_budget} shows how the quantities entering the budget of Equation~\eqref{eq:budget} and the interval of Equation~\eqref{eq:app_clarus_interval} evolve during training, computed on the same checkpoints and teacher targets as Figure~\ref{fig:pos_degradation}.
Both models use nearly the full codebook, with marginal assignment entropies close to $\log K=\log 8192\approx9.01$ nats (Figure~\ref{fig:budget-hy}), so their information budgets are determined mainly by teacher uncertainty.
Clarus's sharper teacher assignments therefore leave a larger budget than DINOv2's at every checkpoint, reaching 7.60 versus 6.81 nats after 100 epochs (Figure~\ref{fig:budget-budget}).
DINOv2's position-only loss decreases after epoch 20 as its targets become more position-dependent, whereas Clarus's remains within about 0.4 nats of its marginal entropy (Figure~\ref{fig:budget-lpos}).
Over the same period, Clarus's masked prediction loss decreases steadily, while DINOv2's increases until epoch 60 and decreases only late in training (Figure~\ref{fig:budget-lm}).
The interval width $\mathbb E[D_{\mathrm{KL}}(\tilde p_i\Vert p_i)]$ of Equation~\eqref{eq:app_clarus_kl_width} shrinks for both models as the masked prediction approaches the teacher targets (Figure~\ref{fig:budget-width}).

\paragraph{Sample-size convergence.}
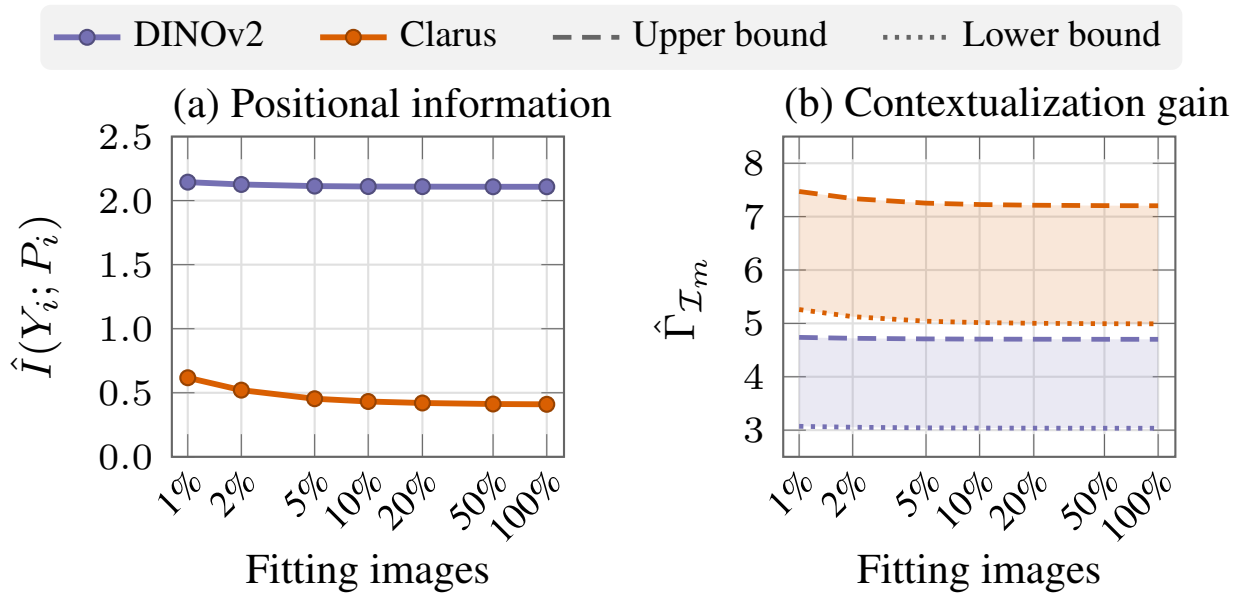
\begin{figure}[h]
  \pgfplotstableread{
images clarusMI clarusLo clarusUp dinoMI dinoLo dinoUp
12288 0.6173 5.2594 7.4712 2.1442 3.0718 4.7380
24576 0.5207 5.1261 7.3378 2.1260 3.0545 4.7207
63488 0.4535 5.0409 7.2526 2.1134 3.0430 4.7092
126976 0.4319 5.0149 7.2266 2.1100 3.0392 4.7054
256000 0.4203 5.0018 7.2136 2.1091 3.0372 4.7034
638976 0.4123 4.9943 7.2060 2.1081 3.0359 4.7021
1280000 0.4100 4.9919 7.2036 2.1080 3.0355 4.7017
}\sampleSizeTable

\centering
\begin{tikzpicture}[
  arm/.style={line width=1.1pt, mark=*,
              mark size=1.4pt,
              mark options={solid, fill=#1, draw=#1!70!black, line width=0.4pt},
              color=#1},
  upper/.style={line width=0.9pt, color=#1, mark=none,
                dash pattern=on 3.5pt off 2pt},
  lower/.style={line width=0.9pt, color=#1, mark=none,
                dash pattern=on 0.8pt off 1.4pt},
  band/.style={fill=#1, fill opacity=0.15, draw=none},
]
\begin{groupplot}[
  group style={group size=2 by 1, horizontal sep=\plotgap},
  set layers,
  clarusfig, width=0.525\columnwidth-0.2cm, height=3.7cm,
  xmode=log, xmin=10000, xmax=1600000,
  xtick={12288,24576,63488,126976,256000,638976,1280000},
  xticklabels={1\%,2\%,5\%,10\%,20\%,50\%,100\%},
  xticklabel style={rotate=45, anchor=north east, inner sep=1pt},
  xlabel={Fitting images},
  clip=false,
]

\nextgroupplot[
  ymin=0, ymax=2.5,
  ytick distance=0.5,
  decimal yticks,
  ylabel={$\hat{I}(Y_i;P_i)$},
  panel title={fig:conv-mi}{Positional information},
  top legend=convLegend,
]
\addplot[arm=modelDINO] table[x=images, y=dinoMI] {\sampleSizeTable};
\addlegendentry{DINOv2}
\addplot[arm=modelClarus] table[x=images, y=clarusMI] {\sampleSizeTable};
\addlegendentry{Clarus}
\addlegendimage{upper=figline}
\addlegendentry{Upper bound}
\addlegendimage{lower=figline}
\addlegendentry{Lower bound}

\nextgroupplot[
  ymin=2.5, ymax=8.5,
  ytick distance=1,
  ylabel={$\hat{\Gamma}_{\mathcal{I}_m}$},
  panel title={fig:conv-gain}{Contextualization gain},
]
\addplot[upper=modelDINO, name path=du, forget plot]
  table[x=images, y=dinoUp] {\sampleSizeTable};
\addplot[lower=modelDINO, name path=dl, forget plot]
  table[x=images, y=dinoLo] {\sampleSizeTable};
\addplot[band=modelDINO, forget plot] fill between[of=du and dl];

\addplot[upper=modelClarus, name path=cu, forget plot]
  table[x=images, y=clarusUp] {\sampleSizeTable};
\addplot[lower=modelClarus, name path=cl, forget plot]
  table[x=images, y=clarusLo] {\sampleSizeTable};
\addplot[band=modelClarus, forget plot] fill between[of=cu and cl];

\end{groupplot}

\toplegend{convLegend}
\end{tikzpicture}
  \caption{\textbf{Sample-size convergence} of the position-only predictor for DINOv2 and Clarus after 125k iterations, fitted on nested subsets of the ImageNet-1K training images and evaluated on fixed validation pairs. (a)~Positional mutual information. (b)~Estimated interval of the contextualization gain.}
  \label{fig:sample_size}
\end{figure}
The position-only predictor is estimated from a finite sample, so its held-out loss $\mathcal L_{\mathrm{pos}}$ exceeds $H(Y_i\given P_i)$ by a finite-sample excess that shifts both endpoints of the interval by the same amount (Equation~\eqref{eq:app_clarus_probe_ce}).
To assess this excess, we refit the lookup table of Equation~\eqref{eq:position-predictor} for the models trained for 125k iterations on nested subsets of the ImageNet-1K training images, from 12{,}288 images (about 1\%) to all 1.28M images, and evaluate every fit on the same 7.5M validation masked pairs (Figure~\ref{fig:sample_size}).
The held-out position-only loss decreases monotonically with the sample size and saturates: using all images instead of half of them lowers it by only 0.002 nats for Clarus and 0.0004 nats for DINOv2, so the remaining excess is negligible compared with the difference between the two models.
The plug-in estimate of the positional mutual information, which is biased upward for small samples, converges similarly.
Notably, Clarus's lower estimate of the contextualization gain exceeds DINOv2's upper estimate at every sample size, indicating that the observed separation is robust to the number of samples used to fit the position-only predictor.

\subsection{Local collapse experiments}
\label{app:local_collapse}

The experiments of Section~\ref{sec:local_collapse} compare models that differ only in whether $\mathcal{L}(\mathcal{I}_v)$ updates the encoder. DINOv2 + $\mathcal{L}(\mathcal{I}_v)$ lets the gradient of $\mathcal{L}(\mathcal{I}_v)$ reach the encoder, whereas Clarus stops it at the encoder as in Equation~\eqref{eq:clarus_visible_stop}. All models are ViT-B/14 encoders trained for 100 epochs on ImageNet-21k with the settings of Appendix~\ref{app:impl}, and the two models of each comparison share their configuration, random seed and initialization.

Figure~\ref{fig:local_collapse} uses the default recipe of Clarus with two global crops of $224 \times 224$ pixels and eight local crops of $98 \times 98$ pixels. Half of the global crops are masked with block-wise masks at ratios between 0.1 and 0.5, and $\mathcal{L}(\mathcal{I}_v)$ is applied to the visible patches of both global crops.

Figure~\ref{fig:color_shortcut} adopts the views, masking ratio and loss weights of the iBOT++ recipe of TIPSv2~\cite{cao2026tipsv2}, with one global crop masked at 75\% and six local crops.
The masked and visible losses are weighted by 1.5 and 0.5, which gives every patch of the global crop the same weight because both losses average over the patches of each crop.
Both heads use 8,192 prototypes, and no KoLeo regularizer is applied.

Figure~\ref{fig:texture_shortcut} uses the default recipe, but each teacher crop draws its color jittering, greyscale conversion, blur and solarization independently of the student crop while sharing its location, scale and flip, following JEM~\cite{seitzer2026scalable}.
Table~\ref{tab:sg_ablation} reports results from the final checkpoints of the three comparisons.

\begin{table}[tb]
\centering
\caption{\textbf{Encoder stop-gradient and independent photometric augmentations.} SG denotes stopping the gradients of $\mathcal{L}(\mathcal{I}_v)$ at the encoder. $k$-NN accuracy is measured on ImageNet-1K with $k{=}20$. On Pascal VOC, codebook mIoU uses prototype-mixture features (Appendix~\ref{app:hummingbird}) and mIoU uses patch tokens for in-context segmentation. Deltas are relative to the same configuration without SG.}
\label{tab:sg_ablation}
\resizebox{\linewidth}{!}{%
\begin{tblr}{
  colspec={lccccc},
  row{8}={bg=highlight},
}
\toprule
& & & \textsc{IN-1k} & \SetCell[c=2]{c} \textsc{VOC} & \\
\cmidrule[lr]{4-4}
\cmidrule[lr]{5-6}
\textsc{Method} & \textsc{SG} & \textsc{Independ.\ aug.} & $k$-NN & Codebook mIoU & mIoU \\
\midrule
iBOT++ & $\times$ & $\times$
& \valn{48.1} & \valn{46.9} & \valn{62.3} \\
iBOT++ & \checkmark & $\times$
& \val{50.1}{2.0} & \val{55.0}{8.1} & \val{64.0}{1.7} \\
\midrule
DINOv2 + $\mathcal{L}(\mathcal{I}_v)$ & $\times$ & \checkmark
& \valn{66.0} & \valn{12.1} & \valn{40.0} \\
Clarus & \checkmark & \checkmark
& \val{\underline{73.7}}{7.7} & \val{\underline{60.7}}{48.6} & \val{\underline{66.7}}{26.7} \\
\midrule
DINOv2 + $\mathcal{L}(\mathcal{I}_v)$ & $\times$ & $\times$
& \valn{66.7} & \valn{4.1} & \valn{11.0} \\
Clarus & \checkmark & $\times$
& \val{\textbf{74.1}}{7.4} & \val{\textbf{62.5}}{58.4} & \val{\textbf{69.3}}{58.3} \\
\bottomrule
\end{tblr}%
}
\end{table}

\subsection{Color and texture \texorpdfstring{$R^2$}{R2}}
\label{app:colour_texture}
Color and texture $R^2$ measure how much of a low-level feature of a patch is explained by the teacher's code. We resize all 1,449 Pascal VOC 2012 validation images to $224 \times 224$, which gives $16 \times 16$ patches per image, and assign each patch $i$ the code $k_i = \arg\max_k \bar{p}_{ik}$, the most likely prototype under the unbalanced teacher probabilities $\bar{p}_i$ of Equation~\eqref{eq:teacher_probs}. For a feature vector $\mathbf{f}_i$ of patch $i$ we compute the correlation ratio
\begin{equation}
\eta^2(\mathbf{f}) = \frac{\sum_{k} n_k \,\lVert \bar{\mathbf{f}}_k - \bar{\mathbf{f}} \rVert^2}{\sum_{i} \lVert \mathbf{f}_i - \bar{\mathbf{f}} \rVert^2},
\label{eq:eta2}
\end{equation}
where $n_k$ is the number of patches with $k_i = k$, $\bar{\mathbf{f}}_k$ is the mean of $\mathbf{f}_i$ over these patches and $\bar{\mathbf{f}}$ is the mean over all patches. The ratio in Equation~\eqref{eq:eta2} equals 1 when the code determines the feature and 0 when the feature does not vary between codes. It is the coefficient of determination of the least-squares prediction of $\mathbf{f}_i$ from $k_i$, since this prediction is the mean $\bar{\mathbf{f}}_{k_i}$ of the patches sharing that code, which motivates the names color and texture $R^2$. Color $R^2$ applies Equation~\eqref{eq:eta2} to the mean RGB color of each patch.

Texture $R^2$ applies the correlation ratio of Equation~\eqref{eq:eta2} to a descriptor that ignores color and brightness. Each patch is converted to greyscale and normalized to zero mean and unit standard deviation. Its descriptor consists of the energies of its discrete cosine transform without the constant term, pooled into four octave-wide frequency bands and four orientations, together with an eight-bin histogram of signed gradient orientations weighted by gradient magnitude. We standardize each of the 24 dimensions over all patches and average Equation~\eqref{eq:eta2} over them.

Randomly permuting the codes across patches, which preserves their frequencies, gives color and texture $R^2$ of about 0.02 under Equation~\eqref{eq:eta2}. Grouping the patches by their mean color on a $20 \times 20 \times 20$ RGB grid instead of by their code gives a texture $R^2$ of only 0.041, so color and texture $R^2$ capture different cues. A randomly initialized teacher reaches a color $R^2$ of 0.82, a texture $R^2$ of 0.11 and a codebook mIoU of 4.17 (Appendix~\ref{app:hummingbird}), which explains the color-coded starting point of all models in Figure~\ref{fig:local_collapse}.

\subsection{Restricting masked-token alignment to the encoder}
\label{app:masked_head_sg}
Clarus grounds the prototype space in directly observed visual content through visible-token alignment, while masked-token alignment continues to update both the encoder and the patch head $W_p$, as in DINOv2.
We investigate whether the prototypes benefit from also being trained on the student's masked representations, or whether visible-token alignment alone suffices.
To this end, we train a variant of Clarus in which the gradients of $\mathcal L(\mathcal I_m)$ are stopped at the prototypes: masked-token alignment still updates the encoder and the projection head of $W_p$, but the prototypes are learned exclusively through $\mathcal L(\mathcal I_v)$.
Both models are trained for 625k iterations on ImageNet-21k with otherwise identical settings (Table~\ref{tab:clarus_recipe_vitb_625k}), and Table~\ref{tab:masked_head_sg} compares their pretrained checkpoints.

The two configurations perform similarly.
As Table~\ref{tab:masked_head_sg} shows, stopping the masked-token gradients at the prototypes slightly favors $k$-NN classification and reduces positional dependence, but slightly weakens in-context segmentation on Pascal VOC and the semantic quality of the prototype readout, while the contextualization-gain estimates are unchanged.
Grounding the prototypes through visible-token alignment is therefore sufficient, and whether masked-token alignment additionally updates them has little effect.
We keep DINOv2's gradient routing for $\mathcal L(\mathcal I_m)$ in our main experiments.

\begin{table}[h]
\centering
\caption{\textbf{Stopping masked-token gradients at the prototypes.} Pretrained checkpoints after 625k iterations. In-context segmentation uses patch tokens and codebook mIoU uses prototype mixtures (Appendix~\ref{app:hummingbird}); positional mutual information, teacher entropy and the contextualization-gain estimates (in nats) follow Appendix~\ref{app:position-measure}.}
\label{tab:masked_head_sg}
\begin{tblr}{
  colspec={lcc},
}
\toprule
 & \textsc{Clarus} & \textsc{+ Masked-head SG} \\
\midrule
$\mathcal L(\mathcal I_m)$ updates prototypes & \checkmark & $\times$ \\
\midrule
$k$-NN (ImageNet-1K)        & 78.6 & 78.9 \\
In-context seg.\ (VOC)      & 75.3 & 74.5 \\
In-context seg.\ (ADE20K)   & 33.0 & 33.0 \\
Codebook mIoU (VOC)         & 71.3 & 70.5 \\
\midrule
$\hat I(Y_i;P_i)$           & 0.59 & 0.55 \\
$\mathbb E[H(\tilde p_i)]$  & 1.45 & 1.50 \\
$\hat\Gamma_{\mathrm{lower}}$ & 4.85 & 4.85 \\
$\hat\Gamma_{\mathrm{upper}}$ & 6.90 & 6.90 \\
\bottomrule
\end{tblr}
\end{table}

\section{Qualitative Results}
\label{app:qualitative}
Figure~\ref{fig:pca_supp} extends the PCA visualizations of Figure~\ref{fig:codebook_teaser} to 26 Pascal VOC 2012 validation images.
For DINOv2 and Clarus after 125k iterations, we compute the teacher's prototype-mixture features of Appendix~\ref{app:hummingbird} at an input resolution of $518\times518$, fit a whitened PCA to the patches of each image separately, and display the first three components as RGB.
Across scenes and object categories, DINOv2's maps are dominated by recurring patterns, such as centered blobs and vertical stripes, that disregard object boundaries, suggesting features that are more position-dependent than semantically grounded.
In contrast, Clarus's maps follow object boundaries, as in Figure~\ref{fig:codebook_teaser}.

\begin{figure*}[p]
\centering
\def\pcaSuppPart{1}\ifx\pcaSuppDir\undefined
  \ifx\currfiledir\undefined\def\pcaSuppDir{resources/pca_supp_imgs}\else\edef\pcaSuppDir{\currfiledir pca_supp_imgs}\fi
\fi
\ifx\pcaSuppW\undefined\newlength{\pcaSuppW}\fi
\setlength{\pcaSuppW}{\dimexpr(\textwidth-12pt)/6\relax}

\providecommand{\pcaSuppImg}[1]{\includegraphics[width=\pcaSuppW,height=\pcaSuppW]{\pcaSuppDir/#1.png}}
\providecommand{\pcaSuppRow}[2]{\pcaSuppImg{input-#1} & \pcaSuppImg{dinov2-#1} & \pcaSuppImg{clarus-#1} & \pcaSuppImg{input-#2} & \pcaSuppImg{dinov2-#2} & \pcaSuppImg{clarus-#2} \\[1.5pt]}
\providecommand{\pcaSuppHeader}{\footnotesize Input & \footnotesize DINOv2 & \footnotesize Clarus & \footnotesize Input & \footnotesize DINOv2 & \footnotesize Clarus \\}

\ifnum\pcaSuppPart=1
\begin{tabular}{@{}c@{\hspace{1.5pt}}c@{\hspace{1.5pt}}c@{\hspace{6pt}}c@{\hspace{1.5pt}}c@{\hspace{1.5pt}}c@{}}
\pcaSuppHeader
\pcaSuppRow{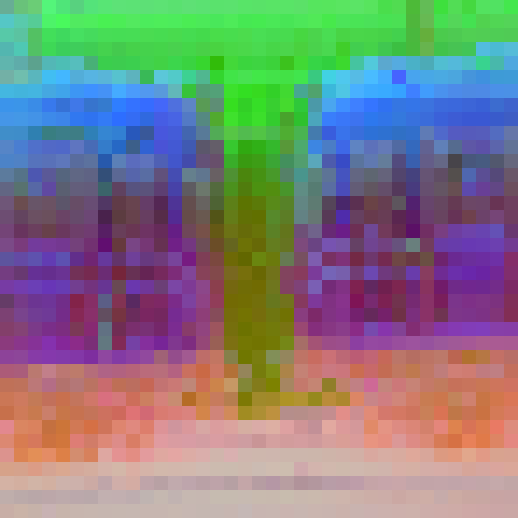}{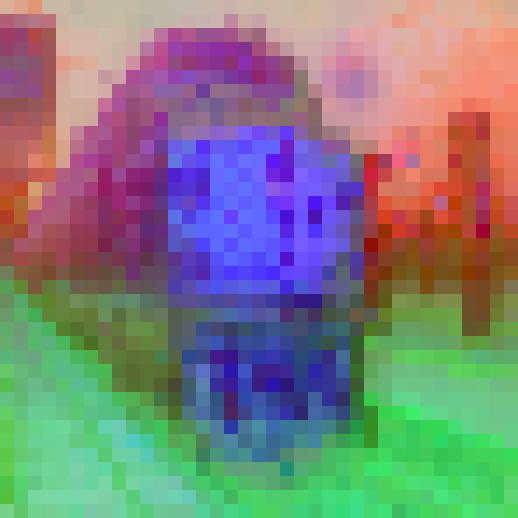}
\pcaSuppRow{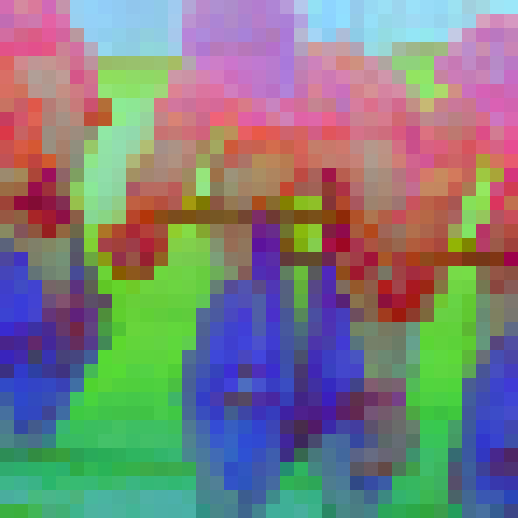}{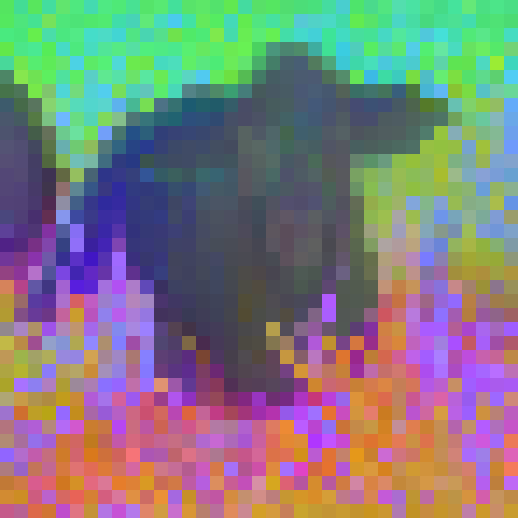}
\pcaSuppRow{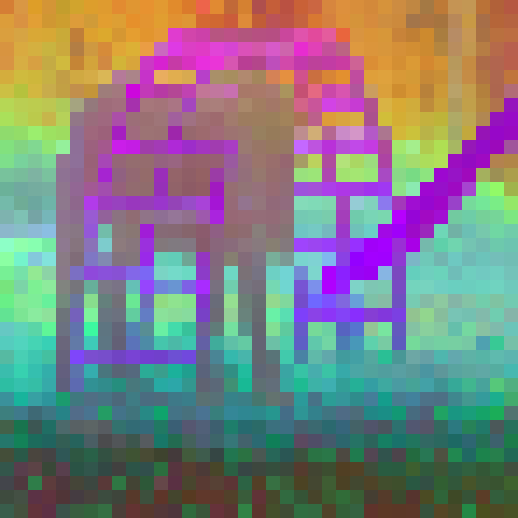}{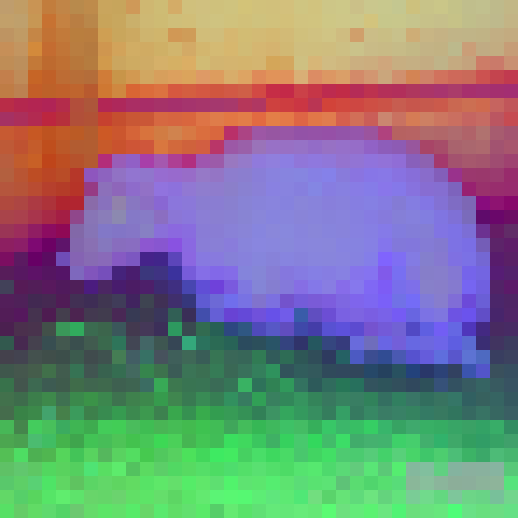}
\pcaSuppRow{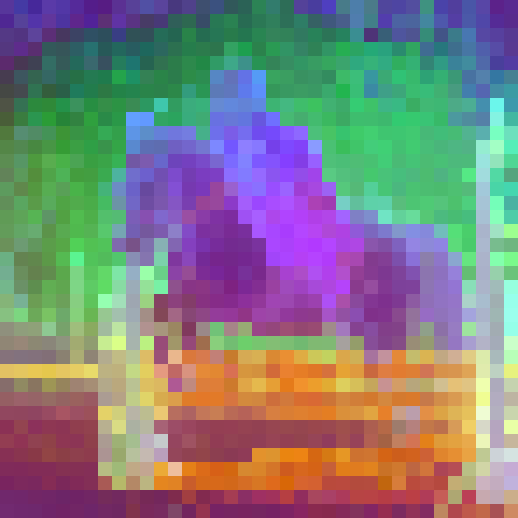}{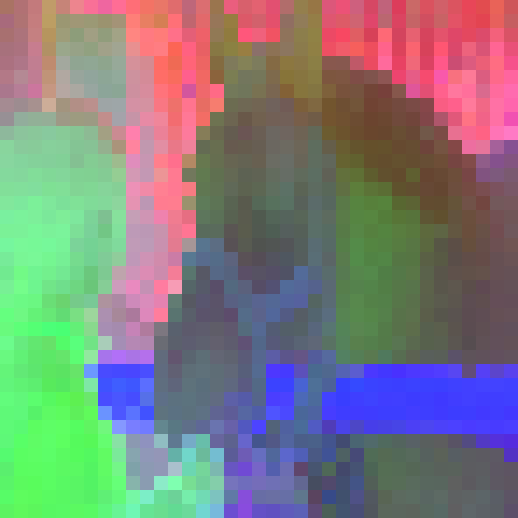}
\pcaSuppRow{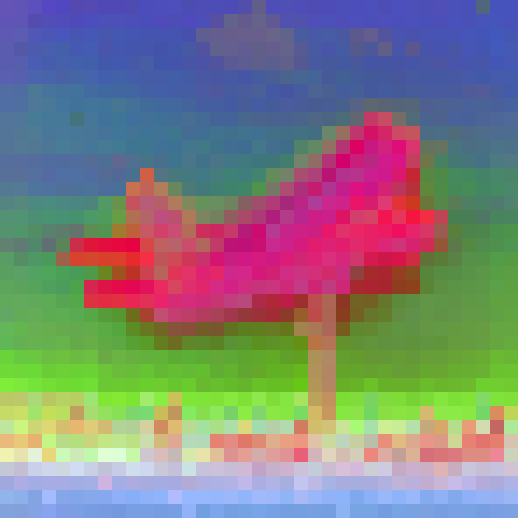}{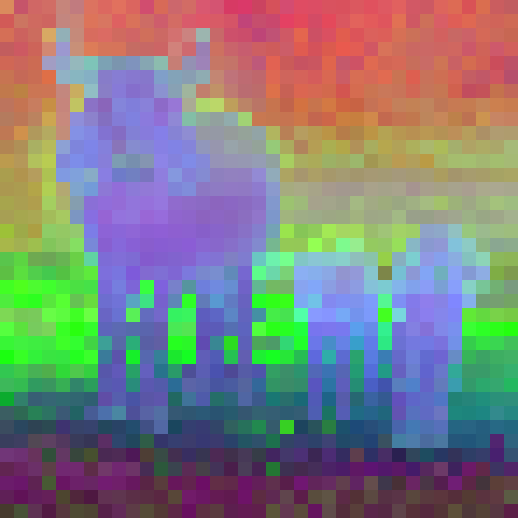}
\pcaSuppRow{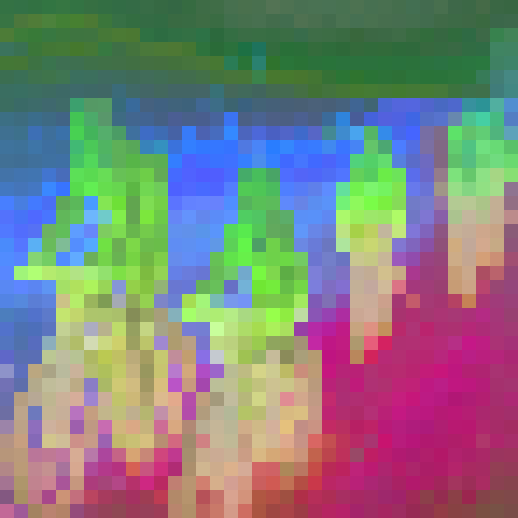}{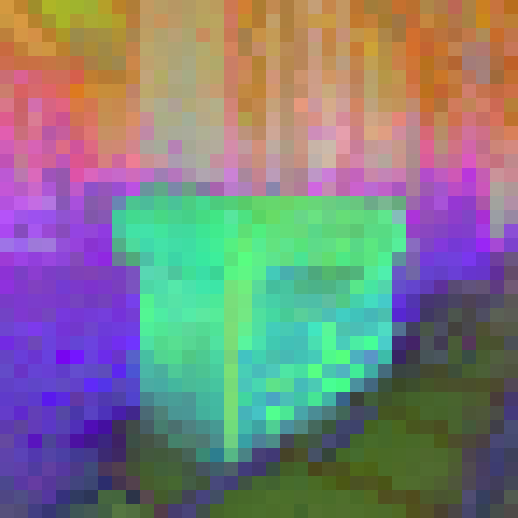}
\pcaSuppRow{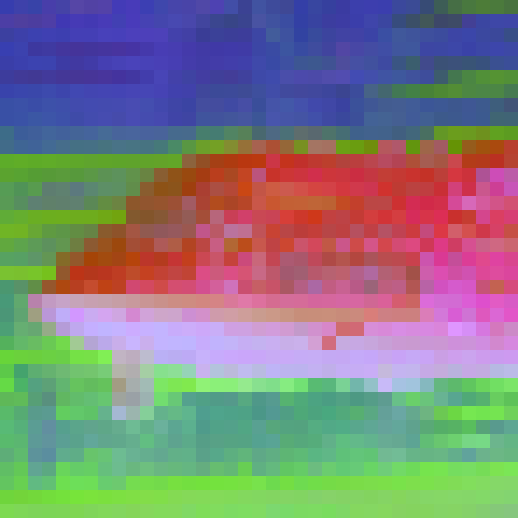}{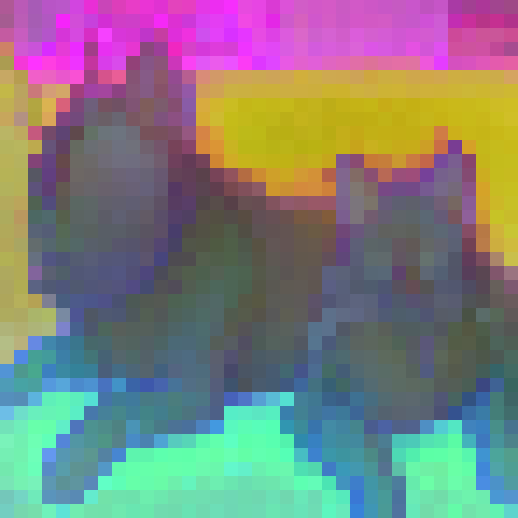}
\end{tabular}
\else
\begin{tabular}{@{}c@{\hspace{1.5pt}}c@{\hspace{1.5pt}}c@{\hspace{6pt}}c@{\hspace{1.5pt}}c@{\hspace{1.5pt}}c@{}}
\pcaSuppHeader
\pcaSuppRow{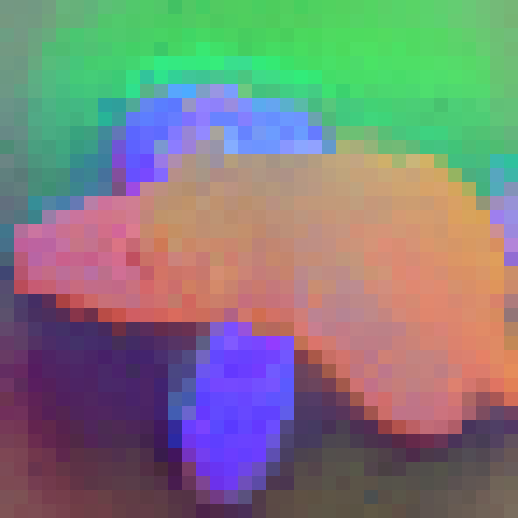}{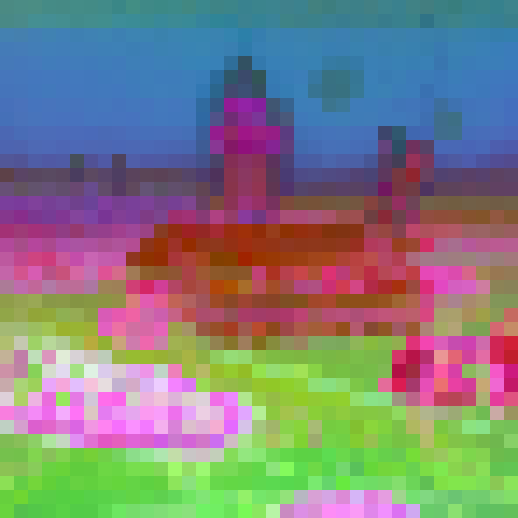}
\pcaSuppRow{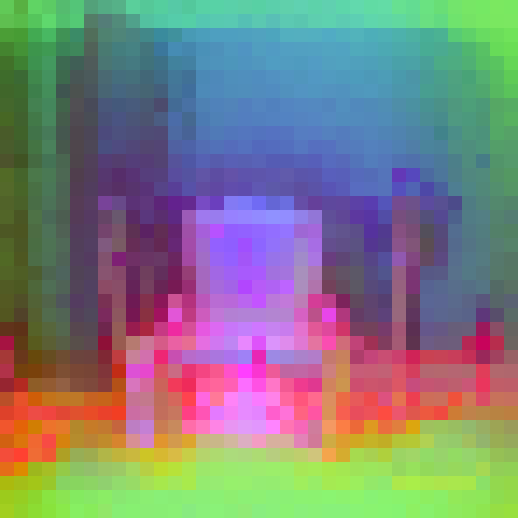}{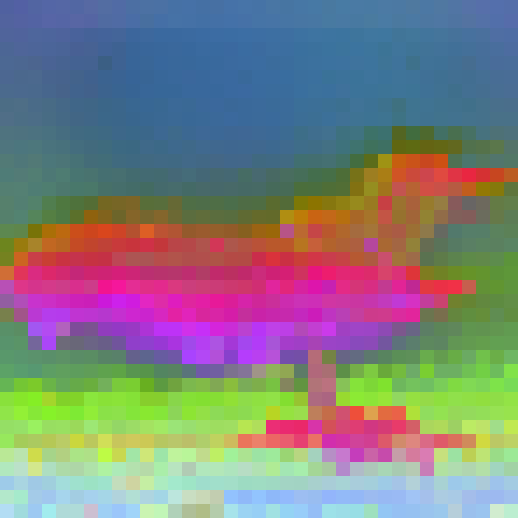}
\pcaSuppRow{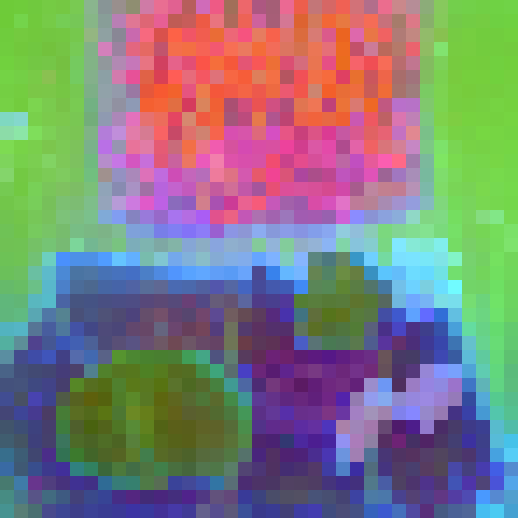}{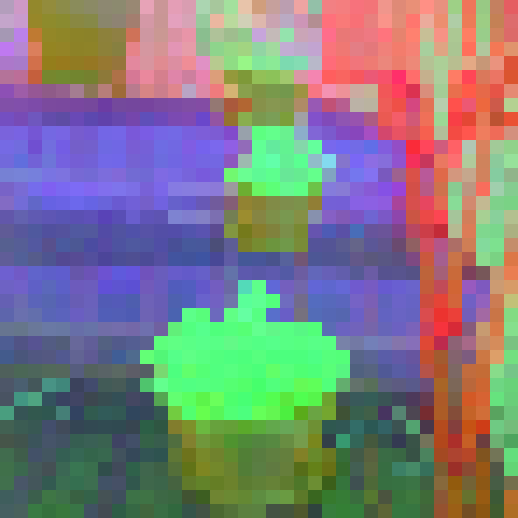}
\pcaSuppRow{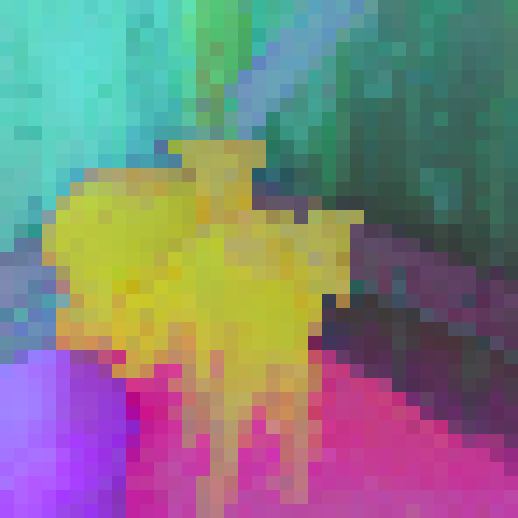}{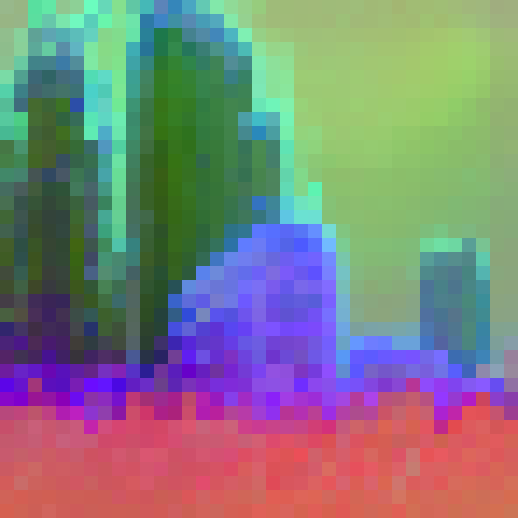}
\pcaSuppRow{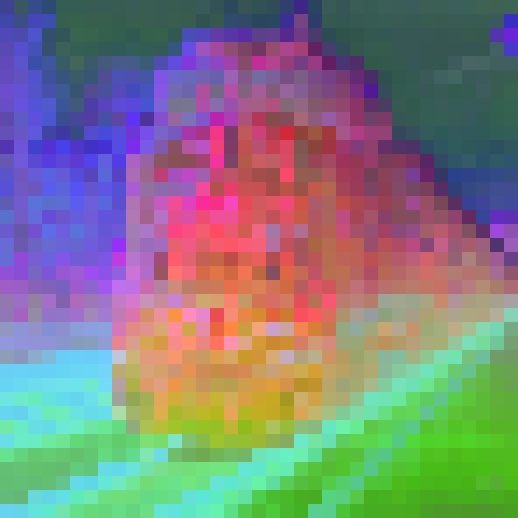}{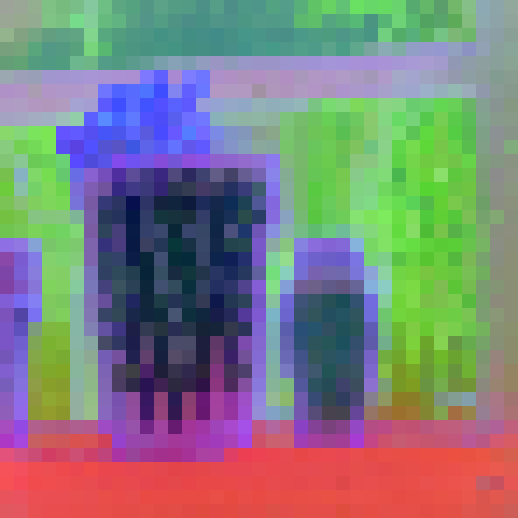}
\pcaSuppRow{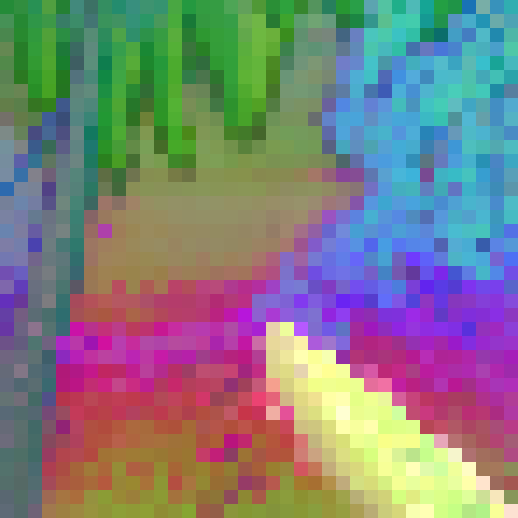}{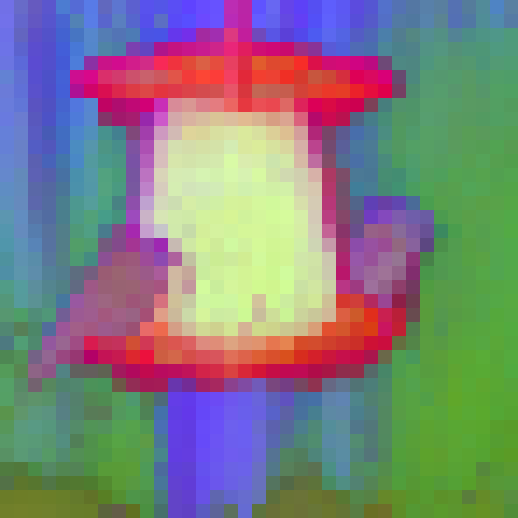}
\end{tabular}
\fi

\caption{\textbf{PCA of prototype-mixture features} of DINOv2 and Clarus after 125k iterations on Pascal VOC 2012 validation images. Each map shows the first three principal components of one image's teacher prototype mixtures (Appendix~\ref{app:hummingbird}) as RGB, at an input resolution of $518\times518$.}
\label{fig:pca_supp}
\end{figure*}

\begin{figure*}[p]
\ContinuedFloat
\centering
\def\pcaSuppPart{2}\ifx\pcaSuppDir\undefined
  \ifx\currfiledir\undefined\def\pcaSuppDir{resources/pca_supp_imgs}\else\edef\pcaSuppDir{\currfiledir pca_supp_imgs}\fi
\fi
\ifx\pcaSuppW\undefined\newlength{\pcaSuppW}\fi
\setlength{\pcaSuppW}{\dimexpr(\textwidth-12pt)/6\relax}

\providecommand{\pcaSuppImg}[1]{\includegraphics[width=\pcaSuppW,height=\pcaSuppW]{\pcaSuppDir/#1.png}}
\providecommand{\pcaSuppRow}[2]{\pcaSuppImg{input-#1} & \pcaSuppImg{dinov2-#1} & \pcaSuppImg{clarus-#1} & \pcaSuppImg{input-#2} & \pcaSuppImg{dinov2-#2} & \pcaSuppImg{clarus-#2} \\[1.5pt]}
\providecommand{\pcaSuppHeader}{\footnotesize Input & \footnotesize DINOv2 & \footnotesize Clarus & \footnotesize Input & \footnotesize DINOv2 & \footnotesize Clarus \\}

\ifnum\pcaSuppPart=1
\begin{tabular}{@{}c@{\hspace{1.5pt}}c@{\hspace{1.5pt}}c@{\hspace{6pt}}c@{\hspace{1.5pt}}c@{\hspace{1.5pt}}c@{}}
\pcaSuppHeader
\pcaSuppRow{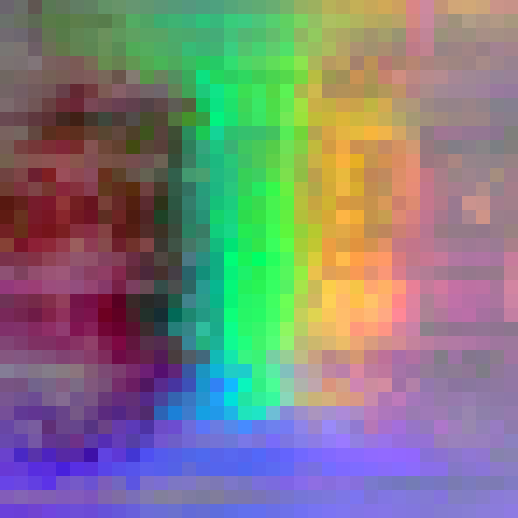}{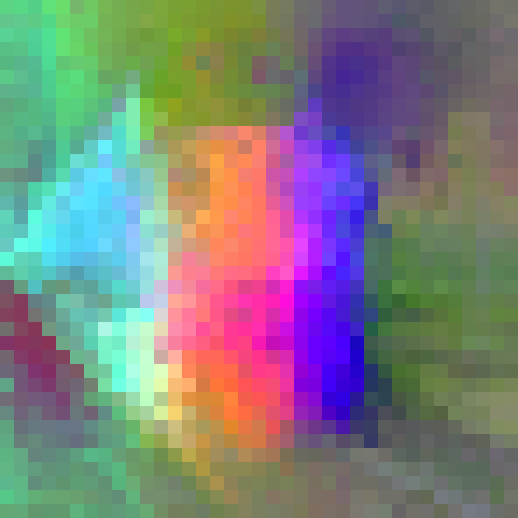}
\pcaSuppRow{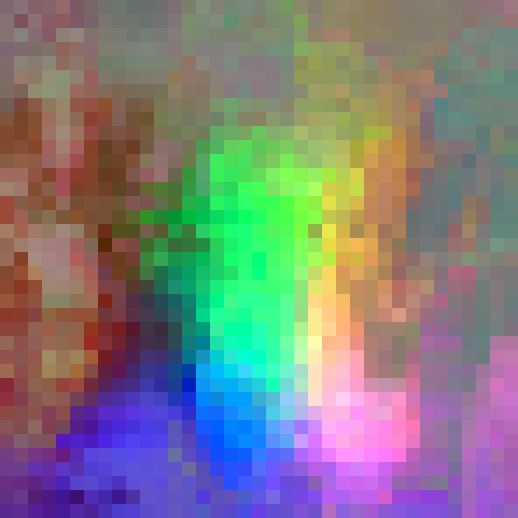}{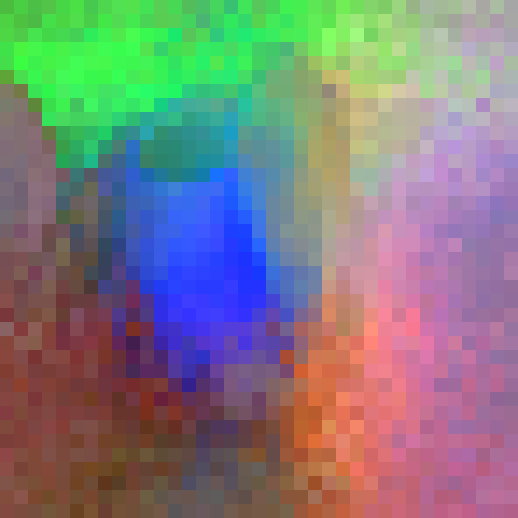}
\pcaSuppRow{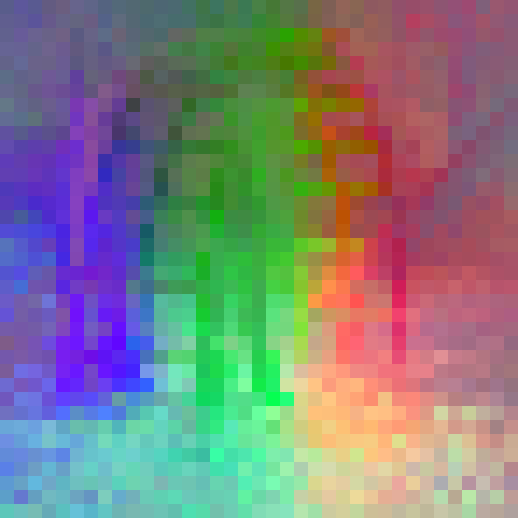}{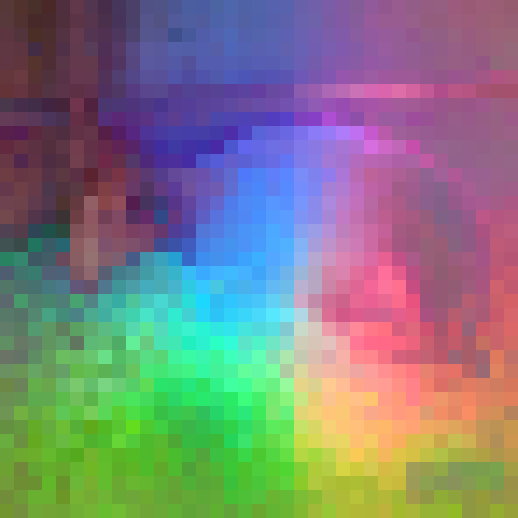}
\pcaSuppRow{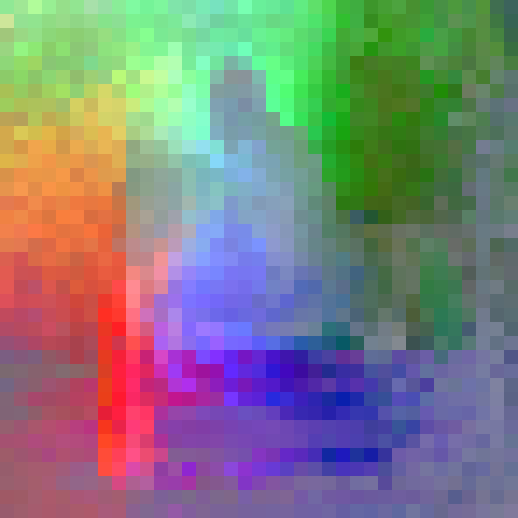}{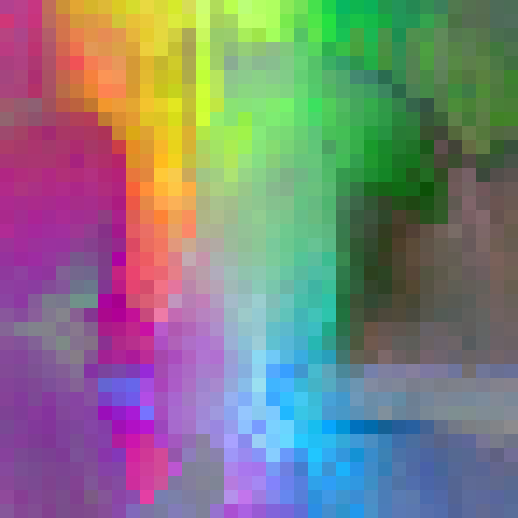}
\pcaSuppRow{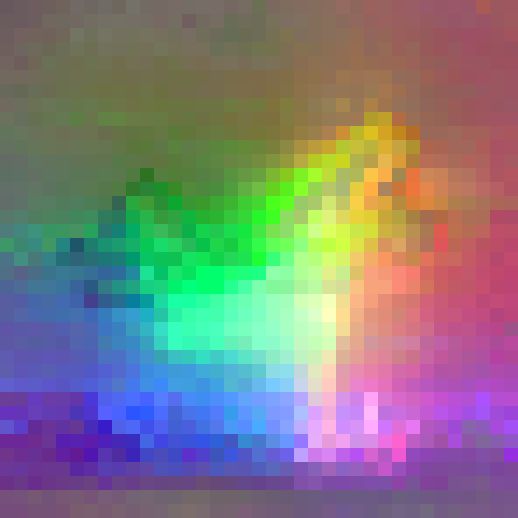}{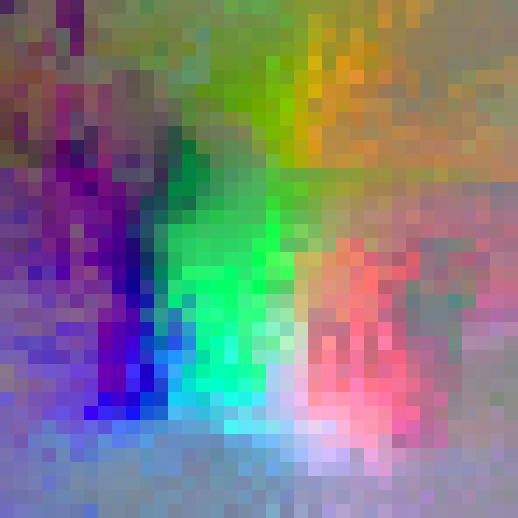}
\pcaSuppRow{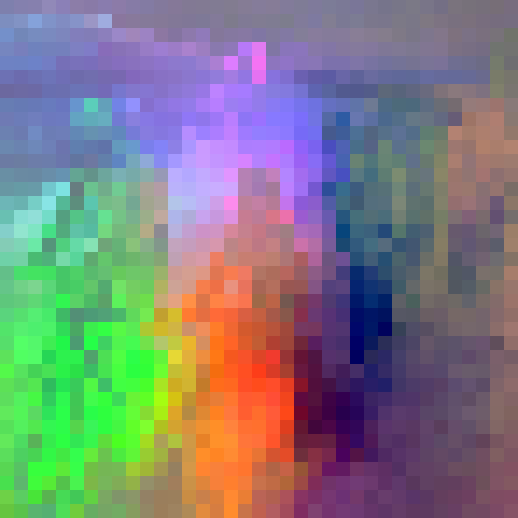}{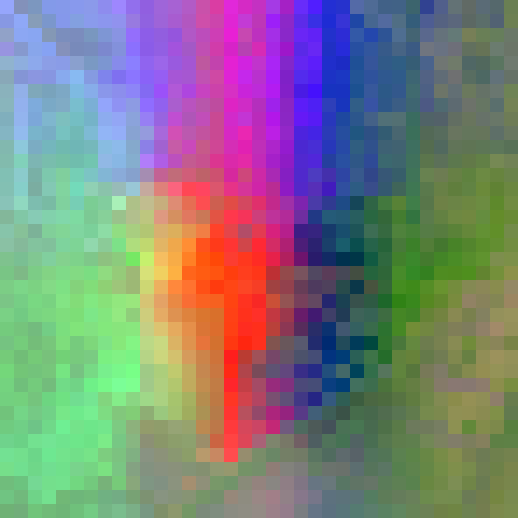}
\pcaSuppRow{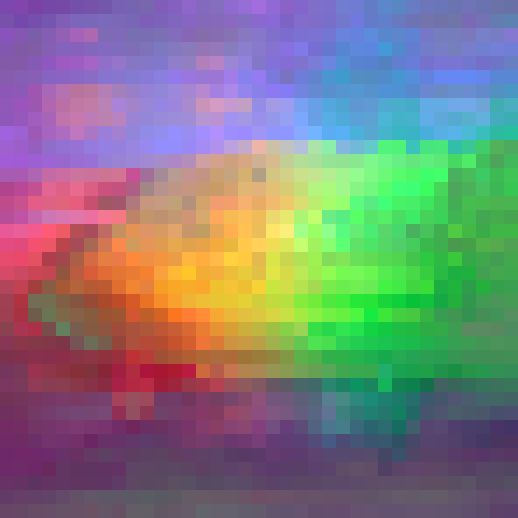}{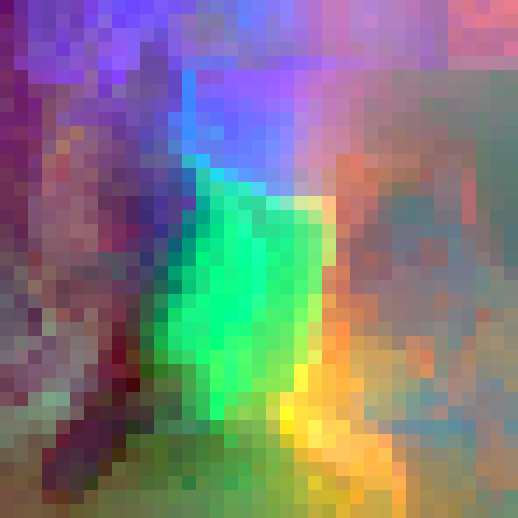}
\end{tabular}
\else
\begin{tabular}{@{}c@{\hspace{1.5pt}}c@{\hspace{1.5pt}}c@{\hspace{6pt}}c@{\hspace{1.5pt}}c@{\hspace{1.5pt}}c@{}}
\pcaSuppHeader
\pcaSuppRow{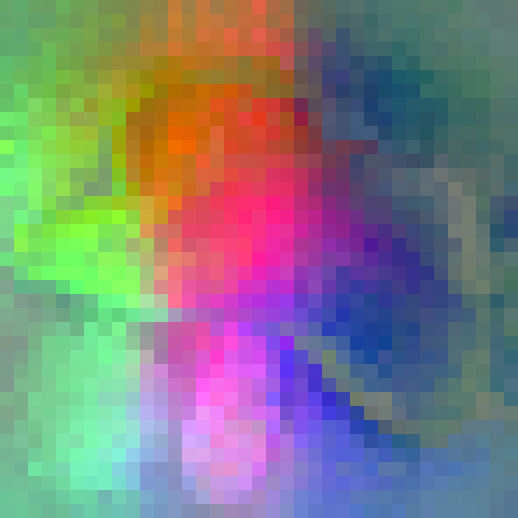}{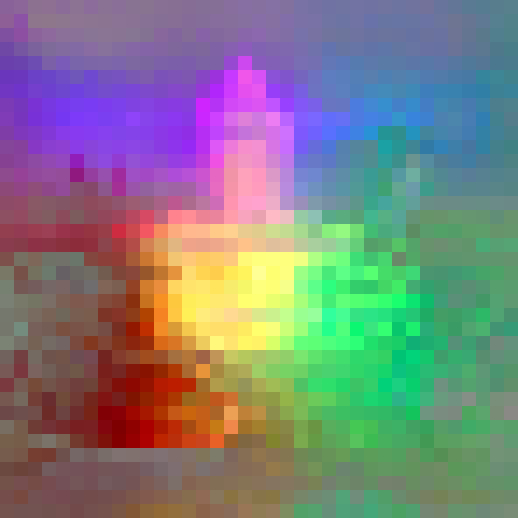}
\pcaSuppRow{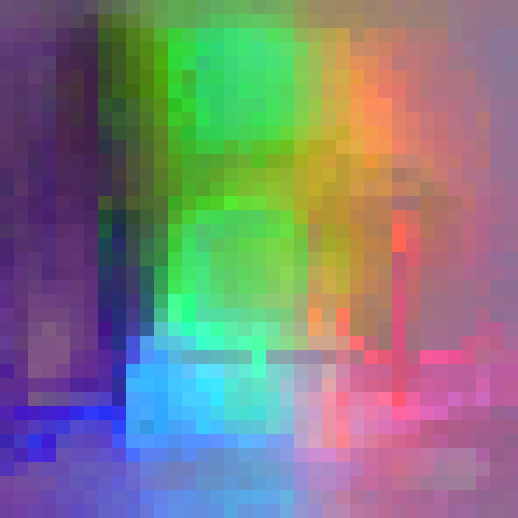}{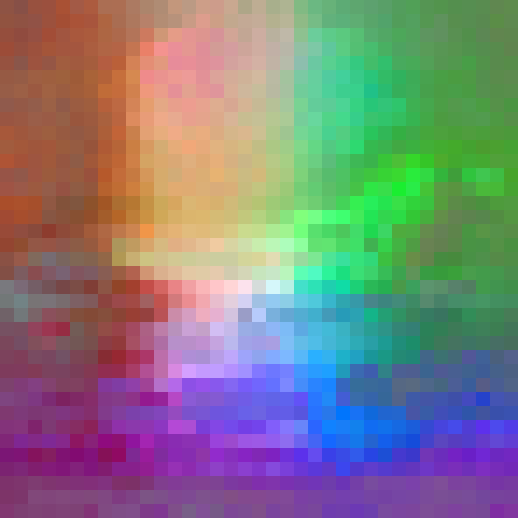}
\pcaSuppRow{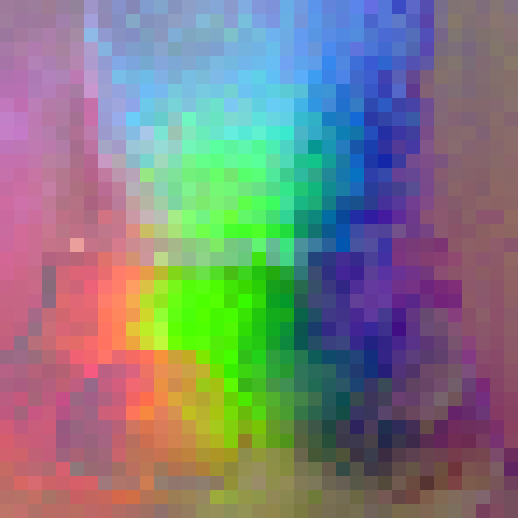}{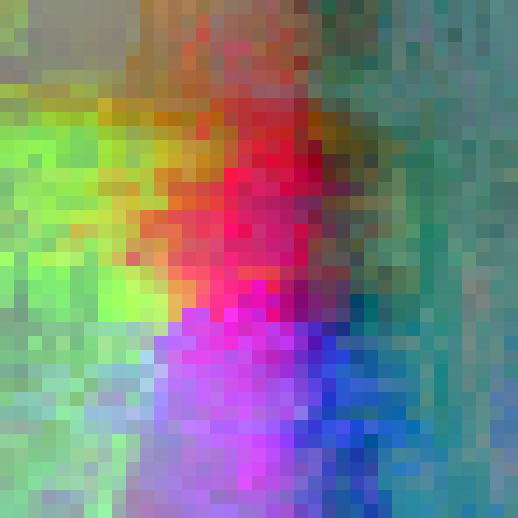}
\pcaSuppRow{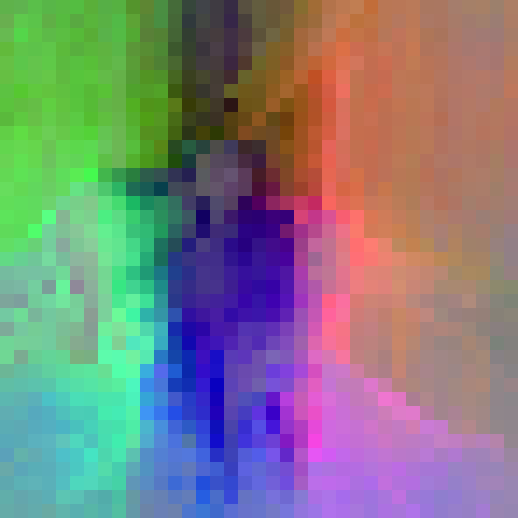}{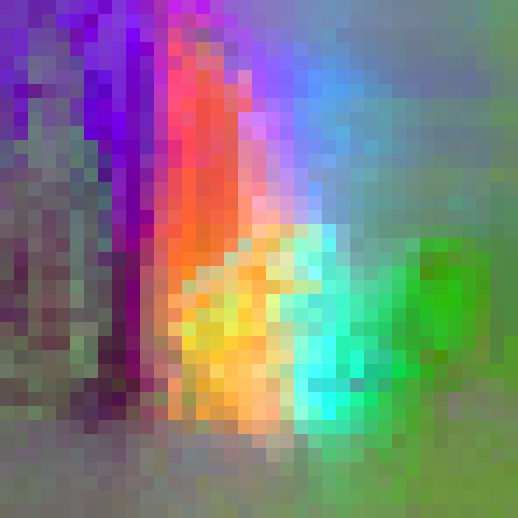}
\pcaSuppRow{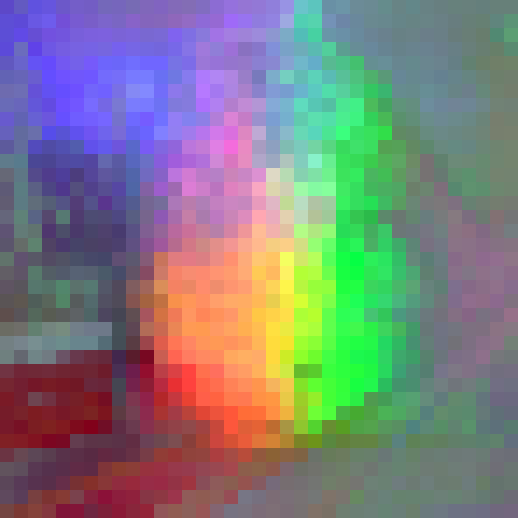}{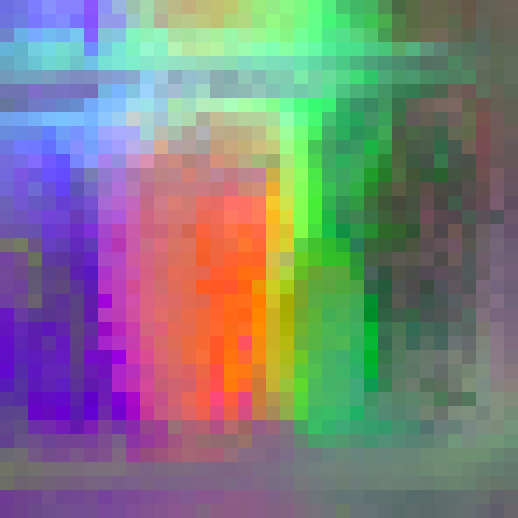}
\pcaSuppRow{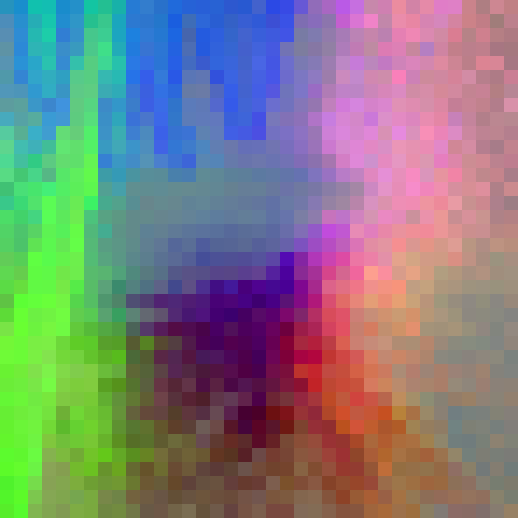}{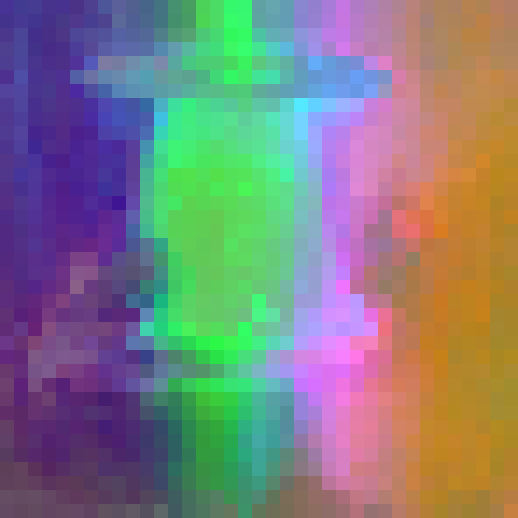}
\end{tabular}
\fi

\caption{\textbf{PCA of prototype-mixture features} (continued).}
\end{figure*}

\end{document}